\documentclass[aps,prx,reprint,onecolumn,11pt,superscriptaddress,longbibliography,floatfix]{revtex4-2}
\usepackage[T1]{fontenc}
\usepackage{amsmath,amssymb,graphicx,booktabs,placeins}
\usepackage[hidelinks]{hyperref}
\makeatletter
\let\oldmakecaption\@makecaption
\long\def\@makecaption#1#2{{\footnotesize\oldmakecaption{#1}{\footnotesize #2}}}
\makeatother

\newcommand{\cell}{\raggedright\let\\\tabularnewline}
\newcommand{\consequence}[1]{{\noindent\textbf{#1}\par\nopagebreak}}
\newcommand{\question}[1]{\par\nopagebreak{\leftskip=2em\rightskip=2em\noindent\itshape #1\par}\nopagebreak\medskip\nopagebreak}
\begin{document}
\title{An engine that derives its own scientific questions}
\author{Vladimir A. Baulin}
\email{Contact author: vbaulin@synthetix.institute}
\affiliation{Synthetix Institute, Keizersgracht 241, 1016 EA Amsterdam, The Netherlands}
\begin{abstract}
Machines now write code, prove theorems and fit laws to data, yet a person still chooses the question. Here an engine derives its next question from the equations it studies, without a language model or training data. Every derived law holds under certain conditions, and the place where a condition fails is the next problem. For stripe patterns, the failure of the square-root law of the amplitude led the engine to a sixth-root law. The full equations confirmed it, and the engine designed the test that this confirmation had left out. On a longer sample the stripes disappear, and they do not return when the control is turned back. The full equations confirmed all 1,804 forecasts, each for one point in parameter space, of which patterns survive. The engine also designs systems that agree in everything a theory predicts and differ in what it leaves open. It found oscillations that grow when their drive becomes faster. It rebuilt a failed law of its own library and revised its rule for abandoning a calculation, which led it to a circuit where one pulse selects opposite states when only the speed of the drive changes. The engine improves by learning where its calculations cease to apply rather than memorizing procedures that succeeded.
\end{abstract}
\maketitle
\linespread{1.08}\selectfont

In science many discoveries begin with a question that nobody had planned to ask. An approximation fails, and the failure reveals an interaction that had been left out. A calculation diverges because the wrong quantity was fixed. Two unrelated results, neither of them complete, turn out to contain what the other lacks. Much of theoretical discovery consists in recognizing these failures, which often lead to changing the direction of the work rather than going deeper. Can a machine acquire this ability from the systems it studies?

Today's AI scientists begin after this step, when the question is already posed. Robot scientists choose among hypotheses generated from a model that people supplied \citep{King2004,King2009}, and they can therefore explore only the combinations of previously defined pieces. Symbolic and sparse regression begin with trajectories that somebody decided to record \citep{Schmidt2009,Brunton2016,Udrescu2020,Cornelio2023}. Language-model agents sample ideas from the papers on which they were trained, write the code and store the sequences of tools that worked \citep{Lu2024,Marom2026,Huang2025}. Such an agent returns to the neighborhood of what has been written or to a recombination of known parts. No paper tells it where an undescribed regime lies, and nothing in a sampled idea shows that the question is open, that it has an answer, or that the system at hand contains the effect.

Today's automated discovery systems follow the classical pipeline
\[
\text{Question}\longrightarrow\text{Derivation}\longrightarrow\text{Answer}.
\]
Guided by training corpora, data sets or textual priors, they are drawn to what has been published, they have no guide where the literature is silent, and an unguided search grows combinatorially with its depth. Direct derivation over symbolic governing equations reverses that pipeline:
\[
\resizebox{\textwidth}{!}{$\text{Derivation}\longrightarrow\text{Obstruction or equivalence}\longrightarrow\text{Next question}\longrightarrow\text{New derivation}\longrightarrow\text{New operation}.$}
\]

 Hence, the derivation of a result using a symbolic solver is a better source of questions. It delivers an answer, and it delivers the conditions under which the answer holds. The answer is published. The conditions are written beside it in one line, as assumptions that a force is weak, that a variable stays finite or that a coefficient differs from zero. Each assumption is an expression in the variables and parameters of the system. Setting it to the value at which it fails gives an equation, and the solution of this equation is a new problem, with a definite location, a quantity that is missing there and a calculation that can supply it.

Nonlinear dynamics is suited to such an investigation, because its equations are exact and every predicted state can be checked by an independent calculation. Its standard theories are derived under conditions of this kind. Linear stability analysis gives the wavelength and the growth rate of a pattern as long as the disturbance is small \citep{Turing1952,CrossHohenberg1993}. An amplitude equation gives the strength of a weak pattern as long as the coefficient that limits its growth differs from zero \citep{CrossHohenberg1993,Golubitsky1985}. Averaging replaces a fast drive by its mean as long as the variables keep their size when the drive becomes faster \citep{Sanders2007}. Where such a condition fails the governing equations remain valid, and the theory no longer describes their solutions. This article examines whether a machine can start from the equations alone, find the places where the conditions fail and derive what happens there.

\section*{How autonomous discovery works}

The engine is a deterministic program that starts from the equations that govern a system, called the full equations below. They can rarely be solved in closed form, and the engine derives approximate laws from them, as a theorist does. For this purpose it has a library of mathematical operations, for example the average over a fast oscillation, an expansion in a small quantity, a change of units or the calculation of a stationary state. The engine also derives laws numerically. It solves the full equations, follows a stationary or periodic state while a parameter changes, and determines from the solutions how a quantity depends on this parameter, for example the power of the period with which a variable decreases. A symbolic derivation gives the reason for a law, and a numerical one can supply a quantity that the symbolic derivation lacks. A law derived in this way describes one property of the system, for example that the strength of a pattern increases as the square root of the distance from the threshold at which the pattern appears, and it holds only under the conditions that the operations required. The engine records these conditions together with the law. If a step divides by a coefficient, the coefficient must differ from zero. If a step neglects a term, the term must be small.

\begin{figure}[tp]
\centering
\includegraphics[width=\textwidth]{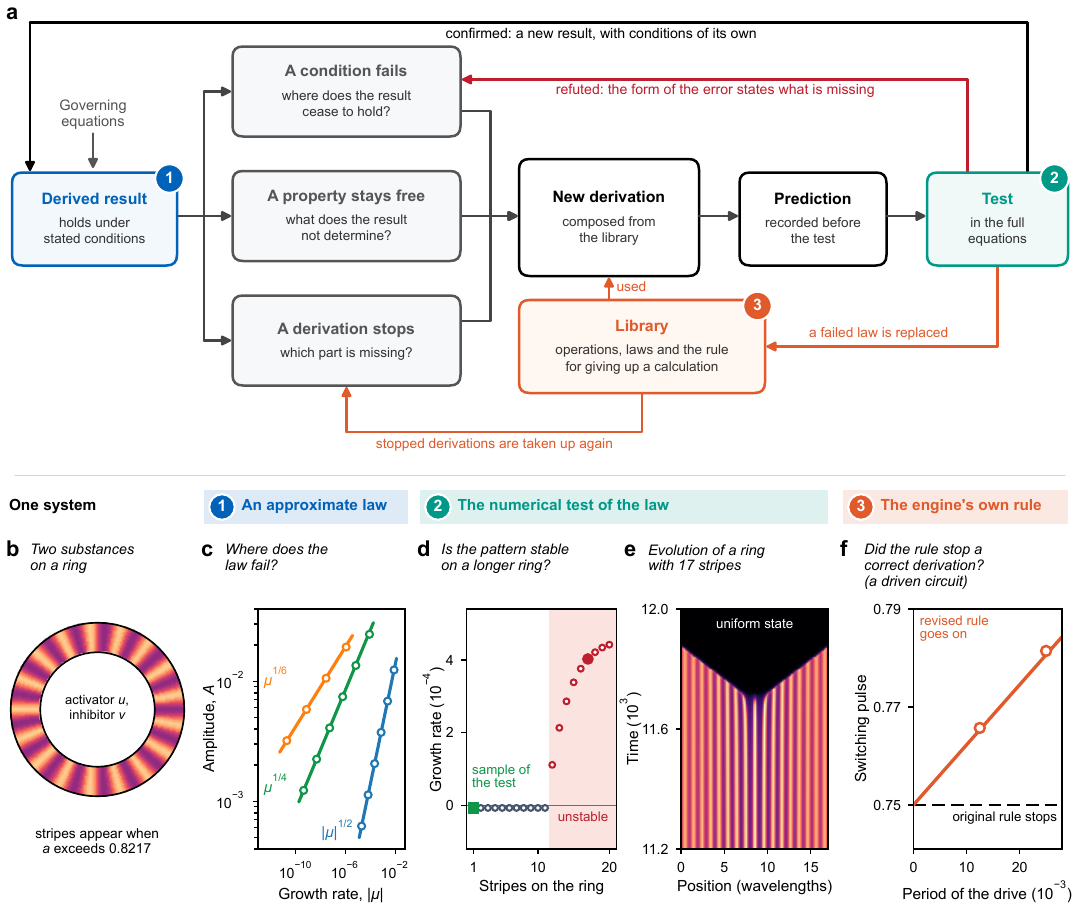}
\caption{\textbf{How the engine finds its next question.}
\textbf{a}, The cycle of questions, derivations and tests. A question arises in one of three ways (gray boxes): a condition of a result fails, a result leaves a property open, or a derivation stops. The numbers mark the three levels at which the engine asks where a result fails: 1, an approximate law; 2, the numerical test that has confirmed the law; 3, the rule by which the engine gives up a calculation.
\textbf{b}--\textbf{e}, The first two levels in one system.
\textbf{b}, Two reacting substances on a ring that carries 17 stripes. Bright and dark, high and low concentration of the activator $u$.
\textbf{c}, Amplitude of the stripes against the growth rate $\mu$ of a weak disturbance, on logarithmic scales. The slope of each line is the exponent of the law. Blue, original parameter set, with coefficients drawn at random; green, cubic coefficient $g_3=0$; orange, $g_3=g_5=0$. Lines, derived laws; circles, full equations on a ring with one stripe. At the original parameter set the stripes exist below the threshold, where $\mu<0$, and are unstable.
\textbf{d}, Growth rate of the leading disturbance of the pattern with the sixth-root law, at the amplitude 0.0193, against the number of stripes on the ring. Where it is positive (shaded), the disturbance grows and the pattern is unstable. Green square, the ring on which the law had been confirmed. Filled circle, the ring chosen for the new test.
\textbf{e}, Concentration $u$ on this ring in the full equations, in the colors of \textbf{b}. The time before the part shown, 11,200 units of time, is needed for a small disturbance to grow. The stripes disappear first at one place, and from there another uniform state (black) spreads around the ring in both directions.
\textbf{f}, The third level, in a driven circuit (Supplemental Fig.~S19). Strength of the pulse at which the circuit switches between two states, against the period of the drive. Dashed line, leading theory; circles, full equations; solid line, theory obtained after the engine had revised its rule. The scripts that draw this and all other figures from the calculated data were written with AI assistants (see AI Use Disclosure).}
\label{fig:cycle}
\end{figure}

A question arises when the engine takes a recorded condition and calculates where it fails. An example is a chemical reaction that forms stripes. Two substances react with each other and diffuse. Below a threshold of a control parameter, for example of the supply of one substance, they are mixed uniformly. Above it, stripes of high and low concentration grow out of the uniform mixture until they reach a constant strength. This strength $A$, the amplitude of the pattern, measures how far the concentration in the stripes departs from its uniform value. Close to the threshold $A$ is small, and the engine derives from the full equations that it changes in time as $dA/dt=\mu A+g_3A^3$. The first term describes the growth of a weak pattern at the rate $\mu$. The second term limits this growth, and the coefficient $g_3$ is calculated from the full equations. The stripes stop growing when the two terms cancel, at $A^2=-\mu/g_3$. This law contains a division by $g_3$, so that the engine records the condition $g_3\neq0$. It then writes the equation $g_3=0$ and solves it for the coefficients of the system. If a solution exists, it is the place where the law fails, and the question follows from it: what limits the strength of the pattern in a system in which $g_3$ is zero? To answer it, the engine repeats the derivation at this place with the next term of the expansion.

Every question of the engine is built in this way from four items, the condition, the place where it fails, the quantity that has to be calculated anew and the expected outcome. It is written into a record before the answer is calculated (Supplemental Table~S24). One of the recorded questions concerns a circuit, a few quantities that act on one another in a loop, whose couplings are varied periodically by an external drive. It reads: ``At eps = 2.30239 the branch turns back. Does a second periodic state meet it there, so that two states exist on the side below?'' Here eps is the period of the drive, and the branch is a periodic motion that the engine follows while the period changes. The engine predicted one stable and one unstable motion, and the full equations have both at the predicted positions. A question also arises when a law leaves a property of the system undetermined, or when a derivation stops before its end and a part of it is missing (Supplemental Table~S28). The engine keeps an unfinished derivation together with the name of the missing input and returns to it when a later result supplies this input (Table~\ref{tab:further}).

The answer is a prediction, and it is tested by a numerical solution of the full equations, without any approximation. All tests in this article are calculations of this kind. A confirmed prediction is a new law with new conditions, from which the engine derives the next question. If a prediction is refuted, the form of its error shows what the derivation left out (Fig.~\ref{fig:cycle}a). If the error of a prediction halves when the drive runs twice as fast, a term is missing, and the error shows which one. If a calculated motion grows without limit, it was measured in the wrong units, and its growth gives the right ones. If a theory is exact for many different systems, it says nothing about how they differ, and the engine looks there.

At the first level the engine asks where an approximate law fails. In the first system the two substances diffuse along a ring, a line closed into a circle, so that the pattern has no ends (Fig.~\ref{fig:cycle}b). They are an activator, which promotes its own production and that of the second substance, and an inhibitor, which suppresses the activator \citep{Turing1952,Gierer1972}. Their concentrations $u$ and $v$, measured from the state in which both are uniform, obey
\begin{align*}
\partial_tu&=D_u\partial_x^2u+au-gv+bu^2+muv-cu^3-eu^5-fu^7,\\
\partial_tv&=D\,\partial_x^2v+qu-dv+nu^2 .
\end{align*}
The control parameter is $a$, the rate at which the activator promotes itself. The other coefficients were drawn at random before the run (Section~S17 of the Supplemental Material \citep{SM}). The engine received the equations and the values of the coefficients and nothing else.

When $a$ passes 0.8217, the uniform state becomes unstable, and a disturbance with a wavelength of 6.4 grows as $e^{\mu t}$ and forms stripes. The growth rate $\mu$ is zero at this threshold and increases with the distance from it. The amplitude $A$ of the stripes becomes stationary when the terms of the expansion that the engine derives from the equations balance each other,
\[
\mu A+g_3A^3+g_5A^5+g_7A^7=0 .
\]
Even powers are absent, because a shift of the stripes by half a wavelength changes the sign of $A$ and leaves the ring the same. Close to the threshold $A$ is small, the cubic term alone balances the growth, and the amplitude follows the square-root law $A\propto|\mu|^{1/2}$, the usual law of weak patterns.

This law divides by $g_3$, and the engine asks what limits the stripes where $g_3$ is zero. It changes the coefficients of the reaction in such a way that every small disturbance, whatever its wavelength, keeps its growth rate, and it follows this change until $g_3$ vanishes. In the new system the term $g_5A^5$ limits the stripes, and the amplitude follows the fourth-root law $A\propto\mu^{1/4}$. The new law divides by $g_5$. The engine asks the same question again, keeps $g_3=0$ and finds the system in which $g_5$ vanishes as well. There $g_7A^7$ limits the stripes, and the amplitude follows the sixth-root law $A\propto\mu^{1/6}$. The full equations, solved on a ring that carries one stripe, confirm all three laws (Fig.~\ref{fig:cycle}c). The length of a ring, the size of the sample, is given below in wavelengths of the pattern, and one wavelength contains one stripe.

At the second level the engine asks what the numerical test that confirmed the law could not show. A single stripe has no neighbor from which it could differ. On a longer ring some stripes can become slightly stronger and others slightly weaker, and the test on one stripe gives no information on whether such a disturbance grows. The engine calculates the growth rate of every disturbance on longer and longer rings and finds that the pattern with the sixth-root law is stable on rings with up to 11 stripes and unstable from 12 stripes on (Fig.~\ref{fig:cycle}d). It then chooses a ring with 17 stripes and solves the full equations on it. The stripes disappear (Fig.~\ref{fig:cycle}e).

At the third level the engine asks whether its own rule for giving up a calculation has stopped one too early. Every derivation could be continued to a higher order, and in its first version the rule stopped a calculation as soon as its first prediction had failed. The engine went back to the stopped calculations, carried them on, and found such a case, in which the error of the first prediction decreased in a regular way. The revised rule treats such an error as a reason to continue, and it led the engine to a circuit with two stable states, a switch, that responds to the speed of its drive (Fig.~\ref{fig:cycle}f). An operation that has predicted a quantity wrongly is withdrawn for this quantity and for the kind of system on which it failed, and its replacement is used only after it has reproduced the other results of the old operation.

\subsection*{Systems studied}

Table~\ref{tab:systems} lists the systems with the question that the engine put to each of them and the answer that it found. The first four are models of chemical reactions, interacting populations and neurons, in which a pattern or an oscillation appears when a parameter passes a threshold. Some were published, and others were drawn at random.  The last three systems are driven by a rapidly oscillating force.

\begin{table}[tp]
\centering
\footnotesize
\setlength{\tabcolsep}{5pt}
\renewcommand{\arraystretch}{1.15}
\caption{\textbf{Systems studied, questions of the engine and results.} The first four are models in which oscillations or patterns appear at a threshold, the last three are driven systems.}
\label{tab:systems}
\begin{tabular}{@{}p{3.5cm}p{2.4cm}p{3.8cm}p{4.1cm}p{1.0cm}@{}}
\toprule
\cell System & \cell Known description & \cell Question of the engine & \cell What the engine found & \cell Figure\\
\midrule
\cell Two reacting substances on a ring, coefficients drawn at random & \cell linear theory & \cell Where does the amplitude law fail? Is the pattern stable on a longer ring? & \cell Stripes with a sixth-root law, which are unstable on longer rings & \cell \ref{fig:cycle}, \ref{fig:fate}\\
\cell A predator and its prey, published model \citep{Basheer2016} & \cell linear theory & \cell Which properties are not determined by linear theory? & \cell Three parameter sets with the same linear response and stripes of different strength; one stripe of 67 disappears & \cell \ref{fig:spectra}, \ref{fig:design}\\
\cell A neuron, published model \citep{Mauroy2016} & \cell linear theory & \cell Which properties are not determined by linear theory? & \cell Two neurons with the same impedance, of which only one keeps firing after a pulse & \cell S14\\
\cell Stripes of a chemical reaction, published model and test \citep{Waters2025} & \cell fourth-root law, confirmed on three wavelengths & \cell Is the pattern stable on a longer sample? & \cell The stripes are unstable on six wavelengths & \cell \ref{fig:design}f\\
\midrule
\cell Driven circuits of three variables & \cell averaging & \cell How does the amplitude depend on the frequency of the drive? & \cell Oscillations that grow with the frequency of the drive & \cell \ref{fig:escape}\\
\cell Two driven variables with short bursts & \cell a law of the library & \cell Which step of the law is wrong? & \cell A new law, which replaced the old one & \cell S7\\
\cell Driven circuit of four variables & \cell averaging & \cell Was a correct derivation stopped by the rule? & \cell One pulse leads to opposite states at two speeds of the drive & \cell S19\\
\bottomrule
\end{tabular}
\end{table}

\section*{The answer to one question becomes the constraint of the next}
\consequence{Systems that respond identically to small disturbances form different patterns.}

\question{Which properties of a system can change while all predictions of linear theory remain the same?}

Linear stability analysis, called linear theory below, gives the growth rate of a small disturbance of a uniform or resting state at every wavelength \citep{Turing1952,CrossHohenberg1993}. It is exact as long as the disturbance is small, and it does not say how strong the pattern becomes afterwards. Two systems can therefore share every prediction of linear theory and still behave differently. For example, let the strength $A$ of a pattern obey one of the two equations
\begin{equation}
\dot A=\mu A-A^3-A^5,\qquad \dot A=\mu A+A^3-A^5
\label{eq:pair}
\end{equation}
In both, every small amplitude grows at the same rate $\mu$. In the first system the stationary amplitude increases continuously from zero when $\mu$ becomes positive. In the second it jumps to a finite value, and this large amplitude persists down to $\mu=-1/4$, where every small disturbance decays. No measurement of the linear response, however precise, distinguishes the two systems.

The engine finds systems of this kind by solving the inverse problem, in which the behavior that has to stay the same and the property that has to change are given and the parameters of the model are calculated. Let $p$ be the parameter set of a model and $I(p)$ everything that the theory predicts for it, for example the growth rate at every wavelength. Let $G(p)$ be another property, for example the coefficient that limits the growth. A small change $\delta p$ of the parameters leaves all predictions of the theory unchanged if $D_pI\,\delta p=0$, where $D_pI$ is the derivative of the predictions with respect to the parameters. If $G$ varies along such a change, the engine follows it and arrives at two parameter sets $p$ and $p'$ with
\begin{equation}
I(p')=I(p),\qquad G(p')\neq G(p).
\label{eq:freedom}
\end{equation}
This is a formulation of a design or inverse problem. The theory $I$ is the specification that every solution has to meet, and $G$ is the property that can be chosen freely within it. If a model is fitted to the linear response alone, $G$ remains undetermined, because every parameter set of the family fits the same data equally well.

The engine solved this problem for a published model of a predator $v$ and a prey $u$ that also feeds on its own kind \citep{Basheer2016},
\begin{align*}
\partial_tu&=D_u\partial_x^2u+(1+c_1)\,u(1-u)-\frac{uv}{u+\alpha v}-\frac{c\,u^2}{u+d},\\
\partial_tv&=D_v\partial_x^2v+\delta_v\,v\left(\beta-\frac vu\right).
\end{align*}
The prey multiplies up to a limit set by its food, and it is reduced by the predators, third term, and by cannibalism, fourth term. The predators multiply at the rate $\delta_v$ up to a number proportional to the available prey. Both populations spread in space, the predators much faster than the prey. Below a threshold both are distributed uniformly. Above it a stationary pattern forms, in which regions with many and with few animals alternate, and its amplitude $A$ obeys
\begin{equation}
\mu A+g_3A^3+g_5A^5+g_7A^7+\dots=0 ,
\label{eq:amplitude}
\end{equation}
where $\mu$ is the growth rate of the critical disturbance. The engine calculates the changes of the parameters that leave the growth rate $\sigma(k)$ the same at every wavenumber $k$, and it follows the coefficients along these changes until one of them vanishes.

\begin{figure}[tp]
\centering
\includegraphics[width=0.90\textwidth]{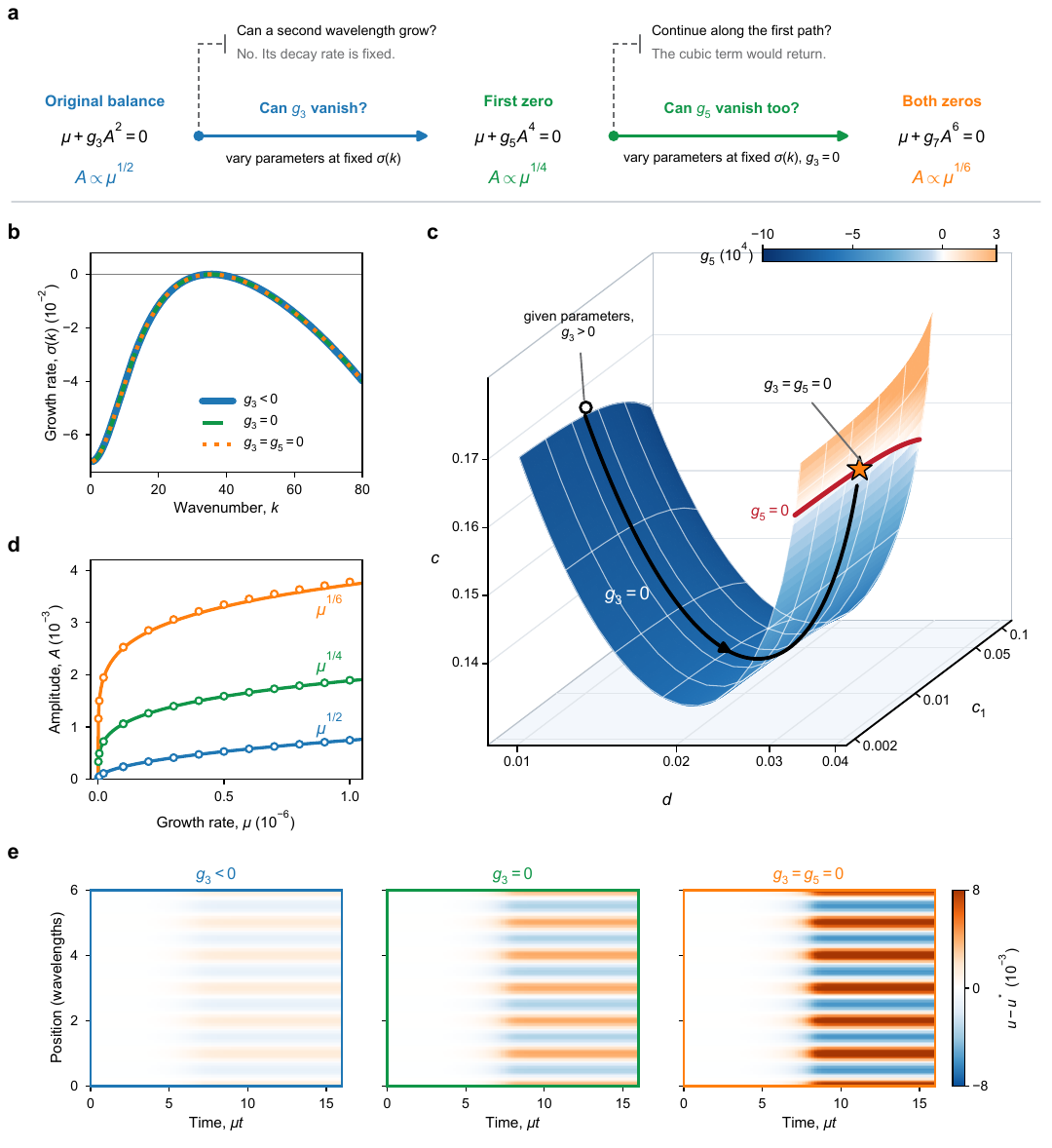}
\caption{\textbf{Three amplitude laws at the same linear response.}
\textbf{a}, Course of the investigation. Each question asks whether the coefficient that limits the growth can vanish, and the first answer becomes a constraint of the second question. Dashed lines, alternatives that the engine excluded.
\textbf{b}, Growth rate $\sigma(k)$ of small disturbances at three parameter sets of one predator--prey model. The three curves coincide, so that linear theory does not distinguish the three systems.
\textbf{c}, Parameter sets with this growth rate and a vanishing cubic coefficient, as a surface in the space of the parameters $c_1$, $d$ and $c$; the other parameters follow from the constraints. Color, quintic coefficient $g_5$; red line, $g_5=0$. Circle, parameter set from which the engine started, a short distance from the surface; black line, path followed by the engine to the simultaneous zero of both coefficients (star).
\textbf{d}, Amplitude of the stationary pattern against the growth rate, in the colors of \textbf{b}. At the same growth rate the three patterns differ in strength. Lines, Eq.~\eqref{eq:amplitude}; circles, full equations.
\textbf{e}, Prey density in the full equations after the same small random disturbance, at the same growth rate $\mu=10^{-6}$ and on the same sample of six wavelengths. Color, deviation $u-u^*$ of the prey density from its uniform value $u^*$: orange, more prey; blue, less prey; white, uniform value. The color scale is the same in the three panels, and deviations above $8\times10^{-3}$ have the darkest orange. The color of the frames marks the parameter sets as in \textbf{b}.}
\label{fig:spectra}
\end{figure}

The growth rate depends on only five combinations of the eight parameters, so that three independent directions remain in which the parameters change and the entire curve $\sigma(k)$ does not. The engine moves only in these directions, and for this reason the three curves in Fig.~\ref{fig:spectra}b coincide. At the parameter set from which the engine started, $g_3$ is positive and the pattern appears abruptly. Along one of the three directions $g_3$ decreases and passes through zero before any parameter has changed by 1\%. Beyond this point $g_3$ is negative, and the pattern grows gradually according to the square-root law. At the point itself the growth is limited by the term with $g_5$, and the pattern follows the fourth-root law (Fig.~\ref{fig:spectra}a).

The fourth-root law holds as long as $g_5$ differs from zero. The engine cannot look for the zero of $g_5$ on the same path, because $g_3$ would differ from zero again as soon as the path continues. It therefore added the equation $g_3=0$ to the properties that have to stay the same. The parameter sets that keep both the growth rate and $g_3=0$ form a surface in the parameter space of the model (Fig.~\ref{fig:spectra}c). The black line is the path of the engine on this surface. Along it $g_5$ is negative at first and reaches zero at the star, where both coefficients vanish. There the growth is limited by the seventh-order term, and the amplitude follows the sixth-root law. The two steps give
\[
A\propto\mu^{1/2}\ \longrightarrow\ A\propto\mu^{1/4}\ \longrightarrow\ A\propto\mu^{1/6}.
\]
The second question could only be asked after the first had been answered, because it concerns the parameter sets that the first answer describes.

The model has the same growth rate at every wavelength for the three parameter sets, and the same random disturbance first grows at the same rate for all of them. The growth stops, however, at different strengths of the pattern (Fig.~\ref{fig:spectra}d,e). Under the square-root law the cubic term stops it while the pattern is still weak. Where this term is absent, the pattern grows until the fifth-order term is large enough to stop it, and where both are absent, until the seventh-order term is. At a small amplitude a term of higher order is weaker, so that the pattern becomes stronger with each term that vanishes. The strongest of the three patterns has five times the amplitude of the weakest, and the difference increases toward the threshold. The amplitude thus distinguishes three systems that no measurement of weak disturbances can distinguish, and its power shows which term of the equations limits the pattern. The strength of a pattern can be designed while its wavelength, its threshold and its rate of growth remain the same. When the growth rate is reduced by a factor of 64, the contrast of the pattern decreases eightfold under the square-root law and only twofold under the sixth-root law, so that a system in which both $g_3$ and $g_5$ vanish acquires a pronounced pattern almost immediately above its threshold. The stationary solutions of the full equations confirm the exponent 1/6.

The engine also derived the amplitude laws of 42 published models that form stationary patterns. They describe quantities that react with each other and diffuse, such as chemical substances or populations, and the predator--prey model is one of them. In 17 of the 42 models the engine reached a fourth-root law without changing the growth rate at any wavelength. Waters, Yates and Dawes derived fourth-root scaling for minimal reaction schemes and left the simultaneous vanishing of both coefficients open \citep{Waters2025}, and singularity theory classifies the onsets that such cancellations can produce \citep{Golubitsky1985}. The engine located the simultaneous zero of both coefficients in the parameter space of a published model by treating its own preceding result as an assumption that could fail.

\subsection*{Design of systems that the theory cannot distinguish}

A neuron at rest is usually characterized by its impedance, the response of the membrane voltage to a weak current at every frequency. Like linear theory for patterns, the impedance leaves the response to a strong stimulus open. The Hindmarsh--Rose model \citep{Mauroy2016} describes a neuron by three variables, the voltage of its membrane, a fast variable that ends each voltage pulse and a slow one that adapts to the activity. Under a weak current the neuron stays at rest, and under a sufficiently strong one it fires, that is, it produces voltage pulses. In this model the engine kept the resting voltage and every coefficient of the linearized equations fixed and derived the coordinated change of three parameters that these conditions permit. The change adds a term that vanishes at rest together with its first derivative, so that the impedance of the membrane is the same at every frequency. This term is proportional to the square of the distance of the voltage from its resting value. It is negligible for a weak current and becomes important when a strong pulse carries the voltage far from rest. After a pulse of moderate strength one neuron returns to rest and the other keeps firing (Supplemental Section~S16, Fig.~S14). A recording with weak currents gives the same result for both neurons, whereas a single stronger pulse distinguishes them.

\section*{The engine questions its own confirmations}
\consequence{A test that confirms a law on a small sample can miss instabilities that appear on a longer ring.}

\question{Which instabilities cannot be detected by the test that confirmed the law?}

The amplitude laws of the preceding section were confirmed on a ring with a single stripe. Such a ring provides no information on the stability of a pattern of many stripes, because the distance between neighboring stripes cannot vary on it. This is one of four reasons why a numerical test can confirm a law and leave an instability hidden. The sample can be too short. The stimulus can leave the unstable motion at rest, for example when all elements of a system are pushed by the same amount and the unstable motion moves some of them up and others down. The measured quantity can conceal the motion, as an average does when some elements rise and others fall. Finally, the observation can end before a slowly growing disturbance becomes visible.

The engine calculates the growing disturbances of the confirmed state from the linearized full equations and compares each of them with the test. It examines whether the disturbance fits into the sample, whether the stimulus has a component along it, whether the measured quantity changes when it grows, and whether it grows by at least a factor of $e$ during the observation. For a condition that is violated the engine calculates the smallest change of the length, the stimulus, the measured quantity or the duration that satisfies it, and this change defines the new test. The engine examined 36 systems in this way, with coefficients drawn at random: twelve reactions of two substances that diffuse, twelve waves whose amplitude is limited by saturation, and twelve networks of coupled cells. In 23 of them the original test hid a growing disturbance. The engine designed a new test for each of these systems, and every new test showed the predicted growth (Supplemental Section~S12, Fig.~S15c).

\subsection*{Origin of the hidden instability}

The stability of a pattern of many stripes depends on what happens when their spacing varies slowly along the ring. Without any coupling to the amplitude such a variation spreads and disappears, as a difference in concentration does by diffusion. The rate of this restoring effect is set by $\xi^2$, where $\xi$ is a length that follows from the curvature of the growth rate $\sigma(k)$ at its maximum.

The coupling between spacing and amplitude works against it. The coefficient $g_3$ depends on the local wavenumber of the stripes. Where this wavenumber exceeds its mean value by $\delta k$, the cubic term changes by $g_3'\,\delta k\,A^3$, where $g_3'$ is the derivative of $g_3$ with respect to the wavenumber. The stripes become stronger or weaker there until their relaxation compensates this change. Since the amplitude relaxes at the rate $|\lambda_A|$, it is displaced by $g_3'\,\delta k\,A^3/|\lambda_A|$. This holds also where $g_3$ itself is zero, because the derivative of a coefficient can differ from zero at its zero. In turn, a difference in amplitude between neighboring regions moves the stripes, at a speed proportional to $\beta g_3'A$ times the gradient of the amplitude. For $\beta>0$ this motion increases the initial variation of the spacing.

The number $\beta$ is the strength with which the amplitude acts on the spacing, divided by the strength with which the spacing acts on the amplitude, and it follows from the equations of the model. If the system lowers a free energy, both actions are derived from the same term of this energy, as action and reaction, and therefore they are equally strong and $\beta=1$. In the predator--prey model, which has no free energy, $\beta=1.52$ (Methods).

The two actions contribute the factors $A^3$ and $A$, and the variation of the spacing is amplified with the strength $\beta g_3'^2A^4/|\lambda_A|$. It grows if this strength exceeds $\xi^2$. For a variation with the wavenumber $q$ the changes $\delta A$ of the amplitude and $\delta k$ of the wavenumber of the stripes obey
\[
\partial_t\delta A=-\left(|\lambda_A|+\xi^2q^2\right)\delta A+g_3'A^3\,\delta k,\qquad
\partial_t\delta k=-\xi^2q^2\,\delta k+\beta g_3'A\,q^2\,\delta A .
\]
In each equation the first term is the decay and the second the action of the other quantity (Methods). At the limit of stability both time derivatives are zero, and the elimination of $\delta A$ gives $(|\lambda_A|+\xi^2q^2)\,\xi^2=\beta g_3'^2A^4$. The variation grows if $q$ is smaller than the solution $q_c$ of this equation,
\begin{equation}
q_c^2=\frac{\beta\,g_3'^2A^4-\xi^2|\lambda_A|}{\xi^4}.
\label{eq:length}
\end{equation}
A variation with a small wavenumber extends over many stripes, and only a long ring has room for it. The longest variation on a ring of length $L$ has the wavenumber $2\pi/L$, so that the pattern is unstable on every ring longer than $2\pi/q_c$. Equation~\eqref{eq:length} therefore gives the size that a test must have.

When the pattern becomes weaker, the first term of the numerator decreases as $A^4$. Under the fourth-root law $|\lambda_A|$ decreases as $A^4$ too, and a stable pattern remains stable. Under the sixth-root law $|\lambda_A|$ decreases as $A^6$. The amplitude then relaxes so slowly that a small variation of the spacing displaces it strongly, and in a sufficiently weak pattern the amplification prevails. The cancellation that produces the sixth-root law therefore also removes the leading part of the restoring effect.

\subsection*{A final state excluded by the theory}

\begin{figure}[tp]
\centering
\includegraphics[width=0.87\textwidth]{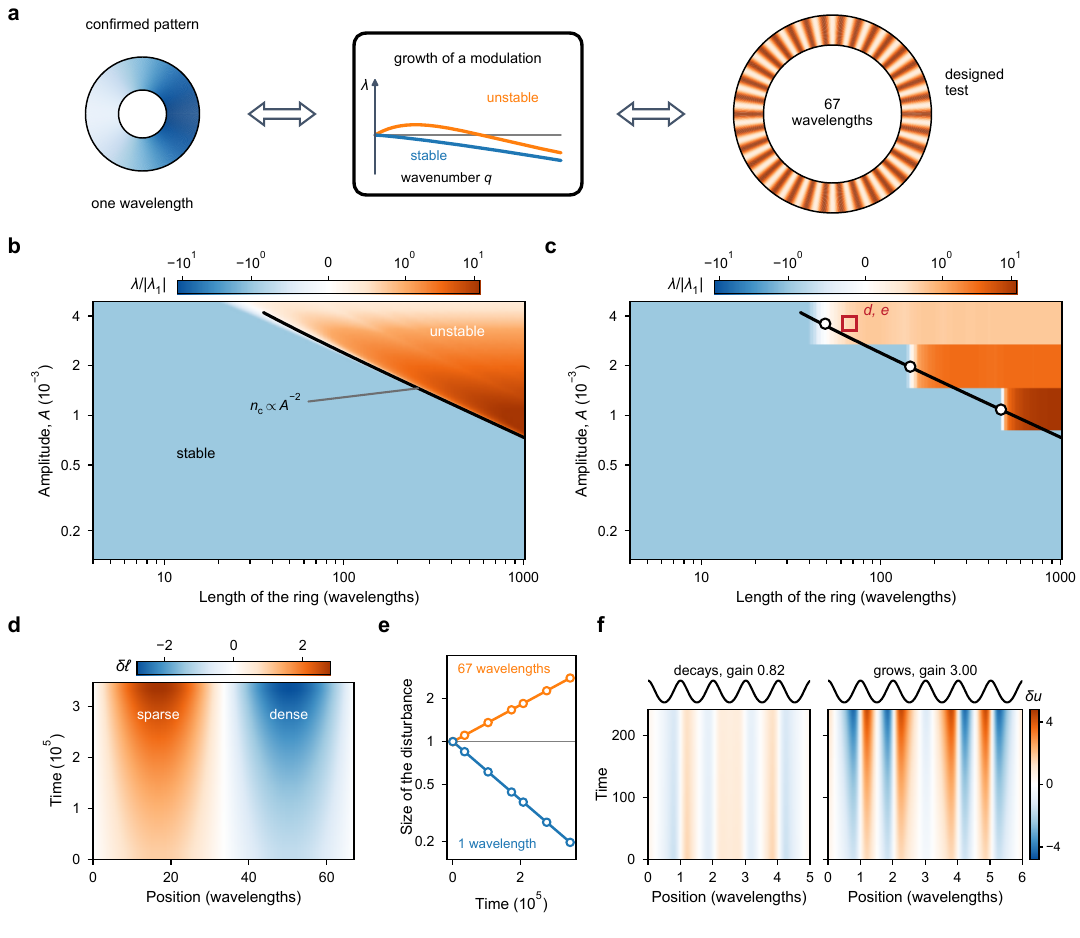}
\caption{\textbf{Instabilities of confirmed patterns on longer samples.}
\textbf{a}, Schematic of the new test. Left, the ring of one wavelength on which the pattern with the sixth-root law was confirmed. Center, growth rate $\lambda$ of a modulation against its wavenumber $q$. The pattern is stable if every modulation decays (blue) and unstable if long modulations grow (orange). Right, the ring chosen by the engine, which is long enough for a growing modulation.
\textbf{b}, Derived growth rate $\lambda$ of the fastest modulation, relative to the relaxation rate $|\lambda_1|$ of the leading disturbance on one wavelength, against the length of the ring and the amplitude of the pattern. Blue, all modulations decay; orange, at least one grows. Black line, shortest unstable ring according to Eq.~\eqref{eq:length}; its length $n_{\rm c}$ in wavelengths increases as $A^{-2}$ when the pattern becomes weaker.
\textbf{c}, The same quantity calculated from the linearized full equations at six amplitudes, each shown as a horizontal band. Black line, as in \textbf{b}; circles, shortest unstable rings in the full equations; square, ring and amplitude of the test shown in \textbf{d} and \textbf{e}.
\textbf{d}, Change $\delta\ell$ of the distance between neighboring stripes on the ring of 67 wavelengths, in units of its largest initial value. Orange, the stripes move apart; blue, they move together.
\textbf{e}, Size of the disturbance relative to its initial size, on 67 wavelengths and on one. Lines, derived rates; circles, full equations.
\textbf{f}, The chemical stripes of ref.~\citep{Waters2025} (curves at the top) and the evolution of a small disturbance $\delta u$ of these stripes on five and on six wavelengths, in units of its initial size. The gain is the ratio of the final to the initial size of the disturbance.}
\label{fig:design}
\end{figure}

Figure~\ref{fig:design} shows the consequence for the stripes of the predator and its prey. A pattern is stable if every slow variation of its spacing decays. Figure~\ref{fig:design}a shows two rings, each a line with its ends joined, in which the color is the density of the prey. A ring of one wavelength has no room for a slow variation, so that the pattern with the sixth-root law passed its first test. A longer ring has room for slower variations, and on a sufficiently long ring one of them grows (Fig.~\ref{fig:design}a).

The maps in Fig.~\ref{fig:design}b,c show whether the pattern is stable for each length of the ring and each amplitude of the stripes. In the blue region every variation decays. In the orange region at least one variation grows, and the pattern is unstable. The black line between the two regions is the shortest ring on which the instability appears, Eq.~\eqref{eq:length}. This ring becomes longer when the stripes become weaker. A test closer to the threshold, where the amplitude law is more accurate, therefore needs a longer ring to detect the instability. The map in Fig.~\ref{fig:design}b is derived from the amplitude equation, the map in Fig.~\ref{fig:design}c is calculated from the full equations, and both have the same boundary.

For the new test the engine chose a ring of 67 wavelengths, which lies in the orange region (square in Fig.~\ref{fig:design}c). Figure~\ref{fig:design}d shows how the distances between neighboring stripes change on this ring. On one side the stripes move apart, on the other side they move together, and the difference increases with time. The disturbance grows at the predicted rate, whereas on the ring of the first test it decays (Fig.~\ref{fig:design}e). The first test had confirmed the amplitude law of a pattern that is unstable on a longer ring.

A separate calculation of the long-time evolution shows that the ring loses one stripe (Supplemental Section~S17). The stripes become weaker where they are dense, until one of them disappears, and the system settles in a pattern of 66 stripes with twice the amplitude of the original 67 (Supplemental Fig.~S17). Linear theory excludes this pattern, because a small disturbance with 66 wavelengths decays and only a disturbance close to 67 grows. The pattern exists because the cubic term, which is zero for 67 stripes, supports the slightly wider spacing of 66 (Methods). On a surface the same stripes break up into spots almost 2,000 times faster than on any ring (Supplemental Section~S12).

The engine examined all patterns that it had derived for the 42 published models in this way. In four of these models, the predator--prey model among them, a pattern that had passed its test on one wavelength is unstable on a longer ring (Supplemental Section~S17).

\subsection*{Limits of a published confirmation}

Waters, Yates and Dawes studied a simple model of a chemical reaction, in which two substances with different diffusion coefficients form stripes. They derived a fourth-root law for the amplitude of these stripes and confirmed it in simulations of three wavelengths \citep{Waters2025}. Three wavelengths are sufficient to determine the amplitude, but they exclude a gradual variation of the spacing. According to the calculation of the engine such a variation decays on five wavelengths and grows on six. The full equations confirm both statements. Figure~\ref{fig:design}f shows a small disturbance of the stripes on each of the two rings. On five wavelengths it fades, and on six it becomes stronger with time, so that the published stripes are unstable on a sample only twice as long as the one on which they had been confirmed. The required length increases toward the threshold, so that a test closer to the onset needs a larger sample (Supplemental Table~S17).

\FloatBarrier
\section*{The engine forecasts which confirmed states survive}
\consequence{Close to the threshold, where the sixth-root law becomes exact, its pattern is unstable on a long ring.}

\question{Which amplitude laws remain stable on long samples as the threshold is approached, and what replaces an unstable pattern?}

\begin{figure}[tp]
\centering
\includegraphics[width=.84\textwidth]{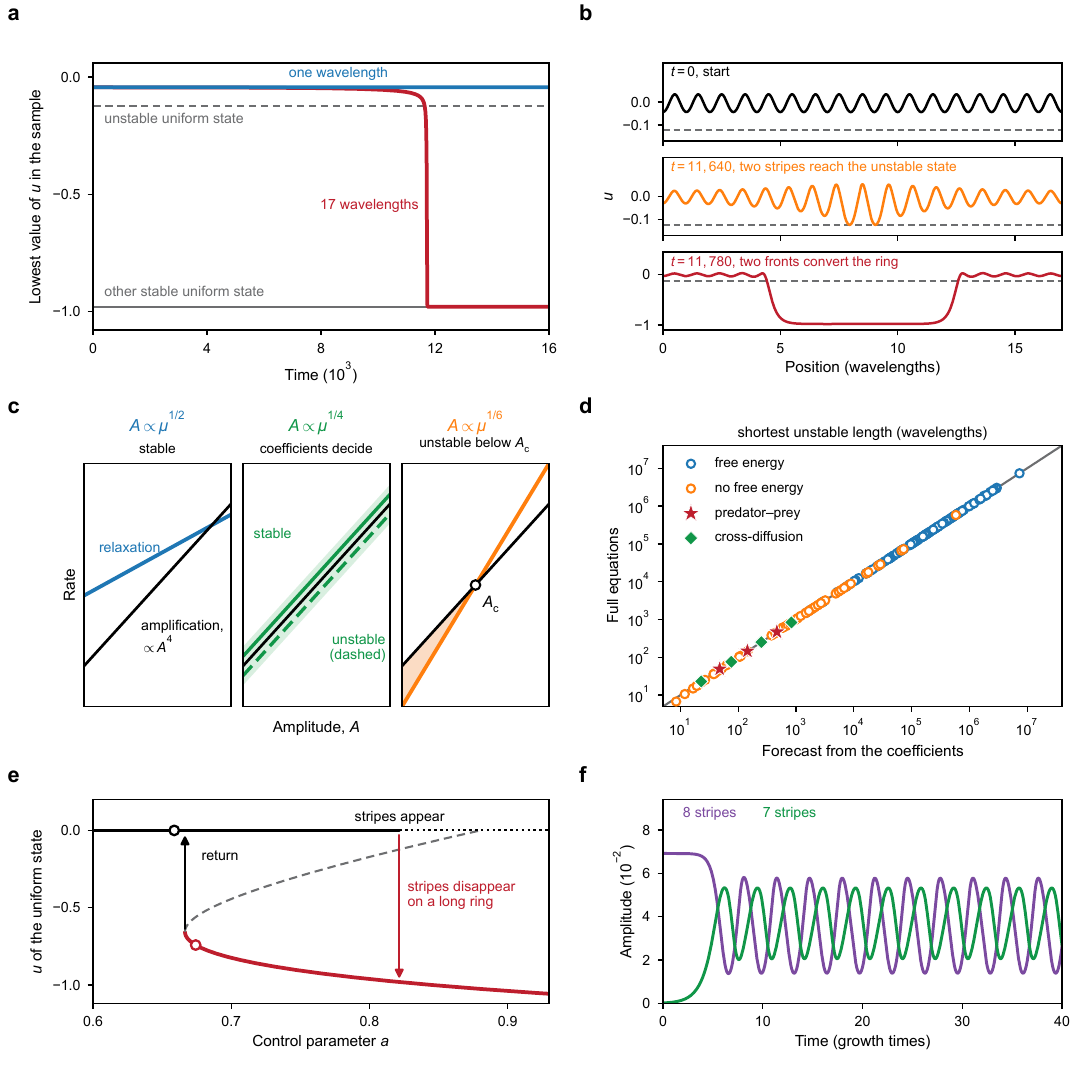}
\caption{\textbf{Instability of patterns with the sixth-root law on long samples.}
\textbf{a}, Lowest value of the concentration $u$ at a parameter set drawn at random, on one wavelength (blue) and on 17 (red), in the full equations. Both start from the confirmed pattern with the sixth-root law and a disturbance of one percent.
\textbf{b}, The ring of 17 wavelengths at the start, when two stripes reach the unstable uniform state (dashed), and while the system switches. The scale of the lowest panel is larger.
\textbf{c}, Schematic comparison of two rates for the three amplitude laws, on logarithmic scales: the rate at which the amplitude relaxes (colored) and the rate at which a slow variation of the pattern is amplified (black). The pattern is stable on long samples where the colored line lies above the black one. Close to the threshold, at small $A$, this is always the case for the square-root law. For the fourth-root law the lines are parallel, and the coefficients of the model decide which one is higher (solid, stable; dashed, unstable; shaded, possible positions). For the sixth-root law the black line is higher at all amplitudes below $A_{\rm c}$ (shaded).
\textbf{d}, Length of the shortest ring on which a pattern is unstable, calculated from the full equations, against the forecast from the coefficients of the equations. On the gray line both agree. Circles, 192 patterns with the sixth-root law at 74 parameter sets drawn at random, in the models that lower a free energy (blue) and in the model without a free energy (orange). Stars, the predator--prey model. Diamonds, the model with cross-diffusion \citep{Gambino2016}, whose fourth-root pattern is unstable.
\textbf{e}, Uniform states at the parameter set of \textbf{a} and \textbf{b} against the control parameter. Black, state from which the stripes grow; red, state that replaces the stripes. Solid, stable; dashed and dotted, unstable. The stripes appear at $a=0.8217$. After their disappearance the system stays in the new state until $a$ falls below 0.6665. Circles, final states of the full equations when $a$ is reduced to 0.674 (red) and to 0.659 (black).
\textbf{f}, Amplitudes of the patterns with eight and with seven stripes on a ring that started with eight stripes, in the full equations without any drive. The two patterns replace each other periodically, and the alternation continues to the end of the calculation. One growth time is the time in which the initial disturbance grows by a factor of $e$.}
\label{fig:fate}
\end{figure}

Equation~\eqref{eq:length} holds for every amplitude law. If the term with $A^n$ limits the growth, the amplitude relaxes at a rate proportional to $A^{n-1}$, while the first term of the numerator is proportional to $A^4$ in every model. Close to the threshold $A$ is small, and the term with the lower power prevails. Under the square-root law the restoring term is proportional to $A^2$ and prevails. Under the fourth-root law both terms are proportional to $A^4$, and the coefficients of the model decide. Under the sixth-root law the restoring term is proportional to $A^6$, and the amplification prevails (Fig.~\ref{fig:fate}c). Every pattern with this law, with $\beta>0$ and $g_3'\neq0$, is unstable on a long sample when its amplitude lies below
\begin{equation}
A_{\mathrm c}=\left(\frac{\beta\,g_3'^2}{6\,\xi^2|g_7|}\right)^{1/2}.
\label{eq:fate}
\end{equation}
In a system that lowers a free energy $\beta$ equals one, and every choice of its parameters with $g_3'\neq0$ leads to the instability (Methods). An amplitude law is an expansion for weak patterns and becomes exact at the threshold, so that a test of the law is usually made as close to the threshold as possible. For the sixth-root law this is the region in which the pattern is unstable on a long sample.

The instability does not require that the two coefficients vanish exactly. In the predator--prey model four coefficients of the reaction were changed one at a time, by half a percent to several percent. The stripes remain stable on one wavelength and unstable on long rings. These stripes are not weak, because the density of the prey varies by almost half of its mean value (Supplemental Section~S12). The instability therefore occupies a region of parameters around the point at which both coefficients vanish.

For the fourth-root law Kao and Knobloch derived the condition of stability from the amplitude equation with a quintic term \citep{Kao2012}, and the comparison of powers reproduces it for $n=5$ (Methods). Related instabilities were studied by Just et al.\ \citep{Just1998}, and the walls of a finite sample can alter the onset of a pattern \citep{Woolley2022}. Where $g_5$ vanishes as well, the quintic term on which this condition rests is absent. The other coefficients then no longer decide the outcome, as long as $\beta$ is positive and $g_3'$ differs from zero.

\subsection*{Investigation without human intervention}

A model is a set of equations for quantities that react and spread along a ring. A parameter set gives numerical values to all coefficients of a model, and since these values can vary continuously, each parameter set is one point in the parameter space of the model. The dynamic regime is the behavior at this point. It is given here by the amplitude law of the stripes and by their stability on short and on long rings. Different parameter sets of one model can lead to the same regime or to different regimes, and the engine calculates the regime at a given point and the places where one regime changes into another.

The engine received 36 models with 233 parameter sets in total and investigated them without human intervention. Of these models 33 are taken from published papers on pattern formation, each with the parameter set given there. None of them belongs to the 42 models above or had been used in the development of the engine. The other three are general models that can form stripes. In the first a single quantity lowers a free energy, in the second two coupled quantities lower a common free energy, and the third consists of the equations of Fig.~\ref{fig:cycle} for an activator and an inhibitor, which have no free energy. For these three models 60, 40 and 100 parameter sets were drawn at random from fixed ranges (Supplemental Sections~S17 and S18).

None of the published models forms a stationary pattern when one of its parameters is varied by up to a factor of four, and all results of this investigation concern the three general models. The engine derived the amplitude laws at 199 of their 200 parameter sets. From there it changed the parameters until the assumption of a law failed, and it reached systems in which the fourth-root and the sixth-root law hold. The full equations confirmed 262 of these 273 further laws. The engine then calculated what these confirmations could not have shown, and at six parameter sets it found patterns that are unstable on a longer ring. It chose the rings, the disturbances and the durations of the new tests, and the full equations confirmed every forecast that could be tested.

After these tests 400 further parameter sets of the same three models were drawn. For the patterns at these parameter sets, and at 193 of the original ones, the engine calculated $\xi$, $g_3'$, $\beta$ and the coefficient that limits the growth from the equations, forecast from these numbers whether the pattern is stable on long rings, and compared the forecast with the full equations. Each forecast concerns one point in parameter space, given by a parameter set and a distance from the threshold, and states whether the stripes at this point are stable on every ring or unstable on longer ones. The engine made 1,804 forecasts, and the full equations confirmed all of them. Of these forecasts 1,231 concern 358 parameter sets that were drawn at random after the tests (Supplemental Table~S29). The sixth-root patterns follow the rule derived above. Those with $\beta>0$ and an amplitude below $A_{\mathrm c}$, at 74 parameter sets, are all unstable, and the four with $\beta<0$ are stable. Figure~\ref{fig:fate}d compares the forecast length of the shortest unstable ring with the length calculated from the full equations. The points follow the line of equal values from rings of a few wavelengths to rings of several million, so that the coefficients of the equations are sufficient to predict the size of the sample on which a pattern is lost.

\subsection*{The engine follows an instability to its end}

One of the parameter sets drawn at random for the activator and the inhibitor is that of Fig.~\ref{fig:cycle}. On a ring with one wavelength its sixth-root pattern is stable, whereas in the last part of the run a pattern of 17 stripes disappeared completely (Fig.~\ref{fig:fate}a,b). The stripes first become slightly stronger in one part of the ring and slightly weaker in the other, and for a long time this difference is hardly visible. Then two neighboring stripes cross a limit beyond which the system falls into another stable state, a uniform one. Two fronts start from this place and run around the ring in opposite directions, and behind them no stripe is left. The collapse takes less than a fortieth of the time that led to it. On a ring of one stripe the same disturbance decays, so that the confirmation of the law did not indicate the collapse.

The stripes do not reappear when the control parameter $a$ is reduced to the threshold at which they had formed. Figure~\ref{fig:fate}e shows the reason. The system has two uniform states, the one from which the stripes grow (black) and the one that replaces them (red), and over a wide range of $a$ both are stable. Once the system is in the second state, it stays there when $a$ returns to the threshold. It leaves this state only at a much smaller value of $a$, at which the red branch ends, and then it returns to the first state. The full equations confirm this limit from both sides (circles). On one wavelength the stripes grow and decay reversibly when the control parameter is increased and reduced, whereas on 17 wavelengths they disappear just above the threshold, where the law had been confirmed.

For nine parameter sets drawn at random, among them this one, the engine calculated the evolution of the unstable sixth-root pattern, and in all nine the pattern disappeared. Three fourth-root patterns disappeared as well, and in all twelve cases the new state persists when the control parameter returns to the threshold. On two further rings the number of stripes does not become constant. It alternates between 7 and 8 on one ring and between 12 and 13 on the other without any periodic drive (Fig.~\ref{fig:fate}f, Supplemental Section~S18).

\FloatBarrier
\section*{Failure of an approximation reveals new states}
\consequence{Some oscillations grow when the drive becomes faster.}

\question{How does the amplitude of the motion depend on the frequency of the drive?}

The systems of this section are driven circuits. A circuit contains three or four quantities that act on one another around a loop, as genes, neurons or electronic elements do. Left alone, each quantity grows, saturates or decays at its own rate. An external drive makes the couplings between them oscillate. The standard theory of such a circuit is averaging \citep{Sanders2007}. If the drive is fast, the circuit hardly moves within one cycle, and each coupling can be replaced by its average. A coupling that is positive for as long as it is negative then has no effect. The state of a circuit at any moment is given by the values of its variables, and it can be drawn as a point in a space with one axis for each variable. The path of this point in the course of time is called an orbit. A periodic orbit is a closed path, on which the circuit returns to its initial state after every cycle of the drive. The circuits were generated by fixed rules and given to the engine as equations.

Averaging should describe a driven circuit better, the faster the drive is. This expectation rests on the condition that the variables keep their size when the drive becomes faster. The engine asked what happens if the condition fails, and it found oscillations whose amplitudes grow as fractional powers of the driving frequency. One of them occurs in the circuit
\begin{equation}
\dot x_1=m_1x_1-x_1^3-q(t)\,x_3^2,\qquad
\dot x_2=-\bigl(c_2+q(t)\,x_1^2\bigr)x_2,\qquad
\dot x_3=m_3x_3+p(t)\,x_2^2 ,
\label{eq:ring}
\end{equation}
in which $x_1$ acts on $x_2$, $x_2$ on $x_3$ and $x_3$ on $x_1$. Left alone, $x_1$ settles at a finite value, $x_2$ decays and $x_3$ grows. The couplings $q$ and $p$ are switched between $+1$ and $-1$ in a cycle of period $\epsilon$, and each of them is positive for half of the cycle. Averaging removes both couplings, and the three variables no longer influence one another.

The cancellation is not complete, because the state changes slightly between the positive and the negative part of a cycle and a small part of each coupling survives. At ordinary amplitudes this part becomes negligible when the drive is fast. It increases with the amplitude, because the couplings in Eq.~\eqref{eq:ring} contain squares and products of the variables. At a sufficiently large amplitude the surviving part balances the growth and the decay of the variables, and the motion repeats itself in every cycle. A faster drive cancels more completely, and a larger amplitude is then needed to reach the balance. For this reason the oscillation grows when the drive becomes faster.

\begin{figure}[tp]
\centering
\includegraphics[width=0.96\textwidth]{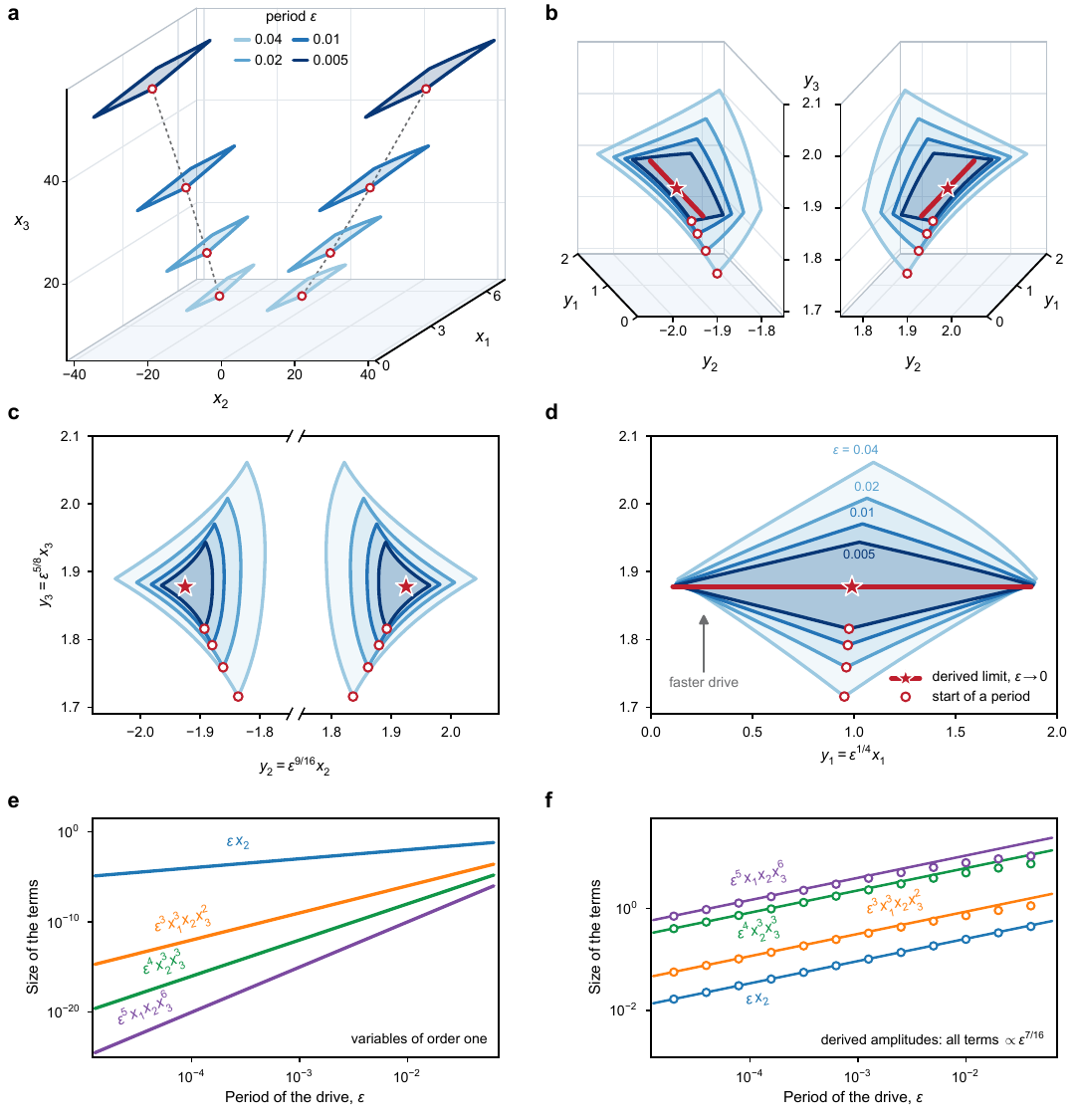}
\caption{\textbf{Periodic orbits that grow as the drive becomes faster.}
\textbf{a}, Two periodic orbits of the circuit of Eq.~\eqref{eq:ring}, each a closed path in the space of the three variables, at four periods $\epsilon$ of the drive. The orbits have four corners, because the couplings are switched four times in each cycle and the state moves along a nearly straight line in between. Circles, state at the start of a cycle. When the drive becomes faster (darker blue), both orbits move away to larger and larger values.
\textbf{b}, The orbits of \textbf{a} after a change of variables. Each variable is divided by the power of the period that the engine derived for it, $y_i=\epsilon^{-\alpha_i}x_i$. In these variables the orbits stay in place, and when the drive becomes faster they approach the limit calculated by the engine (red; star, its starting point). The two orbits are mirror images, $x_2\to-x_2$, and are drawn in mirrored views on the two sides of the axis $y_3$.
\textbf{c},\textbf{d}, Two side views of \textbf{b}. The orbits become thinner when the drive becomes faster. In the limit $y_2$ and $y_3$ are constant and only $y_1$ moves back and forth, so that the closed path becomes a line. In \textbf{d} the two orbits coincide.
\textbf{e},\textbf{f}, Four terms of the change of $x_2$ over one cycle, without their numerical coefficients. If the variables have ordinary size, the first term is much larger than the others when the drive is fast (\textbf{e}). At the derived amplitudes all four terms vary with the same power of the period, and none of them can be neglected (\textbf{f}). Lines, derived scaling; circles, amplitudes of the full equations.}
\label{fig:escape}
\end{figure}

To calculate how large the motion becomes, the engine writes every variable as
\begin{equation}
x_i=\epsilon^{\alpha_i}y_i ,
\label{eq:scaling}
\end{equation}
where $\epsilon^{\alpha_i}$ is the unknown size of $x_i$ and $y_i$ is the value of the variable measured in units of this size. A negative power $\alpha_i$ describes a variable that grows as the period becomes shorter. The motion is periodic if the total change of every variable over one cycle is zero. This change is a sum of products of the variables with powers of the period. A term $\epsilon^kx^m$ varies with the period as $\epsilon^{k+m\cdot\alpha}$, and the largest terms can cancel only if at least two of them in every equation have the same power \citep{Bruno2000,Noel2014,Kruff2021}. This requirement gives linear equations for the powers $\alpha_i$. For the circuit of Eq.~\eqref{eq:ring} their solution is
\[
\alpha=\left(-\tfrac14,\,-\tfrac9{16},\,-\tfrac58\right).
\]
When the period is shortened by a factor of 16, $x_1$ doubles and $x_3$ increases more than fivefold (Fig.~\ref{fig:escape}a).

The change of $x_2$ during one period contains the terms
\[
\epsilon x_2,\qquad \epsilon^3x_1^3x_2x_3^2,\qquad \epsilon^4x_2^3x_3^3,\qquad \epsilon^5x_1x_2x_3^6 .
\]
For variables of ordinary size each of these terms is smaller than the preceding one by at least a factor of $\epsilon$, and all but the first would be neglected (Fig.~\ref{fig:escape}e). At the derived amplitudes all four are proportional to $\epsilon^{7/16}$ (Fig.~\ref{fig:escape}f). A term of fifth order is as large as the term of first order, and a theory that stops at a low order misses the oscillation. The full equations confirmed the three powers to within 0.002 while the period was decreased by more than three orders of magnitude. In the derived units $y_i$ an orbit hardly moves when the drive becomes faster (Fig.~\ref{fig:escape}b--d), so that it can be followed over a wide range of periods (Supplemental Section~S16).

The circuit of Eq.~\eqref{eq:ring} is one of many with such oscillations. For 150 driven circuits of three variables the engine predicted 106 periodic states, and the full equations confirmed 101. In 26 of these states the motion grows as the drive becomes faster, with ten different sets of powers, and almost all of the 26 are unstable. A simulation run forward in time moves away from an unstable state, whereas the derivation finds stable and unstable states in the same way. The engine was therefore applied to 133 other circuits, on which a numerical search had returned no complete branch of periodic states. It predicted 26 states, and the full equations confirmed every one. In more than half of these circuits the motion preserves volume, which means that a group of neighboring initial states occupies the same volume at all later times. No orbit can then attract its neighborhood, and a simulation never settles on a periodic state. Eleven of the 26 states belong to circuits of this kind (Supplemental Section S6).

\subsection*{Unstable states as boundaries between final states}

A system does not settle on an unstable orbit, but such orbits separate the initial conditions that lead to different final states, as the maximum of a potential barrier separates two wells. The engine calculated the position of this boundary, the threshold, for 31 of the derived states. For 26 of them, motions that started on the two sides ended differently, and the threshold followed the derived law. In five of these circuits the threshold increases with the frequency, so that a displacement that is sufficient to change the final state under a slow drive is insufficient under a faster one. For the other five states the motion grew without bound on both sides (Supplemental Section~S16, Fig.~S11). Where a fast drive stabilizes a state, as in power converters, radio-frequency ion traps and driven optical cavities, an orbit of this kind is the boundary that a start-up transient can cross into runaway motion.

\FloatBarrier
\section*{Self-improvement of the engine}

\question{Which step of a derivation is responsible for a failed prediction?}

\subsection*{Replacement of a failed law}

The library contained a law for motions that consist of short bursts. They occur in systems of two variables $u$ and $y$ that act on each other through two oscillating drives $q_0$ and $q_1$,
\begin{equation}
\dot u=u\left[a-bu+g_1q_1(t)\,y^2\right],\qquad \dot y=my+g_0q_0(t)\,u .
\label{eq:mainburst}
\end{equation}
The variable $u$ behaves like the size of a population, because it changes at a rate proportional to $u$ itself. It is extremely small during most of a cycle and grows to a large value within a short time. This burst pushes $y$ back. Without the bursts $y$ would grow without limit. The law states how the duration of the burst depends on the period of the drive, and it also gives the height of the burst and other quantities of the motion. All its 198 predictions for three shapes of the drive had been correct. For a new shape, in which the drive passes through zero as the sum of a linear and a cubic function of time, its exponents for the duration and the height of the burst were wrong (Supplemental Section~S15, Fig.~S7).

\begin{figure}[tp]
\centering
\includegraphics[width=0.97\textwidth]{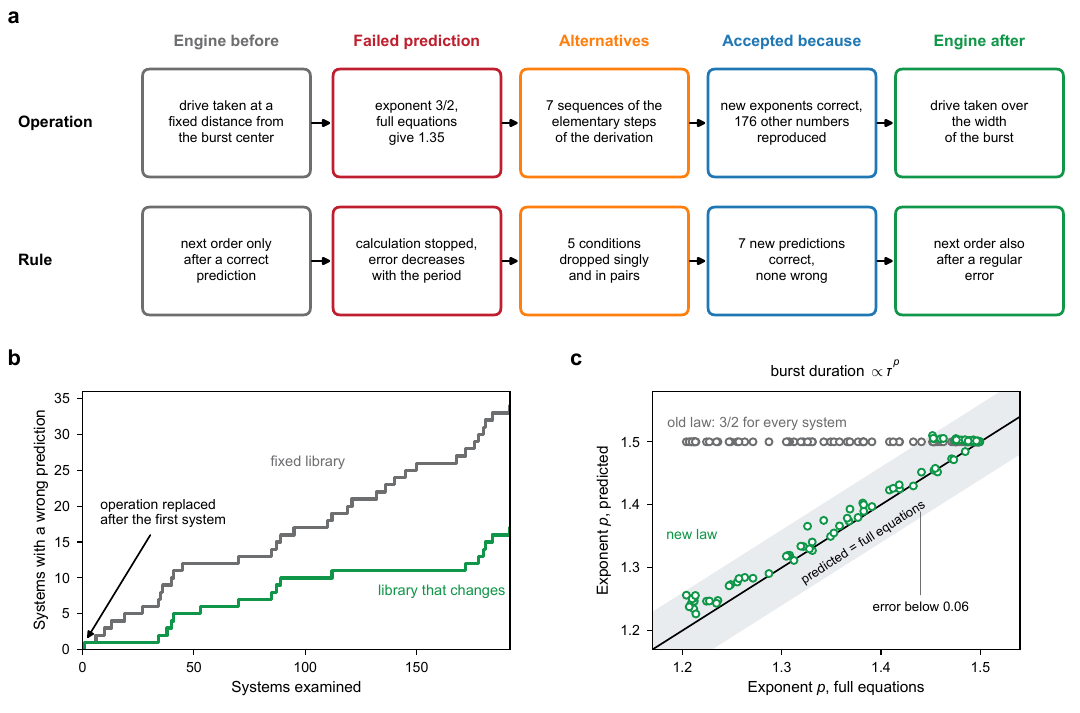}
\caption{\textbf{Self-improvement of the engine.} \textbf{a}, An operation and a rule of the engine before and after a change, read from left to right. Upper row, the operation that calculates the duration of a burst; lower row, the rule that decides whether a calculation is continued. The engine generates the alternatives from the parts of the operation or of the rule and accepts one of them after tests against the full equations. \textbf{b}, Number of systems with a wrong prediction among 192 new systems examined one after another, for the engine with a fixed library (gray) and for the engine that changes its library (green). The operation is replaced after the first system, and at the end 17 systems have a wrong prediction instead of 34. \textbf{c}, Test of the old and the new law. The duration of a burst varies with the period $\tau$ of the drive as $\tau^{\,p}$. Each circle compares the exponent $p$ predicted by a law with the exponent found in the full equations, for one of the 33 systems whose drive has a linear and a cubic part and for one of three pairs of neighboring periods. The old law (gray) gives $p=3/2$ for every system. The new law (green) follows the full equations. On the black line prediction and full equations agree, and within the shaded band their difference is below 0.06 and the prediction counts as correct.}
\label{fig:learning}
\end{figure}

After this failure the engine stopped using the law for the two exponents in systems with such a drive and kept it for all other quantities and systems. Since all its other predictions for this motion were correct, a single step of the calculation had to be wrong. The engine joined the elementary steps of the derivation into every sequence that ends in an exponent and compared each of them with the full equations (Fig.~\ref{fig:learning}a). The old law had taken the drive at a fixed small distance from the center of the burst, whereas a burst responds to the drive over its whole width. A wide burst extends into the region in which the cubic part of the drive dominates, and a narrow one is confined to the linear part. Since a faster drive makes the burst narrower, the exponent itself changes with the period, and no single power describes the bursts. The sequence that agreed best takes the drive over the width of the burst. It predicted the exponents at periods that had not been used for the selection, and it reproduced the 176 other numbers that the old law had given for earlier cases. The engine put it into the library in place of the old law. On six further systems with the same kind of drive the new law was correct in all 66 predictions, whereas the old law gives only one of the twelve exponents among them correctly.

The engine was then compared with a version whose library could not change, on 192 new systems. They have the form of Eq.~\eqref{eq:mainburst}, with eight variants of the two equations, parameters drawn at random and five shapes of the drive. Figure~\ref{fig:learning}b counts the systems with a wrong prediction of the duration. With the fixed library the wrong step is repeated whenever a drive of the new shape occurs. The engine that corrects its library replaced the law after the first system and made half as many errors, 17 instead of 34. Figure~\ref{fig:learning}c shows the origin of the improvement for the drives with a linear and a cubic part. The old law gives the same exponent for every system, whereas the exponent in the full equations differs from system to system. The new law follows these differences, because it takes the width of the burst into account, and it is correct for all 33 systems of this kind. Storing sequences of operations that had succeeded on earlier circuits, with no change of the operations themselves, had almost no effect. With such sequences the engine derived laws for 33 of 144 new circuits instead of 32, and on the circuits solved in both ways it needed 3.7 times longer (median, Supplemental Section~S10). A stored sequence repeats what was done before, and it does not state for which systems it is valid.

\subsection*{Revision of the rule for continuing a calculation}
\consequence{The same pulse leads to opposite states when the drive runs a quarter faster.}

Because computing time is limited, a rule has to decide which calculations the engine continues. The original rule permitted the next order of a calculation if five conditions were satisfied: the first calculation has predicted a threshold, the prediction is on record, the threshold of the full equations is known, the prediction was correct, and its remaining error is proportional to the period of the drive. The engine dropped these conditions singly and in pairs, carried out the stopped calculations that each relaxed rule would have permitted, and compared their predictions with the full equations. Without the first condition some of the new predictions were wrong, and the engine rejected this change. Without the requirement that the prediction was correct the engine continued a calculation that it had stopped, and all seven new predictions were confirmed. The engine adopted this change. An error that is proportional to the period has the form of the next term of the expansion, which shows that the calculation was incomplete and not wrong. Under the revised rule a refuted prediction is a reason to continue whenever its error is proportional to the period (Supplemental Section~S4).

On 40 circuits generated after these records the original rule finds two switches controlled by the speed of the drive. The revised rule finds both of them and a third one, which has two stable states. It consists of four variables, each of which acts on the next through a coupling that oscillates rapidly about zero. A pulse carries this circuit from one state to the other if it exceeds a certain strength, the threshold. Two effects compete at the threshold. The oscillating inputs displace the circuit toward one of the states, and the pulse, which the drive converts into a constant force, pushes it toward the other. In the averaged theory both effects are proportional to the period of the drive, so that they cancel at the same pulse strength at every speed. In the full equations the threshold is higher, and the difference halves when the period of the drive is halved. The averaged theory therefore lacks an effect that depends on the speed, and under the revised rule the engine continued the calculation at the next order. The missing effect arises within a single cycle, because every input acts on a state that the preceding inputs have already displaced. It is weaker than the two others by one factor of the period. At the threshold of the averaged theory the two others cancel, and the missing effect alone decides the final state. It shifts the threshold by an amount proportional to the period. A threshold that depends on the speed lets one pulse lie above it at one speed and below it at another. The engine calculated such a pulse, and in the full equations the same pulse leads to opposite states when the drive runs a quarter faster (Supplemental Section~S20, Fig.~S19). On eight further circuits the engine derived 28 thresholds, and the full equations confirmed all of them.

\FloatBarrier
\section*{The same questions in other systems}

The engine put the same questions to other published models and circuits. Table~\ref{tab:further} lists for each system the assumption that fails or the property that the known description leaves open, and the result. The derivations and the comparisons with the full equations are given in the Supplemental Material.

\begin{table}[htbp]
\centering
\footnotesize
\setlength{\tabcolsep}{5pt}
\renewcommand{\arraystretch}{1.2}
\caption{\textbf{Results of the engine in other systems.} Upper part, models with a threshold; lower part, systems with periodic inputs. The last column gives the section and the figure of the Supplemental Material.}
\label{tab:further}
\begin{tabular}{@{}p{3.7cm}p{4.3cm}p{5.9cm}p{1.6cm}@{}}
\toprule
\cell System & \cell Failed assumption or open property & \cell Result & \cell Supplement\\
\midrule
\cell Neuron, Hindmarsh--Rose model \citep{Mauroy2016} & \cell The linear response leaves the onset of firing open & \cell One change of three parameters joins five transitions between a gradual and an abrupt onset, located separately, into one family & \cell S9, S16, Fig.~S14\\
\cell Two interacting populations that spread in space \citep{Kundu2021} & \cell The growth rate at every wavelength leaves the strength of the pattern open & \cell A second model with the same growth rates, in which the pattern is 34 times stronger and persists below the threshold & \cell S11, S16, Fig.~S5\\
\cell Reaction of chlorine dioxide, iodine and malonic acid, which is controlled by light \citep{Dolnik2001} & \cell The wavelength and its growth rate leave the shape of the pattern open & \cell Honeycombs, stripes and spots at the same wavelength and the same growth rate & \cell S9, S16, Fig.~S14h\\
\cell Electron held by electric and magnetic fields (Penning trap) and driven periodically \citep{Brouard2011} & \cell Two factors of the cubic coefficient differ from zero & \cell An eighth-root law where both factors vanish; the electron keeps 56\% of its motion when the growth rate is reduced a hundredfold & \cell S8, Fig.~S1\\
\cell Network of five coupled cells & \cell A uniform pulse and the mean response show every instability & \cell A growing disturbance that leaves the mean unchanged, and the pulse and the measurement that reveal it & \cell S12, S16, Fig.~S15\\
\midrule
\cell Driven circuit of three variables, one of them damped & \cell A force neglected by averaging has no effect & \cell Two unfinished derivations combined; the force holds the damped variable at a finite value, although averaging predicts that it vanishes & \cell S19, Fig.~S18\\
\cell Intestinal lining, renewed by stem cells, with rates that follow a daily rhythm \citep{Smallbone2014} & \cell The order of two daily rhythms has no effect & \cell From the same initial state the tissue loses its stem cells under one order and is overgrown with them under the other & \cell S7, S16, Fig.~S3c\\
\cell Two interacting modes with two periodic inputs, given without a question & \cell The period of the inputs is negligible & \cell Two questions and two laws for the pulses at which the order of the inputs decides the final state; all 53 predictions confirmed & \cell S13, S16, Fig.~S8\\
\bottomrule
\end{tabular}
\end{table}

\FloatBarrier
\section*{Discussion}

The next scientific question can be calculated. Each condition of a derived law can be written as an equation for the point at which it fails, and the solution of this equation gives the place of the failure, the quantity that is missing there and the calculation that can supply it. The engine put the same question to its approximate laws, to the tests that had confirmed them, to unfinished derivations and to its own rules: where does this cease to be true? This is the question of falsification, and each answer became the starting point of the next investigation.

In this study of a limited number of equations from nonlinear physics the engine obtained four main results. Three of them concern physical systems, at places where the standard theory fails or leaves a property open. The fourth concerns the engine itself.

\textbf{The linear response does not determine the strength of a pattern.} In a published model of a predator and its prey \citep{Basheer2016} the engine kept the growth rate at every wavelength fixed and found the parameters at which the cubic and the quintic coefficient of the amplitude equation vanish together. The stripes at three parameter sets with the same linear response differ fivefold in strength and follow the powers 1/2, 1/4 and 1/6 of the growth rate. A model that is fitted to the wavelength and the growth rate alone therefore leaves the strength of the pattern undetermined. The same freedom can be used for design, because the strong response of a system can be changed while its weak response remains the same. Of two neurons with the same impedance at every frequency, calculated in the Hindmarsh--Rose model \citep{Mauroy2016}, one returns to rest after a pulse and the other keeps firing.

\textbf{A law confirmed on a small sample can belong to an unstable pattern.} Stripes with the sixth-root law pass the test on one wavelength, and on a longer ring they disappear. In every system that lowers a free energy such stripes are unstable on a long sample close to the threshold, which is the region where the law becomes exact. The full equations confirmed all 1,804 forecasts of which patterns survive, and 1,231 of these forecasts concern parameter sets drawn after the first tests. The loss of the pattern is lasting, because the state that replaces it remains when the control is turned back. The equations also give the length of the sample at which a confirmed pattern is lost, so that the size of a test can be calculated in advance.

\textbf{A faster drive can make a motion larger.} Averaging predicts that the effect of a fast drive cancels out, and a higher frequency is the usual way to suppress it. The engine found oscillations that grow with the frequency. In one circuit the three variables grow as the powers 1/4, 9/16 and 5/8, and a term of fifth order is as large as the term of first order, so that an expansion that stops at a low order misses the motion. Most of these oscillations are unstable, and a simulation run forward in time does not settle on them. On 133 circuits a numerical search returned no complete branch of periodic states, and the engine derived 26 states on 19 of them, all confirmed by the full equations. Such states matter although the system never settles on them, because they separate the initial states that lead to different outcomes. The boundary between two outcomes then moves with the frequency according to the same law.

\textbf{The engine improves by correcting its operations.} After the replacement of one failed law the number of wrong predictions on 192 new systems decreased from 34 to 17. The revision of the rule for continuing a calculation led to a circuit in which one pulse selects opposite states when the drive runs a quarter faster, although the averaged dynamics is the same at both speeds. Stored sequences of successful operations gave no such gain. With them the engine derived laws for 33 of 144 circuits instead of 32 and needed 3.7 times longer. A correction applies beyond the system in which it was found, because the conditions of an operation, for example that a variable keeps its size when the drive becomes faster, can be checked in any system of equations, including one that has never been studied.

Two predictions can be tested in the laboratory. The first concerns the fourth-root law. The reaction of chlorine dioxide, iodine and malonic acid forms stripes in a gel \citep{Gaskins2016}. In its equations \citep{Lengyel1991} the cubic coefficient vanishes when the feed parameter $a$, which gives the supply of the activator, reaches 13.8 \citep{Topaz2010}. The contrast of the stripes should then follow the fourth root of the distance from the threshold. At a distance of 0.2\% the concentration of the activator varies by 20\% about its mean, compared with 4\% at $a=10$, where the square-root law holds.

The second concerns neurons with the same impedance. In the standard equations of the nerve membrane \citep{Hodgkin1952} an additional current that vanishes at rest together with its first derivative leaves the impedance the same at every frequency. If this current reaches at most 8~$\mu$A/cm$^2$, the membrane continues to fire at 61~Hz after a pulse of one millisecond, and without the current it fires once after the same pulse. The method called dynamic clamp injects such a current into a living neuron \citep{Sharp1993}, so that the prediction can be tested on a single cell. Both predictions were calculated from the published equations, separately from the investigations of the engine (Supplemental Section~S21, Fig.~S20).

A simulation answers for the parameters, the sample and the initial state that were chosen for it. The stripes with the sixth-root law are stable in every simulation of the sample on which they were confirmed. The derivation gives the place of an effect together with its law. The law then predicts the strength of a pattern at every small growth rate and the size of an orbit at every high frequency, whereas each simulation gives one number for one choice of the parameters.

A program that does research without a person has to decide after every result what to investigate next. In agentic systems based on language models, such as The AI Scientist \citep{Lu2024}, FormalGen \citep{Marom2026} and CASCADE \citep{Huang2025}, this decision comes from a language model. The model proposes an investigation, and the system writes the code, tests the idea and archives what has succeeded as papers, verified models or reusable skills. The engine makes the same decision from the equations. It is deterministic, and the same equations always lead to the same questions. Their number is set by the conditions of the result and does not multiply with the possible combinations of operations: 16 systems of equations drawn at random raised 191 questions, about 12 for each system. When a calculation ends, it shows which term was left out, which property of the system remained undetermined or which step came to a stop, and each of these findings specifies the equation to be solved next. The engine can therefore continue in a system that no paper describes, because its next question depends on the last result and not on the literature.

The engine also solves inverse problems. The usual calculation starts from a system and predicts its behavior. In the opposite direction the behavior is prescribed, and the engine calculates the parameters of a system that has it. The goal of the design comes from the engine's own question, for example in which system the growth rate of small disturbances remains the same at every wavelength although the law that was just derived fails. In the same way the engine designs its numerical tests. It calculates the sample, the disturbance and the duration that reveal what the last test could not show.

Governing equations are known for much of physics and chemistry and for an increasing part of biology. They have mostly been solved for the phenomena that they were written to explain, under assumptions that are printed next to the results. A machine that calculates where each of these assumptions fails can find in the same equations the questions that nobody has asked.

\section*{Methods}

\paragraph*{Programs.} The engine is a deterministic program of symbolic and numerical operations. It contains no language model and calls none. The code of the engine, and the code of the independent programs that solve the full equations, were written with the help of AI assistants (see AI Use Disclosure).

\paragraph*{Results and their conditions.} The engine represents systems $\dot x=f(x,t;p)$, and the corresponding equations of spatially extended systems, as symbolic expressions in the state $x$ and the parameters $p$. Every operation returns a result together with the conditions that it used. A division requires a denominator that differs from zero. The elimination of decaying variables requires positive decay rates. The omission of a term requires that it be small compared with the retained terms. The solution of a system of equations requires a non-zero determinant of its linearization, so that the solution is isolated. A result obtained while other quantities were held fixed carries these restrictions as further conditions.

\paragraph*{From a condition to a question.} For every condition $g(x,p)\neq0$ or $g(x,p)>0$ the engine solves $g=0$ together with the equations that define the state, within the permitted range of the parameters. If $g$ is a product, each factor is treated separately. At a solution, the term that has vanished is removed, the restriction $g=0$ is added to the quantities held fixed, and the original quantity is calculated again from the reduced equations, at the next order if necessary. The result carries new conditions, to which the same procedure is applied. The generation contains no random choice and no language model.

\paragraph*{Operations and their order.} The library contains operations for averaging to first and second order, for the expansion of the map over one period of the drive, for the dominant balance of powers, for changes of scale, for the calculation of steady and periodic states and their multipliers, for the continuation of a state in a parameter, for the reduction to the critical modes, for the calculation of amplitude coefficients, and for the comparison of two derived quantities. Each operation declares the inputs that it requires and the result that it produces. In the calculations on circuits given without a question, the engine always carried out the available operation with the lowest expected computing time, and all intermediate results remained available. Two branches are joined when one of them produces an input that the other lacks.

\paragraph*{Predictions and tests.} A prediction is a number, a sign or a type of motion, recorded with its tolerance before the full equations are solved at the corresponding parameters. The tests integrate the original equations, without averaging or reduction, with step sizes and tolerances that are refined until the result no longer changes. An integration that does not reach a definite end is counted as undecided. The systems used in the tests were generated or selected by fixed rules.

\paragraph*{Exponents of diverging orbits.} The map over one period is expanded as a polynomial in the state and in a fractional power of $\epsilon$. With $x_i=\epsilon^{\alpha_i}y_i$, a term $c\,\epsilon^{k}x^{m}$ carries the power $k+m\cdot\alpha$. In each component of the condition for a periodic state at least two terms must share the lowest power. The engine enumerates the pairs of terms that can do so, solves the resulting linear equations for $\alpha$ in rational arithmetic, and retains a solution if no other term has a lower power and if the balance is unchanged at the next order of the expansion. The amplitudes follow from the leading-order equations and are retained if the linearization of these equations is non-singular. Continuation proceeds in steps of equal arc length. The limiting orbit in Fig.~\ref{fig:escape}b--d is the motion within one period at the leading order in $\epsilon$. The comparison in Supplemental Fig.~S10d uses the same method, the same step and the same tolerance in both sets of variables. The parameters of the circuit of Eq.~\eqref{eq:ring} are $m_1=1.0191$, $c_2=0.6044$ and $m_3=0.5475$, with $(q,p)=(1,1),\,(-1,1),\,(-1,-1),\,(1,-1)$ in the four quarters of a period.

\paragraph*{Independence of derived quantities.} For two derived quantities $A(p)$ and $B(p)$ the engine calculates the null space of $\partial A/\partial p$ and the change of $B$ along it. If $B$ changes, this direction is followed, with $A$ restored at each step, until a condition on $B$ fails or the boundary of the permitted range is reached. For the growth rates of a pattern the quantity held fixed is the pair of functions of $k^2$ that determine $\sigma(k)$, so that the growth rate is preserved at every wavenumber. In the Hindmarsh--Rose model the equilibrium and all entries of the Jacobian matrix are held fixed, and Supplemental Eq.~(S17) is the resulting direction. The five transitions of Supplemental Fig.~S14f were joined by varying the remaining parameters between them and solving along this direction for the zero of the Lyapunov coefficient.

\paragraph*{Amplitude laws.} The coefficients of Eq.~\eqref{eq:amplitude} were obtained by expansion of the stationary pattern in harmonics of $k_c$, elimination of the decaying harmonics order by order, and the solvability condition for the first harmonic. Stationary patterns of the full equations were calculated on one wavelength by Newton's method with a Fourier representation. The local exponents of Supplemental Fig.~S6 are differences of $\ln A$ and $\ln\mu$ between neighboring solutions.

\paragraph*{Parameter sets with the same growth rates.} The model of ref.~\citep{Basheer2016} has the parameters $\alpha$, $\beta$, $c_1$, $c$, $d$, $\delta_v$, $D_u$ and $D_v$. The engine started from $\beta=7.35$, $c_1=0.01$, $c=0.17$, $d=0.01$, $\delta_v=0.32$, $D_u=10^{-5}$ and $D_v=10^{-2}$ at the threshold, $\alpha=1.0622$, where $g_3=1.215$. The coefficient $g_3$ changes its sign at $c=0.16886$ and $d=0.00996$. The simultaneous zero of $g_3$ and $g_5$ lies at $\alpha=0.98486$, $\beta=8.7307$, $c_1=0.009327$, $c=0.16123$, $d=0.03330$ and $\delta_v=0.26939$, with $g_7=-4.206\times10^8$. The surface of Fig.~\ref{fig:spectra}c was calculated by solving the constraints of constant $\sigma(k)$ and $g_3=0$ on a grid of $d$ and $c_1$. The amplitudes of Fig.~\ref{fig:spectra}d are stationary solutions of the full equations on half a wavelength. For Fig.~\ref{fig:spectra}e the full equations were integrated on six wavelengths between reflecting walls from the uniform state with a random disturbance of size $10^{-6}$, which was the same for the three parameter sets.

\paragraph*{Stability of modulated patterns.} The stability of a pattern on a ring of $n$ wavelengths was calculated from the linearized full equations for perturbations $e^{iqx}$ times a function with the period of the pattern, for all $q$ that fit the ring. The amplitude equation used for Eq.~\eqref{eq:length} is
\[
\partial_tA=\mu A+\xi^2\partial_x^2A+g_3|A|^2A-2ia_1|A|^2\partial_xA+ia_2A^2\partial_x\bar A+\dots,
\]
where $a_1$ and $a_2$ are the derivatives of the cubic coefficient with respect to the wavenumber of one of the two modes that enter directly and of the mode that enters as a complex conjugate. Insertion of $A\to(A+\delta A)e^{i\varphi}$ with $\delta k=\partial_x\varphi$ and linearization give the two equations for $\delta A$ and $\delta k$ that precede Eq.~\eqref{eq:length}. Their solution proportional to $e^{\lambda t}$ grows with the rate
\[
\lambda=-\tfrac12|\lambda_A|-\xi^2q^2+\left(\tfrac14\lambda_A^2+\beta g_3'^2A^4q^2\right)^{1/2},\qquad g_3'=2a_1+a_2,\quad \beta=\frac{2a_1-a_2}{2a_1+a_2},
\]
which vanishes at $q_c$. For the model of ref.~\citep{Basheer2016} at the simultaneous zero of $g_3$ and $g_5$, $\xi^2=3.373\times10^{-5}$, $g_3'=-1.785$ and $\beta=1.520$ follow from the equations without adjustment.

\paragraph*{Powers of the amplitude.} If the growth is limited by $g_n|A|^{n-1}A$ with $g_n<0$, the amplitude relaxes at the rate $|\lambda_A|=(n-1)|g_n|A^{n-1}$ close to the threshold. At long wavelengths the growth rate given above behaves as $q^2(\beta g_3'^2A^4/|\lambda_A|-\xi^2)$, so that the pattern is unstable on a sufficiently long sample if
\[
\beta g_3'^2A^4>\xi^2(n-1)|g_n|A^{n-1}.
\]
For $n=3$ the right-hand side dominates at small $A$ and the pattern is stable. For $n=5$ both sides are proportional to $A^4$, and the pattern is unstable if $\beta g_3'^2>4\xi^2|g_5|$. This is the condition of Kao and Knobloch, $a_1^2-a_2^2>4$ in their scaled coefficients \citep{Kao2012}. For $n=7$ and $\beta>0$ the condition is satisfied for every amplitude below $A_{\mathrm c}$, Eq.~\eqref{eq:fate}. If the equations derive from a free energy, the terms with one derivative are the variation of a single term proportional to $|A|^2\,\mathrm{Im}(\bar A\,\partial_xA)$, which gives $a_2=0$ and therefore $\beta=1$. The statement assumes $g_3'\neq0$. The critical amplitude is proportional to $|g_3'|$, and such a system escapes the instability only if $g_3'$ vanishes together with $g_3$ and $g_5$. The same equation shows where the pattern goes. A pattern whose wavenumber differs from $k_c$ by $\delta k$ has the amplitude
\[
\mu-\xi^2\delta k^2+g_3'\,\delta k\,A^2+g_7A^6=0 .
\]
The third term is positive for one sign of $\delta k$. A pattern of another wavelength therefore exists with a finite amplitude even at $\mu=0$, where the sixth-root pattern vanishes. For 66 wavelengths on the ring of 67 this equation gives $A=0.0065$, against 0.0072 in the full equations.

\paragraph*{Design of tests.} For a given stationary state the engine calculates the unstable modes and their growth rates. A mode is observable in a test if it fits into the system, if the stimulus has a component along it, and if the observable registers a component that grows by at least a factor $e$ during the observation. For every unstable mode that violates one of these requirements the engine calculates the smallest change of size, stimulus, observable or duration that satisfies it, and selects the mode with the lowest product of size and duration.

\paragraph*{Investigation of the 233 parameter sets.} The engine receives a file with the equations of the models and their parameter sets. The equations are checked and converted to symbolic form by the public package FieldBridge \citep{FieldBridge}. For every parameter set the program locates the nearest onset of a stationary pattern, derives the amplitude law, lets its assumptions fail at fixed growth rate at every wavelength, and compares each law with the full stationary equations at six amplitudes on one wavelength. The program specifies the growth rate as the quantity to be preserved. The conditions that fail, the coefficients that vanish and the systems in which they vanish are results of the run. The program then calculates the growth rates of all disturbances on longer rings and selects, for every parameter set with an unstable pattern, the pattern whose instability is visible at the smallest product of length and time. Forecasts are recorded before the corresponding calculation in the full equations begins. The comparison of the powers of the amplitude and Eq.~\eqref{eq:fate} are part of the program, like the averaging and the expansions of its library. The engine calculates $\xi$, $g_3'$, $\beta$ and $g_n$ at every parameter set from the equations, inserts them and tests the resulting forecasts. The calculation was started again from the beginning after the choice of the time step had been corrected. The laws at the 233 parameter sets and the tests on four of them were known at that time. The 400 further parameter sets were drawn only afterwards, from distributions fixed before the run, and their 1,231 forecasts test the engine on parameter sets that had not been calculated before.

A second program, which is started by the end of the first, calculates the evolution of each unstable pattern and the limit of stability of the state that replaces it (Supplemental Sections~S17 and S18).

{\small
\paragraph*{Acknowledgments.} This work received no specific funding.

\paragraph*{Author contributions.} V.A.B.\ conceived the study, designed the symbolic and numerical investigations, performed the analysis, and wrote the manuscript.

\paragraph*{Data availability.} The data of all figures and the records of the runs are available on Zenodo \citep{Data}. The public package FieldBridge reads the equations of a model and calculates the onset of its pattern (\url{https://github.com/synthetix-institute/fieldbridge}, version 0.1.0, commit 97b61e2) \citep{FieldBridge}.

\paragraph*{Conflicts of interest.} The author declares no conflict of interest.

\paragraph*{AI Use Disclosure.} Language models, mainly in Claude Code (Anthropic; Claude Fable 5.2, Opus 5.5, Opus 5.6, Haiku 5.5 and Sonnet 5.5) and OpenAI Codex (GPT-6.3), were used for programming, derivations and calculations, literature search, transcription of published equations, figures, and drafting and editing of the text. Google Antigravity (Gemini) was used for editorial review. The engine and the public package FieldBridge~\citep{FieldBridge}, with which it reads the equations of the reaction--diffusion models, contain no language model, and no language model took part in the runs. The author designed the study, verified the derivations and the final text, and takes full responsibility for the manuscript.
}

{\footnotesize\linespread{1}\selectfont
\setlength{\bibsep}{0pt}

}
\end{document}


\begin{center}
{\Large\bfseries Supplemental Material for}\\[8pt]
{\large An engine that derives its own scientific questions}\\[6pt]
{Vladimir A.\ Baulin$^{*}$}\\[4pt]
{\small Synthetix Institute, Keizersgracht 241, 1016 EA Amsterdam, The Netherlands\\
$^{*}$Contact author: \texttt{vbaulin@synthetix.institute}}
\end{center}

\bigskip
\noindent Methods; Sections S1--S21; Figures; Tables; References.

\clearpage
\section*{Methods}
\paragraph{Gap between the two orders of a drive.} Write a driven ring as $\dot z=f_0(z)+\sum_j q_j(t/\tau)F_j(z)$
with zero-mean signals $q_j$ and zero-mean antiderivatives $Q_j$. The first-order averaged flow is
$\dot y=f_0(y)+\tau G(y)$, $G=\sum_{a\neq b}\langle q_aQ_b\rangle DF_aF_b$, a sum of commutators. At a saddle $y^*$
with growth rate $\lambda$ and left eigenvector $l$, a kick of coordinate $k$ at phase $\phi$ switches the outcome at
thresholds whose signed gap is
\begin{equation}
\Delta\kappa(\tau)=\frac{\tau}{l_k}\left[-\frac{l\cdot(G_+-G_-)}{\lambda}+\sum_j\bigl(Q_j^+(\phi)-Q_j^-(\phi)\bigr)\,
l\cdot F_j(y^*)\right]+O(\tau^2).
\label{eq:order_slope}
\end{equation}
For a sign flip of one signal at lead $\theta$, the correlation $\langle q_1q_2\rangle=\pm\tfrac12\cos\theta$ also
reverses and leaves terms of order $\tau^2\cos\theta$; reversal along the same closed path keeps it.

\paragraph{Push along a dividing surface.} For a kick $y_c=y^*+\kappa e_k$ with $l_k=0$, the mean flow carries $y_c$
along $y_0(t)$ to a saddle $y_e$; the adjoint $\psi$, solved backwards from $\psi\sim le^{-\lambda t}$, gives the
signed push
\begin{equation}
P_\pm(\kappa,\phi)=\frac{1}{|\psi(0)|}\left[\int_0^\infty\psi(t)\cdot G_\pm\bigl(y_0(t)\bigr)\,dt
-\psi(0)\cdot\sum_jQ_j^\pm(\phi)\,F_j(y_c)\right],
\label{eq:tangent_push}
\end{equation}
which at $\kappa=0$ recovers Eq.~(\ref{eq:order_slope}). For a single-harmonic drive shared by both orders,
\begin{equation}
P_\pm(\kappa,\phi)=I_\pm(\kappa)+A(\kappa)\cos 2\pi\phi+B(\kappa)\sin 2\pi\phi ,
\label{eq:phase_cancel}
\end{equation}
with $A$, $B$ common to both orders and $I_\pm$ reversing between them; the designed phase solves $P_{\rm rev}=0$ at
the chosen kick.

\paragraph{Second order of averaging.} With $y=z+\tau u_1+\tau^2u_2$ and $\dot z=f_0+\tau g_1+\tau^2g_2$,
\begin{align}
u_2 &= \sum_j R_j V_j + \sum_{a,b} S_{ab}\,DF_a F_b, \qquad V_j = Df_0\,F_j - DF_j\,f_0, \nonumber\\
g_2 &= \sum_{a,j} \langle q_a R_j \rangle DF_a V_j + \sum_{a,b,c} \langle q_a S_{bc} \rangle DF_a DF_b F_c \nonumber\\
&\quad + \tfrac{1}{2}\sum_{a,b} \langle Q_a Q_b \rangle D^2 f_0[F_a,F_b]
+ \tfrac{1}{2}\sum_{a,b,c} \langle q_a Q_b Q_c \rangle D^2 F_a[F_b,F_c],
\label{eq:second_order_avg}
\end{align}
with $R_j'=Q_j$ and $S_{ab}'=q_aQ_b-\langle q_aQ_b\rangle$. The dividing surface $\kappa_c(\pm e)$ at $e=0.004$ and
0.008 gives $\kappa_1=[\kappa_c(e)-\kappa_c(-e)]/(2e)$ with Richardson extrapolation; uncomputed terms of order
$\tau^3$ cancel. On the pool of four fresh families all four designed reversals held (56 statements) and each raised a
residual question; the correction answered three at once (15 statements were confirmed) and the fourth after a solver whose
convergence flag had rejected a steady state with residual $4.4\times10^{-16}$ was replaced by an acceptance on the
residual itself (6 held). The four rings run end to end held 21 statements each (two at unvisited periods $0.00625$
and $0.003125$, and two at close unvisited periods $0.00625$ and $0.005$, where an equal-cost extrapolation arm
registered its own midpoint and overlap verdict from the triggering replay before the second-order move proposed).

\paragraph{Derivation of the small-period law.} (A) Continuation of the periodic orbit of the full equations from
$\tau=0.4$ to 0.025 and measurement of the power of the period carried by each variable, rounded to multiples of one
quarter within 0.03. (B) Rescaling and ordering of every term by its power of $\tau$. (C) Expansion of the cycle map,
first order in closed form by symbolic integration of the leading step equations and of the linear response; second
order by exact polynomial arithmetic, with solvability imposed on the first-order shifts when the first-order
conditions leave part of the state free. Where no closed form exists, the ordered equations are integrated at two
small values of the expansion parameter and extrapolated.

\paragraph{Order of each direction.} Singular values of the cycle map minus the identity at the periodic state of
the ordered equations, measured between $\epsilon=0.02$ and 0.005.

\paragraph{Commutator slope and same-path reversal.} For zero-mean periodic couplings entering the rates jointly
affinely ($\partial^2 R/\partial q_a\partial q_b = 0$), Eq.~(\ref{eq:order_slope}) evaluates $f_0$, $F_j$, $Df_0$,
and $DF_j$ symbolically at every hyperbolic steady state of $f_0$ with one real growing eigenvalue $\lambda>0$ and no
mode slower than $0.1\lambda$. For off-quadrature sinusoidal leads $\theta$, same-path reversal holds the kept
couplings fixed ($q_{\text{even}}=\cos 2\pi s$ or $q_{\text{odd}}=\sin 2\pi s$) and reverses the complementary parity
as $\cos(2\pi s\mp\theta)$ or $\sin(2\pi s\pm\theta)$, preserving $\langle q_a q_b\rangle=\tfrac{1}{2}\cos\theta$
while reversing $\langle q_a Q_b\rangle\propto\mp\sin\theta$. Full-equation checks compute each order's periodic orbit
by Newton's method (rejecting nearly neutral Floquet multipliers) and locate each switching threshold by bisection on
the departure side along the unstable left eigenvector from the midpoint of the two orbits.

\paragraph{Adjoint tangent-kick push and closed-form phase design.} For a signed variable $k$ with $|l_k|<10^{-9}$ at
a hyperbolic saddle $y^*$ of $f_0$, the mean flow $f_0$ is integrated forward from $y_c=y^*+\kappa e_k$ until
$\|f_0(y)\|<10^{-7}$ at $y_e$, and the adjoint $\dot\psi=-Df_0(y_0(t))^\top\psi$ is integrated backwards together
with $\int\psi\cdot G_\pm\,dt$ (adding the tail $l\cdot G_\pm(y_e)/\lambda$). Cases with maximum push below $10^{-6}$
are declined. For single-harmonic shared-parity drives, Eq.~(\ref{eq:phase_cancel}) is solved in closed form on both
branches $\phi=[\operatorname{atan2}(B,A)\pm\arccos(-I_0/\sqrt{A^2+B^2})]/(2\pi)\bmod 1$, retaining designs whose
cancellation residual is below $10^{-12}$, whose reversing order is monotone over $[\kappa^*-0.35,\kappa^*+0.35]$ on
one side of zero with endpoint pushes exceeding $\tau_{\max}\cdot P_{\max}$, and whose non-reversing order keeps one
sign with magnitude at least $3\tau_{\max}\cdot P_{\max}$. Full-equation replays integrate for a fixed physical
horizon of 150 time units (6,000 periods at $\tau=0.025$, 12,000 at $\tau=0.0125$) and require exact ordered agreement
with the stated endpoint signs before bisecting.

\paragraph{Second-order averaging and passing-residual trigger.} Replays of verified reversal claims stated at two or
more distinct periods are scanned inside the engine's post-replay dispatch (via move-level finding hooks scoped
strictly to the newly recorded trial, leaving both earlier history and the proposing calculation's code fingerprint
unchanged) for normalized departures
$c(\tau)=(\kappa_{\text{full}}-\kappa^*)/\tau$ with half-width $u=0.05\,\text{tol}/\tau$; a residual stop is raised
when all $|c(\tau)|>u$ and the intervals overlap, storing the departures in provenance metadata outside the solver
context and appending two unvisited test periods (half and one quarter of the shortest replayed period in the first
autonomous pool, and half and four fifths of that half---$0.00625$ and $0.005$---in the close-period comparison). The
second-order fields $g_1,g_2,u_1,u_2$ of Eq.~(\ref{eq:second_order_avg}) are built symbolically using spectral
zero-mean antiderivatives; the perturbed saddle is accepted directly on its residual ($<10^{-11}$) and proximity
($\le 0.1$), and fixed-point inversion of $z_0+\tau u_1(z_0)+\tau^2 u_2(z_0)=y^*+\kappa e_k$ (declining if
unconverged) with autonomous integration at $\tau=\pm 0.004$ and $\pm 0.008$ yields $\kappa_1$ by Richardson
extrapolation. Full-equation verification integrates the two bracket endpoints $\kappa^*+\kappa_1\tau\pm\tau^2
P_{\max}/|\partial_\kappa P|$ for 150 time units (up to 48,000 periods at $\tau=0.003125$) and checks ordered
endpoint signs; when the two longest unvisited periods are separated by more than four times the longer-period
tolerance, a shared kick halfway between them is registered with opposite predicted sides.

\paragraph{Third-order scales of the short-time residual.} For a linear measurement $w\cdot y$ and two preparations
$A,B=y^*\pm0.1\,v$ with $w\cdot v=0$, $v$ taken from the dependence of the measured value after one period on the
unmeasured directions, the residual is $R=w\cdot[y_A(T)-y_B(T)]-d_1$ with $d_1$ the first-order value, and the
prediction is $R_2=d_2-d_1$ from Eq.~(\ref{eq:second_order_avg}). With $\mathrm{amp}_j$ the amplitude of the $j$th
coupling, $z_A,z_B$ the averaged trajectories and $G_1$ the first-order averaged field,
\begin{align}
S_3=\Big(\frac{\tau\Lambda}{2\pi}\Big)^2\Big[&\frac{\tau}{2\pi}\sum_j \mathrm{amp}_j\big(\|F_j(A)-F_j(B)\|
+\|F_j(z_A(T))-F_j(z_B(T))\|\big)\|w\| \nonumber\\
&+\tau T\max_t\big|w\cdot\big(G_1(z_A)-G_1(z_B)\big)\big|\Big].
\end{align}
For state-independent $F_j$ the change of variables $y=x+\tau\sum_jQ_jF_j$ is exact, $\dot x=f_0(x+\tau\sum_jQ_jF_j)$,
and the third order contains $L_j=JK_j-DK_j\,f_0$ with $K_j=JF_j-DF_j\,f_0$, $C_{jk}=D^2f_0[F_j,F_k]$ and
$E_{jk}=D^2f_0[K_j,F_k]$, $J=Df_0$. Writing $\Delta$ for the norm of the difference of a field between the two
states at the start plus that at the end, and $\Delta_{\max}$ for its largest value along the averaged trajectories,
\begin{equation}
S_{3c}=\tau^3\|w\|\Big[\sum_j\frac{\mathrm{amp}_j}{(2\pi)^3}\Delta L_j
+\sum_{j,k}\frac{\mathrm{amp}_j\mathrm{amp}_k}{16\pi(2\pi)^2}\Delta C_{jk}
+T\sum_{j\ne k}\frac{\mathrm{amp}_j\mathrm{amp}_k}{2(2\pi)^3}\Delta_{\max}E_{jk}\Big].
\end{equation}
Both are counts of sizes and not bounds. A value is held when it lies within $S_3+S_{3c}+10^{-12}$, every integration
being made to a relative tolerance $10^{-13}$; a sign is part of the statement only where $|R_2|$ exceeds the width,
and an integration that does not reach the requested time leaves the statement undecided. The pools used periods
0.025 and 0.0125, launch phases 0, 0.25 and 0.375 (at 0 and 0.25 one first-order displacement vanishes) and
$T=0.5/\Lambda$ and $1/\Lambda$. The three-variable switch is $\dot u=a_1/(1+v^2)-u$, $\dot v=a_2/(1+m^2)-v$,
$\dot m=k(u-m)$ at four parameter points, measured through $u$ and through $v$. Each pool was fixed before any
calculation on it and each registration before the full equations were followed.

\paragraph{Exact variational chain on driven rings.} To automate the stability, onset, vanishing-root and exchange
steps of Supplemental Text (Stability and onset on driven rings), the periodic orbit is continued along parameter segments and the second- and
third-order directional derivatives $B(u,v)$ and $C(u,v,w)$ of the one-period map are integrated directly via exact
variational equations alongside the orbit, giving the Neimark--Sacker cubic coefficient $d$ without finite
differences (requiring sign agreement and $<30\,\%$ discrepancy between tolerances $10^{-12}$ and $10^{-10}$).
Continuous onsets are tested by saturation half-ranges and square-root exponent at a 4:1 distance ratio; abrupt
onsets are tested by departure beyond the crossing and hysteresis persistence at the nearer stable-side distance.
Each integration is capped at 20,000 evaluations per stage. Since the fourth run, the distances from the crossing are
chosen so that the linear growth or decay rate of the swing is 0.005 and 0.02 per unit time, and at a zero of
$\operatorname{Re}d$ the fifth-order coefficient of the normal form is computed and decides the onset. Since the
sixth run, the growth rate $\ln|\lambda|/\tau$ of the orbit at each chosen distance must lie within 50\,\% of its
linear value, or the step stops. Since the seventh, the two distances of the stability statements are
$0.02/|\text{slope}|$ without a cap, must lie on the admissible line, and must give a rate within 50\,\% of $\pm0.02$
and $|g|t\ge2\ln2$ within the replay time; every periodic orbit found by Newton iteration with the variational
equations must also be a fixed point, to $10^{-6}$ per period, of the one-period map integrated without them.

\paragraph{Dominant balance on the cycle map.} The period of the drive is $\epsilon$ times a fixed constant. The map
over one period is computed as a polynomial in the state and in $\delta=\epsilon^{1/q}$, truncated at order $N$, by
integrating the expansion of the flow through the four pieces of the switching cycle with the parameters kept as
symbols. Under $x_j=\epsilon^{\alpha_j}v_j$ a term $c\,\epsilon^{k}x^{m}$ of component $i$ of $P_\epsilon(x)-x$ carries
the power $k+m\cdot\alpha$. The exponents at which every component has at least two terms at its smallest power form
the tropical prevariety of $P_\epsilon(x)-x$, and its vertices are computed exactly: in each component the pairs of
terms that can tie at the minimum are found by linear programming, one pair per component is chosen, the linear system
for $\alpha$ is solved in rational arithmetic, and the solution is kept when no other term lies below the tie. A vertex
is kept as a branch when it is a vertex with the same leading terms at orders $N$ and $N+1$, so that higher orders do
not undercut its balance. No exponent is read from data or taken from a grid. On each branch the leading equations
$L(v)=0$ are solved, roots that coincide to a relative $10^{-5}$ are merged, and a root is stated only when the
Jacobian of $L$ satisfies $\min|\lambda_i|>10^{-4}\max(1,\max|\lambda_i|)$. The statement gives the state
$x=\epsilon^{\alpha}v^*$ and its multipliers, from the eigenvalues of the Jacobian, before the full equations are
integrated. Every branch and every root is limited to 600\,s of wall-clock time.

\paragraph{Logarithmic coordinates and threshold crossings.} For every signed variable $x_j$
satisfying $R_j|_{x_j=0}=0$ with finite limit $R_j/x_j$ at $x_j=0$, non-zero preparations are mapped to
$u_j=2\ln|x_j|$ with conserved discrete $\sigma_j=\operatorname{sign}(x_j)$ and integrated with explicit Dormand--Prince
falling back to stiff Radau and BDF solvers using the exact symbolic Jacobian (clamping exponentials only at unphysical
Newton trial arguments above $138$, far beyond the event threshold $2\ln 10^8\approx 36.84$). A terminal event records
any continuous crossing of $|x|=10^8$ with variable, time and state; unfinished steps and overflows are marked
unresolved rather than escape.

\paragraph{Registration of predictions.} Every prediction is written to a file with its falsifier and
SHA-256 digest before the full-equation integration runs, and every replay is appended without altering earlier
records. Statements are grouped into per-quantity claims; a claim verifies only when statements were confirmed with zero
failures and zero undecided cases, and only a verified claim promotes a move, closes an open question, or triggers
follow-up questions. Domain restrictions after a failure are bound to the code fingerprint of the calculation and its
local imports, survive arbitrary file edits, and lift only when the current code explicitly clears the failed system
or passes an append-only requalification trial. Table~\ref{tab:registrations} lists the registered runs behind the results, with the identifier of
the commit that records each and its outcome, failed and undecided statements included.

\begin{table}[t]
\centering
\footnotesize
\setlength{\tabcolsep}{4pt}
\caption{Registered runs. Each row gives the counts of statements in one record as it was committed: held, failed,
and undecided (an outcome that had not settled or a quantity set aside after a failure). A dash marks a count that was not
recorded. The 52 records contain 5,079 statements that held and 410 that failed.}
\label{tab:registrations}
\begin{tabular}{llrrr}
\toprule
record & question & held & failed & undecided\\
\midrule
\texttt{cb266093} & burst law, quiet orbit and switching kicks, two unseen pairs & 108 & 0 & 0\\
\texttt{c91ef19d} & return-map kick, first run (reading of the full equations at fault) & 12 & 12 & 0\\
\texttt{af697a80} & return-map kick, corrected reading & 74 & 2 & 0\\
\texttt{3a6dbb7b} & signed variables in conserved-sign logarithmic coordinates & 16 & 0 & 0\\
\texttt{3a6dbb7b} & gap between drive orders, sign flip at lead $\pi/6$ & 2 & 1 & --\\
\texttt{2191fc75} & drive-order contrast, first pool (20 rings) & 40 & 0 & 0\\
\texttt{ccf4cfbe} & drive-order contrast, second pool (40 rings) & 30 & 0 & 0\\
\texttt{05db92c5} & gap slope from the equations, sine waveform, three rings & 6 & 0 & 0\\
\texttt{8b02c115} & gap slope, reversal along the same path, three leads & 9 & 0 & 0\\
\texttt{6151b8f0} & exchange at equal spectrum, four systems & 54 & 0 & 0\\
\texttt{8fded15e} & exchange at equal spectrum, nine contrast pairs & 70 & 0 & 0\\
\texttt{9278e26e} & side after a kick along the dividing surface, five rings & 75 & 0 & 0\\
\texttt{2e045bc3} & same, pool on which the push vanishes & 12 & 24 & 46\\
\texttt{89eda1fb} & same, with a floor on the push, five rings & 170 & 0 & 0\\
\texttt{98af0395} & designed launch phase, five rings & 70 & 0 & 0\\
\texttt{031f071a} & residual to second order, four rings (one declined) & 15 & 0 & 0\\
\texttt{9d6f22e3} & controller from the equations, two rings & 14 & 0 & 0\\
\texttt{120e1c01} & next-order move, six rings of six families & 35 & 0 & 0\\
\texttt{244f3f02} & switch between two close periods, two rings & 14 & 0 & 0\\
\texttt{d74aa7c3} & automated stability chain, 44 new rings & 6 & 0 & 0\\
\texttt{e269b38e} & automated stability chain, 74 new rings & 14 & 0 & 0\\
\texttt{b64fb7ff} & automated chain with capped integrations, 122 rings & 162 & 158 & 38\\
\texttt{90a2f801} & chain with rate-chosen distances, 120 fresh rings & 1 & 1 & 0\\
\texttt{90a2f801} & same, the eight crossing rings of the third run & 340 & 26 & 40\\
\texttt{c19120a7} & chain on 24 fresh crossing rings, no carried statements & 743 & 7 & 0\\
\texttt{974c413a} & same with the rate check, 24 fresh crossing rings & 596 & 5 & 0\\
\texttt{974c413a} & same, two repeated rings of the fifth run & 141 & 3 & 0\\
\texttt{ea4d6a20} & same with the stability rule and orbit check, 24 fresh rings & 666 & 0 & 0\\
\texttt{f6cfa943} & composition withheld, 40 rings, arm with the composition & 156 & 2 & 0\\
\texttt{fd551eae} & next order after a failed correction, two rings replayed & 11 & 0 & 0\\
\texttt{f6eb8311} & composition withheld, rerun on 40 new rings, arm with the composition & 113 & 2 & 0\\
\texttt{863af11b} & threshold gap in published switches, four models & 9 & 0 & 3\\
\texttt{3530f89a} & window of a kick tangent to a curved surface, development ring & 25 & 0 & 0\\
\texttt{9bcd8161} & same, 40 rings with a chord (statements on 3) & 114 & 0 & 0\\
\texttt{218ba0a7} & same, a toggle switch and a three-variable switch & 76 & 0 & 0\\
\texttt{afe7a726} & same with its center, 20 switches fixed in advance (statements on 12) & 509 & 0 & 0\\
\texttt{caf52828} & balance on the cycle map, 25 rings, no isolation condition & 36 & 137 & 0\\
\texttt{aea2cd53} & same, isolated roots only, 30 rings (statements on 4) & 7 & 0 & 0\\
\texttt{90e1e6d3} & same code, 150 rings (statements on 42) & 101 & 5 & 0\\
\texttt{8f3186e0} & classifying engine, same 30 rings (statements on 3) & 0 & 10 & 0\\
\texttt{a96a2c9e} & inquiry screen v1, 190 arXiv ODEs (6 timeouts) & 20 & 0 & 7\\
\texttt{034f999a} & inquiry screen v2, 104 disjoint arXiv ODEs & 10 & 0 & 0\\
\texttt{c2578f4d} & structural unification, 5 layouts + 2 controls & 128 & 0 & 0\\
\texttt{3e22dccd} & arXiv filter for unification (0 reached constructor) & 0 & 0 & 0\\
\texttt{869948fe} & exploratory arXiv selection (3 papers, no common question) & 0 & 0 & 0\\
\texttt{d9a7767f} & balance on the cycle map, 133 rings where searches found no orbit & 26 & 0 & 0\\
\texttt{c3f3ba26} & 48 circuits supplied without a question & 102 & 5 & 0\\
\texttt{1ffa5abd} & states followed in scaled coordinates, 120 rings (statements on 11) & 61 & 0 & 0\\
\texttt{235ff22d} & new states at changes of a branch, 200 rings (statements on 6) & 11 & 2 & 0\\
\texttt{848ce93c} & pattern onset in published models, fourth screen & 28 & 0 & 0\\
\texttt{73d75e48} & same, fifth screen & 8 & 0 & 0\\
\texttt{99c2ca2e} & amplitude laws at fixed dispersion, eight laws in seven models & 33 & 8 & --\\
\bottomrule
\end{tabular}
\end{table}

\paragraph{Search of published models.} The curated BioModels set was converted to rate equations with the published
parameter values. States are found by relaxation from the published initial state and random starts; conserved totals
(common left null vectors of the Jacobian) are kept by seeking states within the class of the initial state, and drives
that change a total are excluded, since the left eigenvector of the saddle annihilates the direction along the family
of saddles and the gap keeps its form. The saddle is found by bisecting the segment between two stable states for the
edge of one basin, following the edge and refining by Newton's method. Candidate constants enter the rates affinely,
singly and in pairs; the kicked species maximizes $|l_k|$ times its amount; the three pairs with the largest relative
gap are kept. Saddles with a mode slower than a tenth of the growth rate are declined. Each threshold is found by
bisection on the side of departure of the full driven equations. A candidate holds when the measured gap has the
predicted sign and lies within 10\,\% of the prediction at both periods; it is undecided when a run neither departs nor
settles within $60/\lambda$. The predictions were committed before any test (Table~\ref{tab:registrations}).

\paragraph{Temporal order of the inputs.} The equations of a driven circuit are written as $\dot x=f_0(x)+\sum_jq_j(t/\tau)F_j(x)$, where the signals $q_j$ have zero mean and zero-mean integrals $Q_j$. To first order in $\tau$ the slow motion obeys $\dot y=f_0(y)+\tau G(y)$ with
\[
G=\sum_{a\neq b}\langle q_aQ_b\rangle\,(DF_a)F_b .
\]
Since $\langle q_aQ_b\rangle=-\langle q_bQ_a\rangle$, each pair of inputs contributes the commutator of its vector fields, and reversal of the temporal order changes the sign of $G$. The outcomes are separated by the stable manifold of the saddle $y^*$. A displacement of the variable $k$ crosses this manifold at a value determined by the left eigenvector $l$ of the unstable direction. The shift of the threshold produced by $G$ and by the phase of the drive at the moment of the pulse is given below, together with the second-order average that supplies $Q$ in Eq.~\eqref{eq:speed_threshold}. For the circuit of Fig.~\ref{fig:threshold} the phase of the pulse was chosen so that the first-order shift vanishes at $\kappa_0=0.750$. For slow drives the threshold also follows the instantaneous values of the rates. For two rates modulated a quarter of a period apart, this direct response contributes
\begin{equation}
\Delta\kappa_{\mathrm{lin}}=-\frac{2\lambda\,l\cdot F_b(y^*)}{l_k(\lambda^2+\omega^2)},\qquad \omega=\frac{2\pi}{\tau},
\label{eq:linear_response}
\end{equation}
to the difference between the thresholds of the two orders, where $\lambda$ is the unstable eigenvalue, $l_k$ is the component of $l$ along the pulse and $F_b$ is the second input. The order dependence shown in Fig.~\ref{fig:speed}c is the part that remains after subtraction of Eq.~\eqref{eq:linear_response}.

\paragraph{Drive period and linear response.} To first order in the modulation, the coordinate $u=l\cdot(z-y^*)$
along the unstable direction obeys $\dot u=\lambda u+\sum_j q_j\,l\cdot F_j(y^*)$ for any period, the stable
directions decoupling because $l$ is a left eigenvector. A pulse at time zero departs on the positive side when
$u(0)>-\int_0^\infty e^{-\lambda s}\sum_jq_j(s)\,l\cdot F_j\,ds$. For the registered comparison, $p_a(1+\delta\cos\omega
t)$ and $p_b(1\pm\delta\sin\omega t)$ with the pulse at $\omega t=\pi/2$, the $F_a$ term is common to both senses and
the $F_b$ term gives Eq.~\eqref{eq:linear_response}. When the two senses start from the same point $(p_a,p_b(1+\delta))$
of the loop and run in opposite directions, the $F_b$ term is common and the $F_a$ term gives
$2\omega\,l\cdot F_a/[l_k(\lambda^2+\omega^2)]$, which reduces to the phase term of Eq.~(\ref{eq:order_slope}) at short
periods and decays as $1/\tau$ at long ones. The second-order coefficient was obtained by fitting the measured gap,
less the first-order gap and the linear response, with $c_2\tau^2+c_3\tau^3$ on $\tau L\le1.6$. The largest
amplitude at which the saddle and both stable states persist round the whole loop was found by following them by
Newton's method at 361 points of the loop and bisecting on the amplitude. Pulses were bounded to stay within the
departure surface, which lies at 0.6 of the distance from the saddle to the nearer stable state along $l$. The scan was not
registered in advance.

\paragraph{Onset measurements.} The parameter was swept up and down with the state carried from one value to the
next; the size of a modulation is the half-range of the value of $\ln x_0$ at the start of each cycle in windows of
20 time units, or the ratio of the largest to the smallest population sampled once per cycle over one slow period.

\paragraph{Prior art.} A literature search (December 2026) located the nearest earlier work for each step. Numerical
continuation and the detection of bifurcations of higher codimension along user-chosen curves are standard
\citep{Dhooge2003,Kuznetsov2004}; closed-loop selection of experiments among encoded hypotheses was demonstrated by the
Robot Scientist \citep{King2004,King2009}. Area-proportional effects of closed parameter loops are known from geometric
pumps and reversible ratchets \citep{Sinitsyn2007}, and second-order averaging near separatrices from the theory of slow
passage and high-frequency forcing \citep{Sanders2007}; no work was found on a threshold gap between the two orders of a
drive, on a launch phase solved for so that one order reverses its outcome, or on a switch selected by the speed of the
drive alone at a fixed state and kick. No earlier procedure was found that chooses its next calculation from the
refusals and the fixed-sign residuals of its own previous calculation. For the balance on the cycle map, Newton polygons and power geometry
\citep{Bruno2000}, tropical equilibration of reaction networks, automated and with a check of hyperbolicity
\citep{Noel2014,Kruff2021}, and the persistence of simple zeros of averaged equations
\citep{Sanders2007,Llibre2015} are standard; in slowly driven systems, Newton's polygon of the equation near a
bifurcation gives the fractional power of the adiabatic parameter at which an equilibrium branch is tracked, and with it
the scaling of hysteresis areas as $\epsilon^{2/3}$ at a saddle-node and $\epsilon^{3/4}$ at a pair of pitchforks \citep{Berglund2000}, and dominant balances have been identified from data \citep{Callaham2021}. No work
was found that takes the balance on the one-period map of a fast-switched flow, where it selects negative exponents,
or that tests such derivations on unseen systems with predictions recorded in advance.

\paragraph{From a paper to a question about its equations.}
The broader corpus project used two compilers to read published models. One applied explicit rules to mathematical expressions in the source text. The other used a language model to transcribe variables, equations and parameters into a common form. The two routes produced model specifications, not lists of scientific questions. For the pattern study, agents transcribed the selected papers under the screen's inclusion rules. The subsequent mathematical investigation operated on the transcribed equations without a language model.

A separate operation turns a derivation into a set of possible questions. For example, an amplitude calculation divides by a coefficient and eliminates decaying harmonics. Its result therefore requires the coefficient to be nonzero and the harmonics to decay. The engine considers each requirement separately. If one fails, the calculation retains the equations, the parameter values, the quantities held fixed and the question that the failed approximation had answered. Candidate reductions are then judged by their own conditions of validity. The questions in the main text express these mathematical tests in words.

\paragraph{Classifying engine.} The engine takes closed autonomous ordinary differential equations compiled from
published papers and assigns each model a behavior from its steady states, its bifurcations and its attractors.
Attractors are classified by their Lyapunov exponents; with two vanishing exponents, a recurrence test on a Poincar\'e
section separates tori from non-recurrent drift. Its detectors were corrected 35 times. Each correction was tested on a
held-out set of systems fixed and committed before the corrected code ran, and entered the survey only after that set
passed; the sets that failed are kept with their causes. Some corrections concern what a detector reads. A Hopf
bifurcation is accepted only when the imaginary part of the crossing pair exceeds the change of its real part across
the resolution of the scan. A trajectory that does not settle is no longer called a limit cycle, a label that had been
given to chaotic attractors, but is classified by exponents computed from random orthonormal tangent vectors and
several starts. A trajectory is called converging only if it stays in place as well as slows down, so that a spreading
packet is not. Other corrections concern how states are reached: Newton steps kept inside the domain of the drift,
implicit relaxation for stiff models, an explicit step bounded by the spectrum near rotating stable states, and a count
of states made only at the kinds of point expected. On 378 models the survey formed 50 groups of models with a shared
behavior; 18 were candidates, and 16 were certified by their recurrence across independent archives. All sixteen are
chaos, escape in finite time, slow drift or motion on a torus. A later correction of the certification rule, with its
own held-out set, reduces the certified groups on the same models to five.

The engine was also run on laws whose constants were withheld from it. It found the constant of the law of a swept
write of a bistable element at two strengths of noise (1.143 and 0.769 against 1.145 and 0.784) and, on a cusp written
through three Kerr elements, an offset of about 0.8 with the canceling curvature. On a parametron carried over to a
repressor ring it found the three phases and the third harmonic but gave the time between phase slips 9--23\,\% below
the law, through a defect of its slip counter; this and four further defects were repaired against new withheld
values.

\paragraph{Input and output of each calculation.} Table~\ref{tab:inputs} lists what each calculation of the main text receives, what it returns and how the result was tested.

\begin{table}[t]
\centering
\small
\setlength{\tabcolsep}{4pt}
\caption{Input, output and test of the main calculations. The library of operations is common to all of them. The number of a circuit gives its place in the list of generated circuits. Circuit~9 obeys Eq.~\eqref{eq:ringnine}, circuit~11 the equations in Section~S16, and the equations and parameters of circuit~33 are given in Methods.}
\label{tab:inputs}
\begin{tabular}{p{2.6cm}p{3.9cm}p{4.4cm}p{4.0cm}}
\toprule
calculation & input & output & test in the full equations\\
\midrule
Penning trap & averaged equations, range of three quantities & threshold, the two zeros of the cubic coefficient, their intersection, amplitude laws & stationary amplitudes at four settings, exponents 0.125000024 and 0.125000003\\
Circuit 33 & equations, records of earlier circuits, stopping rule as five conditions & the condition to drop, the shift with speed, the pulse & opposite states at two speeds\\
Fractional powers & equations & powers, positions, growth rates & 101 of 106, 26 of 26 and 61 of 61 states\\
Thresholds & equations, derived repelling state & the variable, the threshold at three periods & Table~\ref{tab:thresholds}\\
Circuits 9 and 11 & equations, 25 operations with a cost for each & order of the steps, the point where two lines join, reduced equations & states and growth rates; reduced equations on 8 of the 16 switched circuits with a periodic state\\
Neuron model & equations, five transition points located in the preceding search & the coordinated change of three parameters, 64 new transition points & 64 of 64 points, 10 of 10 changes of amplitude\\
Two populations & equations, range of the parameters & five quantities, the pair to follow, the new parameters & amplitudes and persistence of both patterns\\
Sixth-root law & equations, growth rates of faint ripples to be preserved & both zeros, the restriction carried forward, the exponents & exponent 0.167 above the smallest amplitudes\\
Instability of patterns & eight laws at the confirmed amplitudes, rings of up to 1024 wavelengths & law, amplitude, disturbance, ring and time & gain 2.78, as predicted; 66 smaller rings below $e$; seven other patterns decay as predicted\\
Hidden instabilities & state, experiment, permitted changes, gain sought & the disturbance and the smallest change & 23 of 23 redesigned experiments; all 37 controls below the gain\\
\bottomrule
\end{tabular}
\end{table}

\paragraph{Comparison with separate operations.} The chain of questions was compared at equal processor time with the same elementary operations carried out without it. On 40 rings under the original stopping rule the chain produced the required switch on none, and the elementary operations on one ring in one of three orders. On 40 further rings under a broader rule the chain produced it on five and the elementary operations on at most one in each order (paragraph \emph{Composition withheld}, Section~\ref{sec:margin}). With 25 separate operations and circuits without a label, the engine derived the averaged description on 7 of 7 and 12 of 12 driven circuits (Section~\ref{sec:blind3_supp}).

\paragraph{Range of the calculations.} Equations given as text are read when they match the grammar of the rings. Averages over infinite time without noise do not contain retention times or switching probabilities. Where the second-order balance has no closed form, as on a ring with a fed amount, the engine measures the order of every direction numerically.

\clearpage
\section*{Supplemental Text}

\paragraph{Models and parameter sets.} In the main text a model is a set of equations, and a parameter set gives numerical values to all its coefficients. The counts and the tables of this Supplement list each parameter set as a separate model. The 200 generated models of Section~\ref{sec:newrun} are parameter sets of three sets of equations, 60, 40 and 100 in the order of Section~S17, and the 400 further models are 120, 80 and 200 parameter sets of the same equations. In the sections on driven systems a driven ring is a circuit whose variables act on one another in a closed loop. In the sections on patterns a ring is a line closed into a circle, along which the substances spread.
\renewcommand{\thesection}{S\arabic{section}}
\setcounter{section}{0}
\section{Stability and onset on driven rings}
\label{sec:chain}

\paragraph{Automated chain.} Finite differences of the cycle map did not resolve the sign of the cubic coefficient
on the fed-amount ring, and on the abrupt-onset rings the unstable modulation exceeded three log units at every
distance within the integration budget. Exact second- and third-order variational equations, with abrupt onsets tested
by hysteresis, reproduce the development rings
(crossings $s=0.810636$ and 0.790262, $\operatorname{Re}d=1.692\times10^{-4}$ against $1.691\times10^{-4}$, roots
$c_1/c_2=0.4525$ and 6.82). On 44 new rings, 43 keep their stability from $A$ to $B$; the crossing ring held 6 of 6 statements (slow frequency 1.2554 against 1.2727 rad per unit time, half-ranges 0.2488 and 0.5099 against 0.25 and 0.50, exponent 0.518). Along single parameters on 74
new rings (the 44 and 30 new), 70 keep their stability on every line, one crosses at a multiplier $-1$ (both
stability statements were confirmed), and the same unseen ring crosses on two further lines with all statements were confirmed and sizes
within 3.3\,\% (14 of 14 in the amended run); two rings stalled in an uncapped integration and were stopped by hand.
No unseen ring reached a zero of the cubic coefficient or an exchange in these two runs.

A cap of 20,000 evaluations on each integration (third run, 122 rings: the two stalled rings, which then finished with
no crossing, and 120 fresh ones) let the chain reach the later steps on unseen rings. Eight of the 120 fresh rings cross
on 17 lines, all by a complex pair at $\omega\tau$ between 0.009 and 0.039, far from the strong resonances; zeros of
$\operatorname{Re}d$ were found on 12 lines, and two registered exchanges change the onset (on one ring, exchanging
$d_0$ and $d_1$ moves the crossing from 0.753 to 0.130 and turns an abrupt onset into a continuous one). All 34
stability statements were confirmed, but only 162 of 320 decided statements were confirmed overall. The replays show two causes. Distances
chosen so that the predicted size stayed below 0.5 put the points so close to the crossing that the swing did not
evolve within 100,000 cycles: 54 of 56 saturation statements failed, 51 of them with the window unchanged over the last
tenth of the run, and exponents near 1 came from swings still growing linearly. At zeros of $\operatorname{Re}d$ the
fourth-root statements failed or were undecided on 25 of 28, the motion leaving the range where the fifth-order
coefficient is positive. The fourth run chose the distances by the linear rate (0.005 and 0.02 per unit time, with no
limit on the size) and computed the fifth-order coefficient at the zeros. On the eight crossing rings of the third run
it found the same 17 lines; 340 of 406 statements were confirmed, 26 failed and 40 were undecided (93\,\% of the decided
statements, against 51\,\%). The departure, saturation and set-start statements, which lie within the range of the
local normal form, held 274 of 279. Of the five failures, two lie far from the crossing on one ring (at $s=1.12$,
beyond $B$, a predicted departure decays; at $s=-0.23$ a start of 0.1 grows to 2.9, so a large attractor coexists with
the orbit), and three are starts before the crossing on another ring that end on a period-three pattern of half-range
1.05 to 1.46. Three lines, on three rings, went from S through C to V or X with every decided statement holding. The
other 21 failures and all 40 undecided cases are statements carried back from the motion beyond the crossing, of
half-range 0.5 to 6, to a distance before it: large motions predicted to persist decayed to the orbit (9), and motions
predicted to return stayed (12); the undecided ones had left the range. Such motions lie outside the local form, and
whether they persist when the control is moved back is a global property. The repairs were designed on these eight
rings, so they are not held out. The fresh set of 120 rings drawn for the held-out test (generator 20261205, committed
before the run) contained no complex crossing and one crossing at $+1$, where the chain stops at C (the stable side
held, the unstable side failed). Against 8 of 120 in the third run's draw, from the same generator code, this has
probability 0.007 under a common rate (Fisher exact test), and on the eight repeated rings the fourth-run code finds the
same crossings, so the difference lies in the draw, and the held-out test of the fourth run is undecided.

\paragraph{Held-out sets drawn until 24 rings cross.} From the fifth run on, a fresh set consists of the first 24
draws of a new generator seed that lose stability through a complex pair on a line the chain takes; the seed, the
rule and two pass marks were registered before the draw, the set was fixed by its SHA-256 digest before the chain ran,
and every run started only after the development rings reproduced (crossings 0.810636 and 0.790262, root 0.4525).
Pass mark 1 requires at least two thirds of the decided statements to hold; pass mark 2 requires a line that goes from
the loss of stability (S) through the onset (C) to a root of $\operatorname{Re}d$ (V) or an onset-changing exchange
(X) with every decided statement of those steps holding. Statements carried back from motions beyond the crossing to
a distance before it were dropped. The sets took 1913, 1920 and 2160 draws (seeds 20261206, 20261207, 20261208), of
which 632, 647 and 711 had a periodic orbit at $A$ and 27, 29 and 26 a crossing.

In the fifth run (\texttt{c19120a7}) 743 of 750 decided statements were confirmed and none was undecided: S 102 of 102, C 153 of
153, V 488 of 495; no exchange changed the onset. Twenty-one of 51 crossing lines, on 12 of the 23 rings that ran,
held every statement; one ring ended in an overflow of the variational equations. The seven failures lie at roots of
$\operatorname{Re}d$ on two rings. Four are departures at the larger distance, where the growth rate of the swing
peaks near 0.006 or 0.012 per unit time and turns back instead of reaching the assumed 0.02. Three are starts of 0.1
before a crossing on one line that jump within the first window to a motion of half-range 1.3 to 1.8: a large state
coexists with the orbit and its basin reaches below 0.1.

The sixth run (registered in \texttt{5aa91cf9}, results \texttt{974c413a}) requires the growth rate
$\ln|\lambda|/\tau$ at every chosen distance to lie within 50\,\% of its linear value, and turns an overflow into a
stop. On its fresh set 596 of 601 decided statements were confirmed (S 95 of 100, C 132 of 132, V 360 of 360, X 9 of 9, the
first exchanges that changed the onset), and 18 of 50 lines on 10 rings held every statement. The rate check stopped
four lines at C and removed two roots. On the two repeated rings of the fifth run it stopped both diagnosed rate
failures; the three coexisting-state starts failed again (141 of 144 held). The five fresh failures were all at S. The
S statements placed their distance at $0.02/|\text{slope}|$ but capped it at 0.05; on two slowly varying lines the
cap held, the registered rates were $10^{-4}$ and $2\times10^{-5}$, and a displacement could not change by the factor
two the statements assert within the replay time (four failures). On a third line the stable side decayed 140-fold as
stated but turned at 1.319 against 1.203. There the periodic orbit found with the variational equations moves by
$7.6\times10^{-4}$ in one period when the map is integrated without them, at tolerance $10^{-12}$; at a maximum step of
$10^{-4}$ both agree to $6\times10^{-5}$, so the integration did not resolve that orbit.

The seventh run (registered in \texttt{a0dffc47}, results \texttt{ea4d6a20}) removes the cap, requires both S
distances to lie on the admissible line, the rate there to be within 50\,\% of $\pm0.02$ and $|g|t\ge2\ln2$ within
the replay time, and requires every orbit at which a statement is made to be a fixed point of the replay map to
$10^{-6}$ per period. Before the run this rule was tried on the three failing lines, which it stops, and on five sound
ones, which it passes. On the fresh set all 666 decided statements were confirmed (S 104 of 104, C 154 of 154, V 405 of 405, X 3
of 3), none undecided, and 23 of 57 crossing lines on 14 of the 24 rings held every statement. Fifty lines ran to the
end; 27 of these have no root of $\operatorname{Re}d$ and no onset-changing exchange and so carry no V or X statements.
The S rule stopped five lines (four off the admissible line, one with rate $-0.0375$ against $-0.02$), two lines
stopped at C at a crossing at $+1$, for which the chain has no normal form, the rate check removed one root, and five
lines lost the orbit before the crossing. The orbit check stopped none. On the three repeated rings of the sixth run
every crossing line now stops at S, as the trial predicted, so no statement is made there. The failures of these
three held-out runs were thus of two kinds: statements the local construction could not support, each turned into a
stop by a rule registered before the next run, and starts that fall into a large coexisting state, which no local
construction foresees and which did not occur on the seventh set.

\section{Order of the drive}
\label{sec:order}

For $\dot z=f_0(z)+\sum_jq_j(t/\tau)F_j(z)$ the gap between the switching thresholds of the two orders is given by
Eq.~(\ref{eq:order_slope}) in Methods. The gap scaled with $\tau$ within 0.1 and 0.07\,\% at $\tau=0.1$ and 0.05.
Removing either link of the directed two-step path collapses both thresholds (six of six zero-gap statements were confirmed);
removing the ring-closing link leaves the gap at $8.90984\times10^{-3}$ against $8.90983\times10^{-3}$. Under a
quadrature sinusoidal drive the slopes $+0.3908$, $-0.2835$ and $-0.1145$ on three fresh families held within
0.29--0.75\,\%. With a sign flip of one signal at lead $\pi/6$ the gap deviated by $-5.03$\,\% at $\tau=0.05$ (outside
the 5\,\% tolerance) and $-2.50$\,\% at 0.025, because the flip also reverses $\langle q_1q_2\rangle=\pm\frac12\cos
\theta$; reversal along the same closed path held at all nine settings (Table~\ref{tab:samepath}).

\begin{table}[t]
\centering
\caption{Relative deviation of the full-equation threshold gap from the commutator prediction at $\tau=0.05$ on three
fresh ring families, when the drive is reversed along the same closed path. The phases $\pi/3$ and $2\pi/3$ have
correlations of opposite sign and give the same deviation.}
\label{tab:samepath}
\begin{tabular}{lcccc}
\toprule
ring family & predicted slope & $\theta=\pi/6$ & $\theta=\pi/3$ & $\theta=2\pi/3$\\
\midrule
three saturating signed & $+0.3908$ & $-0.30\,\%$ & $-0.30\,\%$ & $-0.30\,\%$\\
two saturating, one damped & $-0.2835$ & $-0.30\,\%$ & $-0.30\,\%$ & $-0.30\,\%$\\
fed amount, two saturating & $-0.1145$ & $+0.34\,\%$ & $+0.35\,\%$ & $+0.37\,\%$\\
\bottomrule
\end{tabular}
\end{table}

\section{Kicks on the dividing surface and designed launch phase}
\label{sec:design}

At an equal budget of 212 processor seconds on 32 fresh rings (70 candidate kicks), the commutator slope selected 14
usable intervals from 14 measurements, against 6 in listed order and 10.5 on average over 1000 random orders; the
remaining usable intervals were kicks on the dividing surface. The adjoint push, Eq.~(\ref{eq:tangent_push}), held 75 of
75 statements (50 sides, 25 order comparisons) on five fresh rings. On a pool where the push vanishes identically, 24
statements failed on values of $10^{-19}$--$10^{-16}$; with a floor of $10^{-6}$ on the largest push, 170 of 170 held on
five new rings. Launch phases chosen from Eq.~(\ref{eq:phase_cancel}) gave 70 of 70 statements on five fresh rings at
$\tau=0.025$ and 0.0125 over 150 time units.

\section{Residuals of passing tests and the second order}
\label{sec:margin}

On the worked ring the reversal was at $+0.7732$ ($\tau=0.025$) and $+0.7616$ ($\tau=0.0125$) against $\kappa^*=0.75$,
a departure of $+0.93\pm0.09$ per unit period at both. Second-order averaging gives $\kappa_1=0.882233$, equal to an
independent closed-form expansion to seven figures; the brackets at $\tau=0.025$, 0.0125 and 0.00625 held (zeros
$+0.772115$ against $+0.772056$ and $+0.755518$ against $+0.755514$), the error falling 16.3-fold over a fourfold
reduction of $\tau$. At $\kappa=0.766542$ the two periods select $-1$ and $+1$.

\paragraph{Choice of the stopping rule.} The original rule allowed a more accurate calculation when the observed threshold lay
inside its expected error interval and showed a small, systematic drift. A prediction outside that interval stopped the
investigation. In a retrospective experiment the engine received its earlier records and this rule written as five conditions.
It could drop one or two conditions and examine the reopened calculations, favoring the smallest relaxation that gave new
verified predictions without introducing a failure. Dropping the requirement that the first prediction had succeeded reopened
one circuit, and all seven predictions of the calculation that followed were confirmed. Dropping the requirement that a threshold had been
predicted at all reopened twelve circuits: 41 predictions were confirmed, but on one circuit the calculation placed a switch where
both sides gave the same state, and four predictions failed. The engine selected the first change. On 40 further circuits
the original rule found two switches, the revised rule both of them and one more, on circuit 33, and an earlier, broader rule five.

\paragraph{Further circuits and circuits supplied as text.} On a pool of four fresh families all designed reversals held (56 statements) and raised residual questions; the correction answered three at once (15 statements, including two shared-kick switches). It first declined the
fourth ring, of four saturating signed variables, because the convergence flag of the root finder rejected a
second-order steady state at $\tau=0.008$ whose residual was $4.4\times10^{-16}$. With steady states accepted on their
residual and proximity, a new trial on that ring held 6 of 6 ($\kappa_1=+0.6431$, three $\tau^2$ brackets, and a kick
at $-0.737941$ sent to $-1$ at $\tau=0.025$ and to $+1$ at 0.0125); the refusal stays in the record. On all four
families the residual at the zero of the amplitude fell by a factor of 3.96--4.07 for each halving of the period. Four further rings, given only as the text of their equations, were run end to end with no step called
from outside (84 of 84 statements): two predicting the switch between $\tau=0.00625$ and 0.003125, two between the
close periods 0.00625 and 0.005 (switching kicks $+0.755054$ and $+0.747320$). On the first of the rings switching between 0.00625 and 0.003125
($\kappa_1=-0.6904$) the residual at the zero fell as $3.64\times10^{-5}$, $9.19\times10^{-6}$, $2.31\times10^{-6}$ and
$5.78\times10^{-7}$ over the four periods (ratios 3.97, 3.98 and 3.99), and on the two rings the kicks $-1.253236$ and
$+0.758790$ were sent to opposite sides by the two unvisited periods, where the leading calculation states the same
side at both. On those two rings the midpoint of the extrapolation ($-1.25333$ and $+0.76025$) also fell between the
two verified intervals: there the second-order theory gains a narrow interval for each reversal, not the side of the
kick. On one close-period ring the replay
extrapolation's own ranges at the two periods overlapped, so it could not state a switch; the second-order intervals
were about ten times narrower. Across the eight families (Table~\ref{tab:extrapolation}) the second-order theory hit
28 of 28 intervals (12 of 12 at unvisited periods), extrapolation 6 of 28 (1 of 12), the leading value none.

\begin{table}[t]
\centering
\small
\setlength{\tabcolsep}{3.0pt}
\caption{Second-order theory against linear extrapolation from the same two simulations at equal cost, across all eight fresh ring
families (four from the first residual pool at $\tau\in\{0.025,0.0125,0.00625\}$, two from autonomous equation-first
runs adding unvisited $\tau=0.003125$, and two from close-period autonomous runs adding unvisited $\tau=0.00625$ and
$0.005$). Entries count verified narrow $\tau^2$ intervals hit by each predictor; counts at unvisited periods are in
parentheses. $S_{\text{c}}$: saturating signed; $S_{\text{d}}$: damped signed; $A_{\text{lim}},A_{\text{feed}}$:
self-limited and fed amounts.}
\label{tab:extrapolation}
\begin{tabular}{lccccc}
\toprule
ring family (mode) & leading & correction & correction & second- & extra-\\
                   & kick    & (theory)   & (extrapolated) & order theory & polation\\
\midrule
$S_{\text{c}},S_{\text{c}},S_{\text{c}},S_{\text{c}}$ (pool) & $-0.75$ & $+0.6431$ & $+0.5469\pm 0.1180$ & 3 / 3 (1 / 1) & 0 / 3 (0 / 1)\\
$A_{\text{lim}},S_{\text{c}},S_{\text{d}},S_{\text{d}}$ (pool) & $+0.75$ & $-0.4302$ & $-0.3828\pm 0.0925$ & 3 / 3 (1 / 1) & 0 / 3 (0 / 1)\\
$S_{\text{c}},S_{\text{c}},S_{\text{c}}$ (pool) & $-1.25$ & $-0.1235$ & $-0.1641\pm 0.0574$ & 3 / 3 (1 / 1) & 0 / 3 (0 / 1)\\
$A_{\text{feed}},A_{\text{lim}},S_{\text{c}},S_{\text{c}}$ (pool) & $-1.25$ & $+0.5487$ & $+0.5469\pm 0.1186$ & 3 / 3 (1 / 1) & 3 / 3 (1 / 1)\\
$A_{\text{lim}},A_{\text{lim}},S_{\text{c}},S_{\text{c}}$ (auto) & $-1.25$ & $-0.6904$ & $-0.7109\pm 0.0665$ & 4 / 4 (2 / 2) & 1 / 4 (0 / 2)\\
$A_{\text{feed}},A_{\text{feed}},S_{\text{c}},S_{\text{c}}$ (auto) & $+0.75$ & $+1.8752$ & $+2.1875\pm 0.5804$ & 4 / 4 (2 / 2) & 0 / 4 (0 / 2)\\
$A_{\text{feed}},A_{\text{lim}},S_{\text{c}},S_{\text{d}}$ (close) & $+0.75$ & $+0.8984$ & $+0.9297\pm 0.0591$ & 4 / 4 (2 / 2) & 0 / 4 (0 / 2)\\
$A_{\text{lim}},A_{\text{lim}},S_{\text{c}},S_{\text{d}}$ (close) & $+0.75$ & $-0.4764$ & $-0.4922\pm 0.0925$ & 4 / 4 (2 / 2) & 2 / 4 (0 / 2)\\
\midrule
\textbf{Total (unvisited)} & & & & \textbf{28 / 28 (12 / 12)} & \textbf{6 / 28 (1 / 12)}\\
\bottomrule
\end{tabular}
\end{table}

\paragraph{Composition withheld.} Forty rings were drawn at random among those of no earlier pool (19 families), and
the object both arms had to produce was fixed before either ran: a reversal of one order between two kicks at
$\tau=0.025$ with the other order constant, the reversal located within $2\times10^{-4}$ at the periods 0.00625 and
0.005, and one kick sent to opposite sides by those two periods, each verified by the same integrations of the full
equations. The arm with the composition was the controller as it stood, charged for every ring; it used 8274 processor
seconds and produced the object on no ring. It designed reversals on 13 rings with 156 statements were confirmed and 2 failed.
The two failures were on the first such ring, where the designed reversal departed from the stated kick by more than
the first-order range at both periods, by $2.570\tau$ at each, a departure linear in the period. The reader of replays
scanned verified reversals only, so it raised no question; the failure set the reversal kick aside for that kind of
system, and on 12 later rings the designed sides held and the chain stopped. The arm without the composition had the
same primitives and no averaged calculation: a screen at the cheap period over eight launch phases, bisection and the
same verification, at the same processor time. In the order of the pool it finished 8 rings with no object; in a random
order (seed 1) it finished 7 and produced the object on one ring of four cubic bricks; in a second random order it
finished 2 with none. After this run the rule of the reader was changed: a failed statement of the first
correction stays failed, but every resolved replay now raises the next order whether that statement held or failed,
and where the reversal kick has been set aside and the designed sides are verified, the question goes to the next
order directly. Replayed on a copy of the ledger, the first ring now records its departure as a stop, and the next
order holds 7 of 7 statements, with the kick $+0.764555$ sent to opposite sides by the periods 0.00625 and 0.005;
on a second ring, where the first correction stated no kick, the next order holds 4 of 4 and states no shared kick.
Both arms were then run again under this rule on 40 further rings of 20 families, drawn without consulting any
worker and registered before either arm ran, on one computer so that the budget, the processor time of the arm with the
composition, applies to both. That arm used 7438 processor seconds and produced the object on 5 rings of 5 families,
with shared kicks $-0.74638$, $+0.75189$, $+0.75690$, $+0.74786$ and $+0.75146$; its 11 replays held 113 statements and
failed 2. On two rings the first correction held and the next order followed from the departure over the period. On a
third the first correction failed (reversals at $+0.7814$ and $+0.7657$ against $+0.7500\pm0.0295$ and $\pm0.0148$ at
$\tau=0.025$ and 0.0125; departure $1.258\tau$); the failure stays on record, and the next order gave the switch. On two
later rings the reversal kick had been set aside and the designed sides were verified, so the question went to the next
order directly and gave the switch. On a sixth ring the designed reversal held but the departure ($-0.44\pm0.45$) lay
within the width of the replay, and no question was raised. The same arm run on a second computer gave the same six
designed reversals and the same five objects. The arm without the composition finished 36 of the 40 rings within the
whole budget; in the order of the pool it finished one ring before reaching one it cannot finish, and in each random
order it produced the object on one ring (10 and 5 rings finished). With no budget its work on the 36 rings gives the
object on four, two of them shared with the arm with the composition, at 35{,}460 processor seconds in all; on the two
shared rings it needed 3868 and 725 seconds against 1919 and 695.

\section{A rule for the width of a prediction, broken by intermediate drives}
\label{sec:selection}

Two preparations of a driven switch that agree in the measured variable and differ in an unmeasured one give, after a
short time $T$ of a few tenths of the relaxation time, measured values that differ. First-order averaging predicts
this difference. What it leaves out, the residual $R$, is predicted by the second order
(Eq.~\ref{eq:second_order_avg}), and a prediction of $R$ needs a width: an estimate of the third order, made from
the equations before the full equations are integrated. The first width tried, the predicted residual times
$\tau\Lambda$ with $\Lambda$ the norm of the Jacobian at the saddle, held 190 of 192 registered values with all 192
signs. The two misses fell by a factor 8.0 when the period was halved and did not change when the integration was
tightened: they were a third-order term, not numerical error, and they stay in the record.

The third order was then estimated from what the drive does to the difference between the two preparations. If the
driven rates take different values at the two states, each period displaces the two states differently, and the
estimate $S_3$ (Methods) multiplies this difference by $(\tau\Lambda/2\pi)^2$. On a fresh pool of switches whose
productions were modulated, $S_3$ covered all 384 registered values. A drive of another kind was included in the same
registration to try the estimate where it should be weakest: inflows that do not depend on the state. Such a drive
displaces both preparations by the same amount, the driven rates do not differ between them, and $S_3$ vanishes. The
residual does not: 128 of 128 signs held, none of the 128 values lay within $S_3$, and the error fell by 8.1 for
each halving of the period. The common displacement moves both states along the nonlinear rates of the undriven
system, and the curvature of those rates differs between the two states. The term that carries this, $S_{3c}$, was
derived from the third order of the expansion for state-independent inflows, where the change of variables is exact.
With $S_3+S_{3c}$ as the width, all 768 values registered on a switch of three variables held, for modulated
productions and for inflows alike.

On modulated productions $S_3$ alone had also held, and it is narrower: it would have stated 24 more signs. This
suggested a rule read from the equations: $S_3+S_{3c}$ where every driven rate is the same at every state, $S_3$
where none is. The rule was tested on drives placed between its two kinds. Each production $A_j g_j$ of the
three-variable switch was driven as $A_j[(1-s)+s\,g_j]$, so that the part of the driven rate that depends on the
state shrinks with $s$, and two further drives combined one inflow with one modulated production. For every $s>0$ no
driven rate is the same at every state, and the rule assigns $S_3$. The registration stated both widths before the
replay. $S_3+S_{3c}$ covered all 1152 values, with the largest error a third of the width. $S_3$ alone covered 192
of 192 values at $s=0.3$, 80 at $s=0.1$, 4 at $s=0.03$ and none at $s=0.01$, where the error reached 39 times the
width (Table~\ref{tab:selection}).

The two kinds of drive are the ends of a continuous family, and the rule had treated them as classes. As the
state-dependent part of the drive shrinks, the difference between the driven rates at the two states shrinks with it,
and so does $S_3$; the common displacement and the curvature it meets remain. The value $s\approx0.1$ at which $S_3$
stops covering the error belongs to this switch and these amplitudes and is not a threshold. Nor can the rule be
repaired by looking for a constant term in each driven rate, because a shift of the origin of the state changes which
terms are constant. The calculation therefore uses $S_3+S_{3c}$ for every drive and records the kind of drive with
each statement.

\begin{table}[t]
\centering
\small
\caption{Residual of the first order after a short time on a switch of three variables, 192 registered values for
each drive: values within the width stated before the replay. The production $A_jg_j$ is driven as
$A_j[(1-s)+s\,g_j]$; the last two drives combine a state-independent inflow into one variable with a modulated
production of another.}
\label{tab:selection}
\begin{tabular}{lcccc}
\toprule
drive & \multicolumn{2}{c}{$S_3+S_{3c}$} & \multicolumn{2}{c}{$S_3$ alone}\\
      & held & largest error / width & held & largest error / width\\
\midrule
$s=0.3$ & 192 & 0.16 & 192 & 0.87\\
$s=0.1$ & 192 & 0.22 & 80 & 3.5\\
$s=0.03$ & 192 & 0.24 & 4 & 12.9\\
$s=0.01$ & 192 & 0.24 & 0 & 39\\
inflow into the first variable & 192 & 0.34 & 144 & 5.6\\
inflow into the second variable & 192 & 0.21 & 176 & 1.4\\
\bottomrule
\end{tabular}
\end{table}

\section{Periodic states that grow as negative powers of the period}
\label{sec:singular_supp}

\paragraph{Two periodic states related by symmetry.}
The parameters of circuit \texttt{6146442413} are
\[
m_1=1.0191434748704766,\quad c_2=0.6044376435276905,\quad m_3=0.5474844818415268.
\]
The period is the time for all
four switches, with equal residence times. The fourth- and fifth-order expansions of
the return map both select the three balances displayed in the main text. The second
component provides a consistency check: $\epsilon x_2$, $\epsilon^3 x_1^3x_2 x_3^2$
and $\epsilon^4 x_2^3 x_3^3$ all have power $7/16$.
At fifth order $\epsilon^5 x_1 x_2 x_3^6$ has the same power.
These equalities identify a candidate scaling before the amplitudes are known.
The derived powers are $(-1/4,-9/16,-5/8)$.
In phase $s=t/\epsilon$ the variables $X=\epsilon^{1/4}x_1$,
$Y=\epsilon^{9/16}x_2$ and $Z=\epsilon^{5/8}x_3$ obey
\[
 X'=-q Z^2-\sqrt{\epsilon}\,X^3+\epsilon m_1 X,\qquad
 Y'=-(\sqrt{\epsilon}\,q X^2+\epsilon c_2)Y,\qquad
 Z'=\sqrt{\epsilon}\,pY^2+\epsilon m_3 Z .
\]
Thus $X$ changes within a quarter period even at $\epsilon=0$.
The program expanded the map about that limiting motion in powers of
$\sqrt{\epsilon}$. The first nonzero return terms have orders $1/2,1,1$ in
$\epsilon$, so no common-power stability prediction was made for this pair.
The predicted initial values in scaled coordinates were
$(0.99003129,\pm1.92498737,1.87757213)$.
The numerical test followed the periodic states over four consecutive quarters.
The complex multipliers at $\epsilon=0.005$
were $1.004986\pm0.007475i$; the real multiplier was $0.763714$.
Two states related by symmetry count as two roots but one scaling law.
The Test~3 prediction and integration records are revisions \texttt{81518312}
and \texttt{90e1e6d3}.

\paragraph{Rings and tests.} The rings come from a stream of generated three-variable rings switched round a
four-step cycle, from which the family used in the development and in the earlier pools is excluded. Each test took the
next rings of the stream, in its order, whose balances at orders 4 and 5 had finished and left at least one branch
that persists from one order to the next. For each test the slice, the predictions and a manifest of hashes of the
code were committed before the full equations were integrated. The full equations were then integrated at
$\epsilon=0.04$, 0.02, 0.01 and 0.005. A stated state holds when the exponents measured between the two shortest periods
agree with the stated ones within 0.05, the distance of the rescaled state from $v^*$ is below 0.1 and does not grow
from $\epsilon=0.01$, and the multipliers, where every component enters at the same order, agree with the eigenvalues
of the Jacobian of $L$ within $0.1\max|\lambda|$ with the same number of contracting directions. The criterion of each
test was that 80 per cent of the pooled stated states hold; the second and third tests also required that the states
that hold come from at least three rings and include two sets of exponents that are not permutations of the two
derived by hand, $(-11/8,-3/8,-1/4)$ and $(-3/2,-1/2,0)$.

\begin{table}[h]
\centering
\small
\caption{Three tests of the balance on the cycle map, each on rings not used before. A state is singular when some
variable grows as a negative power of the period.}
\label{tab:singular_tests}
\begin{tabular}{lrrrrr}
\toprule
test & rings & with statements & stated & held & singular held / stated\\
\midrule
first (no isolation condition) & 25 & -- & 173 & 36 & --\\
second (condition added) & 30 & 4 & 7 & 7 & 7 / 7\\
third (same code) & 150 & 42 & 106 & 101 & 26 / 31\\
\bottomrule
\end{tabular}
\end{table}

\paragraph{The first test.} Of the 173 roots stated on 25 rings, 36 held. One ring, with a branch of 125 roots at the
exponents $(-11/14,-4/7,-9/14)$ and another of 7 roots, accounts for 132 of the 137 failures; outside it 36 of 41
held. After the test every
failed root was found to have an eigenvalue of the Jacobian of $L$ below $10^{-8}$, and every root that held had a
smallest eigenvalue of at least 0.5. Because this reading was made after the test, it was counted for nothing there
and became the condition of the second test: a root is stated only if $\min|\lambda_i|>10^{-4}\max(1,\max|\lambda_i|)$,
and roots that coincide to a relative $10^{-5}$ are merged. Roots that fail the condition are recorded as lying on a
continuum of the leading equations and are neither stated nor counted.

\paragraph{The second and third tests.} In the second test, the seven verified states occurred on four rings.
Their powers were $(-1,0,-1/2)$ (one unstable), $(-1/2,0,-3/4)$ (two attracting), $(-5/7,-3/7,-6/7)$ (two unstable) and
$(-1,0,-1)$ (two attracting). On the third test 42 of the 150 rings carry statements; on 38 of them every stated state
holds and on 4 none does, and no ring is mixed. Of the 101 states that hold, 49 are attracting and 52 unstable; among
the 26 singular states 3 are attracting and 23 unstable. The multipliers agree in 99 states; in the other two the
components enter at different orders and the multiplier criterion does not apply. The ten singular sets of exponents
that hold are $(-1,0,-1)$ (seven states), $(-1,0,-2)$ (four), $(-1,0,-1/2)$ (three), $(-1,-1,-1)$, $(-1/2,-1,-1)$,
$(-1/2,0,-1)$, $(-3/4,-1/2,-1/2)$, $(-1/4,-9/16,-5/8)$ (two each), $(-2,-1,-1)$ and $(-1/2,-3/4,-3/4)$ (one each).
The 75 non-singular states, with exponents 0, 1 and 3, all held.

\begin{table}[h]
\centering
\small
\caption{The five states of the third test that did not hold. Exponents measured between $\epsilon=0.01$ and 0.005;
distance of the rescaled state from the stated root at $\epsilon=0.04$, 0.02, 0.01, 0.005.}
\label{tab:singular_fail}
\begin{tabular}{lll}
\toprule
stated exponents & measured exponents & distance\\
\midrule
$(-1/2,-1/2,-1/3)$ & $(-0.549,-0.451,-0.211)$ & 0.90, 0.44, 0.24, 0.14\\
$(-2,-1,-1/3)$ & $(-1.848,-0.756,-0.252)$ & 1.11, 1.10, 0.55, 0.31\\
$(-2,-1,-1/3)$ & $(-1.851,-0.760,-0.469)$ & 1.11, 1.00, 0.54, 0.30\\
$(-1,-3/4,-1/4)$ & $(-1.012,-0.743,-0.261)$ & 0.074, 0.038, 0.039, 0.043\\
$(-2,-1,-1/3)$ & $(-1.807,-0.807,-0.235)$ & --, 0.85, 0.37, 0.20\\
\bottomrule
\end{tabular}
\end{table}

All five failed states are singular and isolated (smallest eigenvalue between 1.07 and 2.77). In four the distance
falls by a factor near 1.8 per halving of the period and is still above 0.1 at $\epsilon=0.005$. In the fourth row the
exponents hold and the distance is below 0.1, but it grows from $\epsilon=0.01$, which the criterion excludes.

\paragraph{Nine balances on one circuit.} Circuit \texttt{21518b1ded} of the third test obeys Eq.~(\ref{eq:nine}) with $m_0=1.1421802988579384$, $m_1=0.5552131824482783$ and $m_2=2.130286278611777$. Nine balances were developed. Two of them end in continua of roots that the isolation condition sets aside, and five have no root. The balance with the powers $(0,0,0)$ has eight isolated roots, all attracting, near $(\pm1.069,\pm0.745,\pm1.460)$, and the balance with the powers $(0,0,1)$ has four, all unstable, near $(\pm1.069,\pm0.745)$ with $|x_2|=0.0467\,\epsilon$. The twelve states held under the criteria of the test. For Fig.~\ref{fig:nine} the full equations were integrated at $\epsilon=0.04$ from points displaced by $\pm0.002$ in $x_2$ from each unstable state. The eight motions ended within $10^{-6}$ of the eight attracting states, one in each.

\paragraph{What the third test left out.} Of 714 branches on the 150 rings, 598 reached their leading equations,
and the isolation condition set aside 312 of their roots. Eighty-eight branches stopped at the limit of 600\,s, 13
stopped because the integration of the expansion failed at a test point, and 15 vanish to the order computed; 108 rings
received no statement. The limit is measured in wall-clock time. During the first part of the prediction step another
computation shared the engine (load 40--59 on 32 cores); branches that overlapped that interval reached the limit in
24 per cent of cases, against 12 per cent for branches that ran afterwards. A branch that reaches the limit gives no
statement, so the load can have removed statements but cannot have changed a stated one.

\paragraph{The classifying engine on the rings of the second test.} The engine as it stood before the balance was
written was run on the same 30 rings, with a budget of processor time equal to the time the balance used on them
(27\,219\,s; it used 308\,s). It continues the periodic state found from a fixed start from period 0.4 down to 0.025
and states the state from its first-order law. On the four rings where the balance made statements it found no
periodic state. It made statements on three other rings, ten states with exponents $(1,0,1)$, $(0,1,0)$ and
$(1/2,0,0)$, and none held under the same criteria. A periodic state lies near each of the ten and all ten multipliers
agree; the exponent or the size fails because the law gives zero amplitude to one component at the power the engine
assigned to it. On two rings that component grows as the second power of the period (measured 1.999); on the third
it vanishes in the state. The two methods made no statement on a common ring.

\paragraph{Floquet exponents of Test~3 attractors and post-hoc shorter-period check.} Table~\ref{tab:floquet} compares the leading-equation Jacobian eigenvalues against full-equation Floquet exponents $\epsilon^{-1}\ln\mu$ at $\epsilon=0.005$ from committed Test~3 replays ($(\mu-1)/\epsilon$ carries the $-\tfrac12\omega^2\epsilon$ truncation shift of the exponential map). For the unstable exotic scaling $(-1/4,-9/16,-5/8)$ on ring \texttt{6146442413}, an unregistered post-hoc continuation from $\epsilon=0.04$ down to $\epsilon=1.953125\times 10^{-5}$ shrinks relative state distance monotonically from $0.08631$ to $0.00215$ (halving approximately by $\sqrt{2}$ per period halving, consistent with $O(\epsilon^{1/2})$ convergence) and refines the measured powers to $(-0.25059,-0.56314,-0.62628)$.

\begin{table}[h]
\centering
\small
\caption{Predicted leading-equation eigenvalues versus measured full-equation Floquet exponents $\epsilon^{-1}\ln\mu$ at $\epsilon=0.005$ for the three attracting singular states in Test~3.}
\label{tab:floquet}
\begin{tabular}{llll}
\toprule
ring & exponents & predicted eigenvalues & measured $\epsilon^{-1}\ln\mu$ ($\epsilon=0.005$)\\
\midrule
\texttt{60f8012832} & $(-1,0,-1/2)$ & $-0.04594 \pm 2.49388i,\,-0.62708$ & $-0.04594 \pm 2.49389i,\,-0.62708$\\
\texttt{a2eb5d439a} & $(-1/2,-3/4,-3/4)$ & $-0.11989 \pm 5.34275i,\,-0.36761$ & $-0.11989 \pm 5.34291i,\,-0.36761$\\
\texttt{f5e632d523} & $(-1,0,-2)$ & $-20.350,\,-4.778,\,-1.642$ & $-20.360,\,-4.772,\,-1.642$\\
\bottomrule
\end{tabular}
\end{table}

\paragraph{A separate test on incomplete orbit searches.}
The protocol (\texttt{f7652dee}) selected all 133 rings for which the earlier
search had returned no complete branch. The selection and comparison were specified in advance.
The same balance calculation as in Tests~2 and 3 determined
the powers, initial states and stability predictions. Predictions (\texttt{7e972eed})
preceded the full-equation checks (\texttt{d9a7767f}). The comparison used the same
parameters, with starting periods $0.4$, $0.2$ and $0.1$ tried successively until
a periodic solution was located, followed by continuation to $0.025$.
The comparison required a complete sequence. None was returned.
At the four periods used to test the predictions, all 26 predicted states on 19 rings
met the criteria, 19 unstable and seven attracting. Of the 114 rings without a prediction,
93 had at least one branch reach a numerical limit.
The 26 states here and the 26 singular states verified in Test~3 are separate sets.

In 75 of the 133 rings each equation has the form $\dot x_i=x_i f_i(t,x_{j\ne i})$,
where $f_i$ is independent of $x_i$. Within each open orthant the variables
$y_i=\log|x_i|$ then satisfy $\partial\dot y_i/\partial y_i=0$. Each part of the
switched flow preserves volume in $y$, and so does their composition. At a fixed
point of the return map the product of the three Floquet multipliers is therefore
unity, which excludes attraction from an open neighborhood. Eleven periodic states
were predicted on eight of these rings. All were unstable. For the 44 combinations of
state and period the maximum of $|\mu_1\mu_2\mu_3-1|$ was $1.6\times10^{-12}$
to two significant figures. All seven attracting states belonged to the other 58 rings.
Subsequent continuation from $\epsilon=0.04$ in steps of $4\%$ gave
$\max_i|x_i|$ between 49 and 6398 at the sampled period nearest 0.1
($\epsilon\simeq0.099$).

The comparison can fail even after convergence to a periodic orbit. In a subsequent
check on ring \texttt{74b23e19a9}, the initial condition $(1,0.5,0.5)$ reached a periodic
state at period $0.4$. The next step, to $0.2$, failed in the orbit solver. A separate
direct integration at period $0.1$ from the same initial condition converged to
$(6219.4763,-18.2774,63.5988)$, as did integration from the estimate
$(61.44874\,\epsilon^{-2},-2.13491\,\epsilon^{-1},6.42577\,\epsilon^{-1})$.
Thus the incomplete search does not imply that ordinary initial conditions lie outside
the basin of attraction.

\paragraph{Repelling states as thresholds.} Table~\ref{tab:thresholds} gives the result for every derived state with one growing direction on 24 circuits of the tests above. The engine recorded 93 predictions, one for each of 31 states at three periods, before any trajectory was calculated. A state separates two outcomes if the ends on its two sides differ for starts at 0.2 and at 0.01 of the size of the variable. This holds at all three periods for 26 of the 31 states. On 24 of them each side has the same end at both distances. On the other two (\texttt{89aaf117e4} and \texttt{beec735ed6}) the motion stays bounded on one side and leaves every bound on the other, and the variable that reaches the bound first depends on the start. The requirement that each side have one end, or that the motion stay bounded on one side only, was added after the trajectories had been calculated; it can only lower the number of states that count. On the remaining five a variable grows without bound on both sides. On two of these (\texttt{045341be4e} and \texttt{5e16823e41}) the first variable grows on both sides, while the third increases on one side and vanishes on the other. On the last three (\texttt{5ff1a89fcd}, \texttt{9e9c9d752e} and \texttt{f82e9c28a7}) the variable that reaches the bound first depends on the start within one side or on the method of integration, so that their ends are not reproducible. On five circuits a variable grows until its rates are millions of times faster than the drive; these circuits and \texttt{ebc815e033} were followed with an implicit method and the exact Jacobian, on three of them with explicit steps close to the repelling state. On \texttt{045341be4e} and \texttt{ebc815e033} a factor changes by hundreds of orders of magnitude within one period, and the growth was followed in the logarithms of the variables. The criteria were the same for all circuits. In a preliminary calculation on four other circuits the outcomes on the two sides differed at all three periods, and the thresholds approached the leading prediction in proportion to the period.

\begin{table}[p]
\centering
\footnotesize
\setlength{\tabcolsep}{4pt}
\caption{Repelling states as thresholds. Motion on the two sides at $\epsilon=0.04$, and distance of the measured threshold from the leading prediction, relative to the size of the variable, at three periods. The resolution of the bisection is $10^{-4}$. The distance from the corrected prediction is at most $3.4\times10^{-4}$ at $\epsilon=0.04$ and within the resolution at the shorter periods.}
\label{tab:thresholds}
\begin{tabular}{llllll}
\toprule
circuit & powers & ends below / above & $\epsilon=0.04$ & 0.02 & 0.01\\
\midrule
\texttt{5ff1a89fcd} & $(-1, 0, -1/2)$ & grows / grows & not separated & not separated & not separated\\
\texttt{003a51c0c5} & $(1, 3, 0)$ & grows / grows & $9.1\times10^{-6}$ & $6.3\times10^{-5}$ & $5.2\times10^{-5}$\\
\texttt{045341be4e} & $(-1, 0, -1)$ & grows / grows & not separated & not separated & not separated\\
\texttt{5e16823e41} & $(-1, 0, -1)$ & grows / grows & not separated & not separated & not separated\\
\texttt{708b9e541b} & $(1, 0, 1)$ & grows / grows & $3.0\times10^{-5}$ & $2.9\times10^{-5}$ & $4.4\times10^{-5}$\\
\texttt{78bf406d24} & $(0, 1, 1)$ & grows / grows & $1.6\times10^{-4}$ & $7.6\times10^{-5}$ & $5.6\times10^{-5}$\\
\texttt{8bbc64f89c} & $(1, 0, 1)$ & grows / grows & $5.8\times10^{-3}$ & $2.9\times10^{-3}$ & $1.4\times10^{-3}$\\
\texttt{a56b7d5b8f} & $(1, 0, 0)$ & grows / grows & $1.7\times10^{-4}$ & $7.8\times10^{-5}$ & $5.6\times10^{-5}$\\
\texttt{a56b7d5b8f} & $(1, 0, 0)$ & grows / grows & $1.2\times10^{-4}$ & $6.7\times10^{-5}$ & $5.3\times10^{-5}$\\
\texttt{ad75a4873b} & $(-1, 0, -2)$ & periodic / grows & $2.4\times10^{-3}$ & $1.2\times10^{-3}$ & $6.3\times10^{-4}$\\
\texttt{ebc815e033} & $(0, 0, 1)$ & grows / grows & $4.2\times10^{-3}$ & $2.0\times10^{-3}$ & $9.4\times10^{-4}$\\
\texttt{f28a85d51b} & $(-1, 0, -1)$ & grows / grows & $9.0\times10^{-3}$ & $4.4\times10^{-3}$ & $2.2\times10^{-3}$\\
\texttt{f82e9c28a7} & $(-1, 0, -1/2)$ & grows / grows & not separated & not separated & not separated\\
\texttt{1a03d60a26} & $(0, 0, 1, 0)$ & periodic / periodic & $1.2\times10^{-3}$ & $5.6\times10^{-4}$ & $2.9\times10^{-4}$\\
\texttt{1a03d60a26} & $(0, 0, 1, 0)$ & periodic / periodic & $1.3\times10^{-3}$ & $6.8\times10^{-4}$ & $3.6\times10^{-4}$\\
\texttt{1a03d60a26} & $(0, 1, 0, 0)$ & periodic / periodic & $1.5\times10^{-2}$ & $7.9\times10^{-3}$ & $4.0\times10^{-3}$\\
\texttt{46e8951fd3} & $(1, 1, 0, 0)$ & grows / grows & $4.3\times10^{-2}$ & $2.1\times10^{-2}$ & $1.0\times10^{-2}$\\
\texttt{89aaf117e4} & $(-1, 0, -1/2, -1)$ & bounded / vanishes & $7.6\times10^{-6}$ & $5.9\times10^{-5}$ & $5.1\times10^{-5}$\\
\texttt{beec735ed6} & $(0, -1, -1/2, -1)$ & grows / periodic & $6.0\times10^{-4}$ & $1.1\times10^{-4}$ & $8.2\times10^{-6}$\\
\texttt{01b803e561} & $(1, 0, 0, 0)$ & grows / grows & $6.6\times10^{-3}$ & $3.1\times10^{-3}$ & $1.5\times10^{-3}$\\
\texttt{6c1f8d11a2} & $(0, 1, 1, 0)$ & periodic / periodic & $1.3\times10^{-2}$ & $6.6\times10^{-3}$ & $3.3\times10^{-3}$\\
\texttt{6c1f8d11a2} & $(1, 1, 0, 0)$ & periodic / periodic & $3.6\times10^{-5}$ & $2.8\times10^{-5}$ & $4.4\times10^{-5}$\\
\texttt{6c1f8d11a2} & $(1, 1, 0, 0)$ & periodic / periodic & $4.0\times10^{-5}$ & $2.7\times10^{-5}$ & $4.3\times10^{-5}$\\
\texttt{94a882f64f} & $(0, 1, 0, 0)$ & grows / grows & $3.0\times10^{-3}$ & $1.3\times10^{-3}$ & $5.9\times10^{-4}$\\
\texttt{9e9c9d752e} & $(-1/2, -3/8, -3/4, -1/2)$ & grows / grows & not separated & not separated & not separated\\
\texttt{9f727d88e8} & $(0, 1, 2, 0)$ & periodic / periodic & $5.2\times10^{-4}$ & $6.8\times10^{-5}$ & $1.9\times10^{-5}$\\
\texttt{9f727d88e8} & $(0, 1, 2, 0)$ & periodic / periodic & $3.2\times10^{-4}$ & $4.4\times10^{-5}$ & $2.6\times10^{-5}$\\
\texttt{9f727d88e8} & $(1, 1, 0, 0)$ & periodic / periodic & $1.1\times10^{-3}$ & $6.1\times10^{-4}$ & $2.9\times10^{-4}$\\
\texttt{cea500687a} & $(-1/2, -1, -1, 0)$ & periodic / periodic & $1.4\times10^{-2}$ & $6.1\times10^{-3}$ & $2.9\times10^{-3}$\\
\texttt{e00c7bec6e} & $(1, 3, 0, 1)$ & periodic / periodic & $3.6\times10^{-5}$ & $4.6\times10^{-5}$ & $4.8\times10^{-5}$\\
\texttt{e02808f7d3} & $(0, 0, 1, 0)$ & grows / grows & $3.0\times10^{-3}$ & $1.4\times10^{-3}$ & $6.8\times10^{-4}$\\
\bottomrule
\end{tabular}
\end{table}

\paragraph{Questions raised while an orbit is followed.} The test on 200 circuits required at least 70\,\% of the
predicted events to be confirmed, on at least three circuits. The balance gave orbits to follow on 11 circuits. The
engine located 19 distinct events on them and predicted new states at 13: ten turning points, two period doublings and
one crossing of two branches. The independent calculation confirmed the ten turning points and one period doubling, on
six circuits; seven of these 11 events lie on two circuits. The failed crossing is described below. The second period doubling remains undecided: one
check ended at its limit of 1800\,s, the other found no two-cycle, and it counts as not confirmed. The same procedure
confirmed 11 of 12 events in the original variables and 10 of 10 with adaptive rescaling, so the scaled coordinates gave
no advantage in confirmed predictions. Six events carried no prediction. At two of them a complex pair of multipliers reaches the unit circle, and three are the pitchforks described below. The sixth, on circuit \texttt{e02808f7d3} at $\epsilon=2.5354$, remains unsettled: the two states found there are not mirror images of each other, and $\det(M-I)$, where $M$ is the linearized return map, has the same sign on both, whereas at a turning point the signs are opposite. The kinds of event and their local equations are standard.

The first question of Table~\ref{tab:questions} was recorded for circuit \texttt{6c1f8d11a2} (test in commit \texttt{235ff22d}) as follows: ``At eps = 2.30239 the branch turns
back. Does a second periodic state meet it there, so that two states exist on the side below?'' The turning point was located
at $\epsilon_c=2.3023926$. With the question the engine recorded two states at $\epsilon=2.3019319$, whose third variable at the start of
the period is $0.767983$ and $0.781748$ and whose critical multipliers are $1.05$ and $0.95$. The independent calculation found states at
$0.767875$ and $0.781638$ with multipliers $1.0509$ and $0.9509$. Each position differs from its prediction by $0.8\%$ of the
distance between the two states. The state with the larger multiplier repels, the other attracts.

A second question of the same kind was recorded at another turning point: ``At eps = 0.707752 the branch turns back. Does a second periodic state meet it there, so that two states exist on the side below?'' Both states were found. For the repelling state of Fig.~\ref{fig:thresholds}c,d the two trajectories start at $x_2=0.0055$ and $0.0083$, the threshold stated with the question is 0.00687746, the measured threshold agrees with it to within $4\times10^{-7}$, and the final values are $-0.967$ and $0.961$.

\paragraph{Events caused by a symmetry of the drive.} A later calculation from the full equations (commit \texttt{308e42137}) identified the failed
crossing and three events that the engine had labeled as turning points without predicting new states. All four are
pitchforks: a symmetric state continues through the event, and two states that are mirror images of each other exist on one
side only. The drive of these circuits changes sign after half a period, and on some circuits a change of sign of certain
variables compensates this exactly. The return map is then a half-period map applied twice. When a multiplier of the
half-period map passes $-1$, the corresponding multiplier of the return map reaches $+1$ and a mirror pair appears. This symmetry is
present on 31 of the 200 circuits and on nine of the 11 with orbits to follow. Nine of the 11 confirmed predictions lie on circuits with the symmetry. The two circuits without it gave one prediction each, a turning point at $\epsilon=0.3973$ on \texttt{cea500687a} and a period doubling at $1.0605$ on \texttt{9e9c9d752e}, and both were confirmed. The large share of symmetric circuits arises when the balance of terms is solved. This calculation was completed within its computing limit on 28 circuits, of which 16 have the symmetry, and it reached the limit on 172, of which 15 have it (Fisher's exact test, two-sided, $p=2\times10^{-8}$; the comparison was made after the results were known). The three events lie at $\epsilon=2.1377$ and
$2.6990$ on circuit \texttt{01b803e561} and at $1.8861$ on circuit \texttt{9f727d88e8}. The crossing on circuit \texttt{6c1f8d11a2} lies at
$3.6693$; the engine had placed it at $3.6658$, on a jump between the symmetric state and one of its mirror states. Repeating
the continuations and comparing the states on both sides of each event confirmed all ten turning points at which new states had
been predicted. The scores of the test are unchanged.

\section{The threshold gap in published switches}
\label{sec:transfer_supp}

Two rate constants $p_a$, $p_b$ of a published model are modulated as $p_a(1+\tfrac12\cos2\pi t/\tau)$ and
$p_b(1\pm\tfrac12\sin2\pi t/\tau)$, the same ellipse traced in the two senses. A pulse of one species at the quarter
phase from the saddle switches the outcome at thresholds whose difference, from Eq.~(\ref{eq:order_slope}) with the
phase term zero at that phase, is $\Delta\kappa=-2\tau\,l\cdot G_+(y^*)/(\lambda l_k)$ with
$G_+=(DF_bF_a-DF_aF_b)/4\pi$. Of 246 curated models with up to twelve variables, 123 have one stable state found at
their published parameters, 90 none, eleven have one variable, six have two stable states without a saddle found, seven
failed numerically, one was declined for a slow mode, and nine are switches. Five switches have saddles slower than
1/300 of their fastest rate and were not tested. Table~\ref{tab:transfer} lists the twelve tested candidates.

\begin{table}[t]
\centering
\small
\setlength{\tabcolsep}{4pt}
\caption{Measured over predicted threshold gap between the two senses of the drive in published switches, at the
periods $\tau=0.1/L$ and $0.05/L$ ($L$ the largest rate at the saddle). Two rows of the reaction and the segmentation
switch repeat a drive, because a rate there is the product of two constants.}
\label{tab:transfer}
\begin{tabular}{p{4.2cm}p{5.0cm}c}
\toprule
switch & drive & measured / predicted\\
\midrule
smallest bistable reaction \citep{Wilhelm2009} & $k_2$ and $k_4$ & 1.0007, 1.0004\\
 & $k_1$ (or the substrate) and $k_4$ & 1.0007, 1.0004\\
segmentation, FGF/RA \citep{Goldbeter2007} & FGF source and RA synthesis & 0.9998, 1.0001\\
 & RA degradation and axial position & 1.0001, 1.0004\\
colon crypt \citep{Smallbone2014} & stem-cell exit and transit division & 0.9998, 0.9998\\
 & mature-cell death and stem-cell exit & 1.0001, 0.9998\\
 & mature-cell death and transit exit & 0.9998, 1.0001\\
two yeast MAPK pathways \citep{McClean2007} & three pairs & undecided\\
\bottomrule
\end{tabular}
\end{table}

The seven distinct drives were then followed from $\tau=0.05/L$ to the biological period, by doubling the period, at
0.8 and 0.4 of the largest amplitude for which the saddle and both stable states persist at every point of the loop
(0.20 for the reaction, 0.27 and 0.36 for the segmentation switch, 0.38, 0.38 and 0.18 for the crypt). The order term,
the measured gap less the linear response of Eq.~\eqref{eq:linear_response}, is given in Table~\ref{tab:periods} as
a fraction of the first-order gap.

\begin{table}[t]
\centering
\small
\setlength{\tabcolsep}{4pt}
\caption{Order term of the threshold gap, the measured gap less the linear response of
Eq.~\eqref{eq:linear_response}, as a fraction of the first-order gap $\tau\,\Delta\kappa'$, against the period in units
of the fastest relaxation time $1/L$ at the saddle; larger of the two amplitudes, the registered comparison. Last
column: at the biological period, 90 minutes ($1032/L$) for the segmentation switch and one day ($7.9/L$) for the
crypt.}
\label{tab:periods}
\begin{tabular}{p{4.6cm}cccccc}
\toprule
drive & $1.6/L$ & $6.4/L$ & $12.8/L$ & $25.6/L$ & $102/L$ & biological\\
\midrule
reaction, $k_2$ and $k_4$ & 0.945 & 0.516 & 0.238 & 0.108 & $-0.017$ & --\\
reaction, $k_1$ and $k_4$ & 0.926 & 0.383 & 0.036 & $-0.122$ & $-0.098$ & --\\
segmentation, RA degradation and position & 0.974 & 0.699 & 0.377 & 0.129 & 0.008 & 0.012\\
segmentation, FGF source and RA synthesis & 0.969 & 0.675 & 0.370 & 0.151 & 0.015 & $-0.005$\\
crypt, stem exit and transit division & 0.982 & 0.794 & 0.497 & 0.204 & 0.016 & 0.717\\
crypt, mature death and stem exit & 0.983 & 0.769 & 0.418 & 0.065 & $-0.055$ & 0.680\\
crypt, mature death and transit exit & 0.983 & 0.770 & 0.413 & 0.062 & $-0.065$ & 0.679\\
\bottomrule
\end{tabular}
\end{table}

\section{Questions derived from published models}
\label{sec:inquiry_supp}

\subsection*{Questions computed from conditions}

The program that generates the questions receives the results of a calculation together with the conditions under which
each was derived. It does not receive the name of the calculation, a list of steps or a target. A condition is a polynomial in
the parameters that must differ from zero, for example a coefficient by which the calculation divided. The program orders the
irreducible factors of these polynomials by fixed rules: factors that were not present before the last restriction come first, then
those on which more results depend, then those of lower degree. For each factor, up to a fixed number, it looks for an exact zero inside the
allowed range of parameters. A zero restricts the parameters, the calculation is repeated under this restriction, and its new
conditions supply the next questions. At each stage the list of questions is recorded before any of them is answered. The program contains no random choice and calls
no language model.

The program was tested on 20 systems of polynomial differential equations drawn at random after its code had been fixed. Sixteen were expected
to admit new questions and four were controls. On 12 of the 16, a question that was absent from the initial calculation led to a confirmed
prediction; there were 64 such predictions, 23 of them for combinations of variables constructed during the inquiry. On these 16 systems the
initial calculations raised 191 questions. The consequences of 164 answers were examined, and 55 conditions appeared in this way that had not been
derived before, not even as a restriction of an earlier one. At most 12 results, including the initial one, were examined on each system, and on 12 of the 16 this limit was reached while further answers were waiting.
Of all statements, 1473 held, none failed and 87 were set aside because the numerical judge could not decide them. Ninety-six questions remained unresolved because no exact zero was
found within the budget. The four controls produced no such prediction.

To examine whether the questions depend on chance, the unchanged program was given the same 20 systems again, three times
each in separate processes with different seeds for the ordering of sets in the programming language. All 60 records agreed with the original ones line by line, including the
717 questions, their order, the answers and the predictions. The questions about the electron trap described next were
generated by the same program.

\subsection*{Two routes to an eighth-root onset}

\begin{figure}[tp]
\centering
\includegraphics[width=\textwidth]{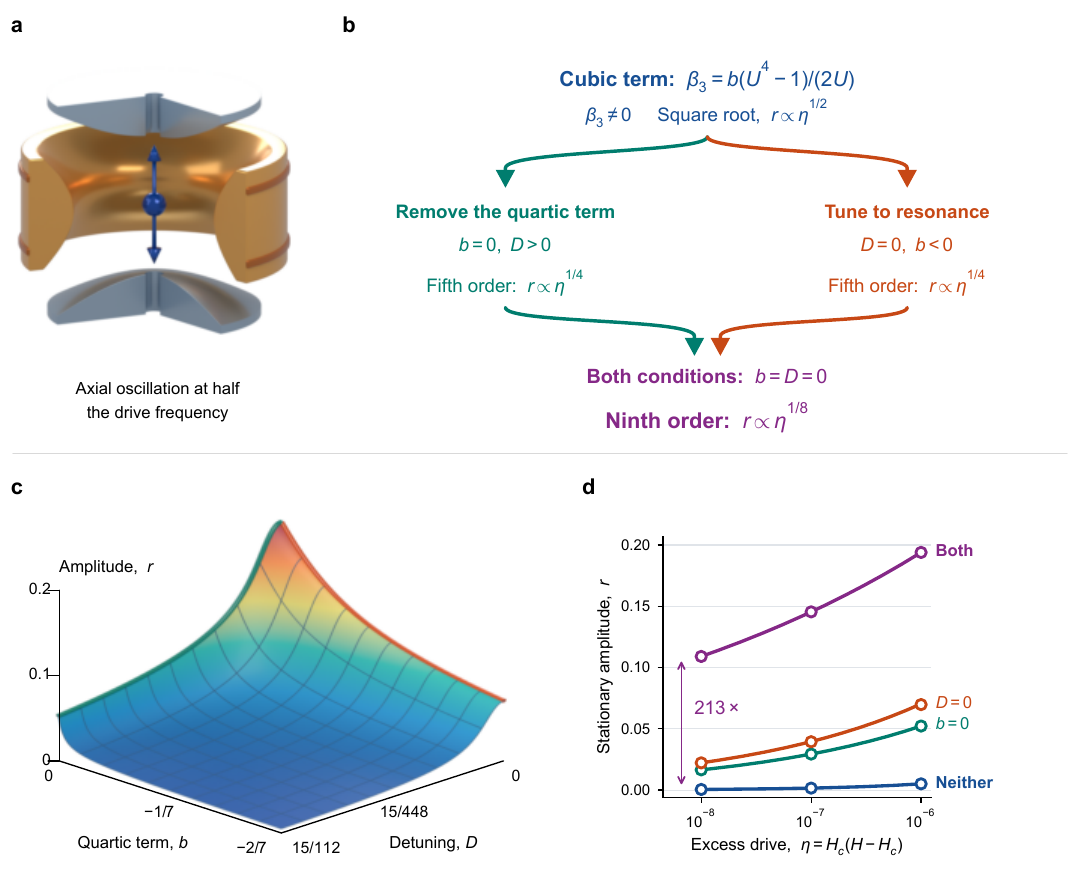}
\caption{\textbf{Two questions derived from one coefficient and the eighth-root law at their intersection.}
(\textbf{a}) Penning trap with the axial motion of the electron (blue). (\textbf{b}) The cubic coefficient of Eq.~(\ref{eq:trap_cubic}) vanishes in two ways. The engine followed both and found the first surviving term on each branch and at their intersection. (\textbf{c}) Stationary amplitude at $\eta=10^{-6}$ as a function of the quartic term and the detuning. (\textbf{d}) Predicted amplitudes (lines) and numerical stationary solutions (circles) for the four combinations of $b=-2/7$ or 0 with $D=15/112$ or 0. All quantities are dimensionless.}
\label{fig:trap}
\end{figure}

A known stationary response makes it possible to trace how the program generated two questions from a single result. A single electron in a Penning trap can oscillate along the trap axis at half the frequency of a periodic modulation of the confining field (Fig.~\ref{fig:trap}a). Consider bringing the drive progressively closer to threshold from above. How much of the motion survives a hundredfold reduction in the excess drive?

The input to the calculation was the deterministic averaged motion of Brouard and Plata \citep{Brouard2011}, expressed in the two quadratures $x$ and $y$ of the oscillation. The controls were the scaled drive strength $H$, detuning $D$ and quartic coefficient $b$ of the trap potential, with a negative sixth-order coefficient. At rest the program obtained a Jacobian with trace $-2$ and determinant $1-(H+D)(H-D)$. Setting the determinant to zero gave the threshold $H_c=\sqrt{1+D^2}$. Along that curve one component of the motion decays and the other is neutral.

Which combination of $x$ and $y$ can grow? Writing $U=H_c+D$, the calculation gave the neutral direction $(U,1)$ and the corresponding amplitude $z=x/(2U)+y/2$. Elimination of the decaying component gave the leading nonlinear term in the equation for $z$,
\begin{equation}
\dot z = \eta z + \beta_3 z^3+\cdots,\qquad
\eta=H_c(H-H_c),\qquad \beta_3=\frac{b(U^4-1)}{2U}.
\label{eq:trap_cubic}
\end{equation}
Here $\eta$ is the linear growth rate to first order in the excess drive. When $\beta_3<0$, balancing the two displayed terms gives the familiar square-root onset.

The division by $\beta_3$ needed to predict the amplitude supplied the next questions (Fig.~\ref{fig:trap}b). Of the factors in the numerator, two could vanish in the allowed range $U>0$. One removes the quartic term of the potential, $b=0$. The other sets $U=1$, which on the threshold means exact resonance, $D=0$. The program repeated the elimination on each branch. The first surviving term was now of fifth order in both cases. Yet the two coefficients were different. At resonance the fifth-order coefficient was $-2b^2$. With $b=0$ it contained the factor $U^2-1$. Each calculation thus pointed to the other condition.

At their intersection even the seventh-order term vanished. The program obtained $\dot z=\eta z-8z^9+\cdots$. Since the axial amplitude $r=\sqrt{x^2+y^2}$ is then $\sqrt{2}|z|$ to leading order, the prediction is $r\sim(2\eta)^{1/8}$.

A subsequent elimination of the stationary phase gives a physical interpretation of the two cancellations \citep{Brouard2011,Dykman1997}:
\begin{equation}
H^2-H_c^2=(D-br^2+r^4)^2-D^2
=-2Db\,r^2+(2D+b^2)r^4-2br^6+r^8.
\label{eq:trap_radius}
\end{equation}
The nonlinear frequency shift enters the resonance condition through a square. At exact resonance the cross term with the detuning disappears. Removing the quartic potential as well leaves a frequency shift proportional to $r^4$, whose square is $r^8$. The peak in Fig.~\ref{fig:trap}c occurs where these two effects coincide.

The difference is large enough to distinguish the regimes by measuring the stationary amplitude alone. As $\eta$ fell from $10^{-6}$ to $10^{-8}$, the amplitude in the detuned trap with $b=-2/7$ fell from $0.00511$ to $0.000511$. At resonance with $b=0$ it fell from $0.194$ to $0.109$, retaining 56\% of its initial value (Fig.~\ref{fig:trap}d). The slopes over the two successive decades were $0.125000024$ and $0.125000003$. At the lower drive the amplitude is 213 times larger than in the detuned trap. This large separation in amplitude develops even though the linear growth rates agree to first order.

The choice of coordinates determined which questions the program could ask. Solving for a single point on the threshold fixed the detuning, leaving only the quartic potential to vary. Using $(H+D)(H-D)$ as a coordinate kept the whole threshold curve accessible locally. The second question came from moving along this curve.

\paragraph{Equations and numerical checks for the Penning trap.}
The chosen example was the deterministic limit of the averaged equations of Brouard and Plata
\citep{Brouard2011}. In time $s=\gamma_z t/2$ the axial amplitude $r$ and phase $\Psi$ satisfy
\[
\frac{d\log r}{ds}=-1+H\sin(2\Psi),\qquad
\frac{d\Psi}{ds}=-D+br^2-r^4+H\cos(2\Psi).
\]
Here $H=h\omega_z/(2\gamma_z)$, $D=2\epsilon/\gamma_z$, $r=A/A_0$,
$A_0=(8\gamma_z/(5|\lambda_6|\omega_z))^{1/4}$, and
$b=3\lambda_4\omega_z A_0^2/(4\gamma_z)$ in the notation of the source.
The experimental setting discussed there has $\lambda_4=0$ and $\lambda_6<0$.
Allowing the quartic coefficient to vary gives a comparison with neighboring trap potentials.
The supplied polynomial equations used $x=r\cos\Psi$, $y=r\sin\Psi$,
$0<H\pm D<4$ and $-2<b<2$. The system was selected for its known stationary response.

The program computed the common equilibrium and the trace and determinant of its linearization.
Whenever an expression was required to be nonzero, its numerator and denominator were factored.
Each distinct zero with an accessible rational section defined a restricted problem.
On a simple neutral mode, one stationary equation determined the transverse coordinate as
a series in the other coordinate. Projection on the left null vector gave the first nonzero
nonlinear term through degree 11. For an odd degree $k$ the prescribed amplitude balance
gives the power $1/(k-1)$. The program determined $k$, the projection, the sign
and the amplitude. The search and the numerical tests ran without human or language-model
intervention. In the main calculation the supplied change of coordinates for a binomial
determinant used $2(H+D)$ and $(H+D)(H-D)$, with the latter fixed to unity at onset.
The direct calculation used $H+D$ and $H-D$. In this case the section solver fixed one
of them, so that fixing their product also fixed the other. The two calculations test
different representations of the same model.

The calculation in product coordinates predicted ten settings and the direct calculation
four. Numerical solutions of the averaged stationary equations agreed at all 42 drive
values and for all 28 successive amplitude slopes. The largest relative discrepancy
in radius or projected amplitude was $0.841\%$. In the time-dependent test, 115 of 252
launches converged as predicted and 137 remained unresolved, leaving the joint test
inconclusive. A subsequent calculation measured phase from the critical ray and evaluated
$\cos(2\theta)-1$ as $-2\sin^2\theta$. The unresolved cases then agreed with the
predictions. Fig.~\ref{fig:trap}d uses the original stationary solutions. The surface in Fig.~\ref{fig:trap}c
was computed afterwards: for $b\le0$, $D\ge0$, set $H=H_c+10^{-6}/H_c$ and
$w=\sqrt{H^2-1}-D$. The positive root is $r^2=2w/(\sqrt{b^2+4w}-b)$.
The original prediction histories and scores are archived in the Penning trial bundle
(revisions \texttt{4e2cbe5} and \texttt{6dd68aa}).

\paragraph{Stationary response and onset in archived systems.}
In two tumor--immune models, several orders of the equilibrium response vanished. Subsequent symbolic substitution established exact invariance of the selected observable along the parameter paths \citep{Kuznetsov1994,Ledzewicz2013}. In the archived version of a glucose--insulin model \citep{Lenbury2001}, the automated search located a generalized Hopf point. Subsequent analysis gave a coexistence width with prefactor 27.0249, matching full continuation to 0.011\%. This result concerns the archived equations, in which the relative rate of beta-cell dynamics is 1 rather than 0.001 as in the published time-scale separation. The latter analysis used the automated location of the generalized Hopf point as the starting point for continuation of periodic states.

\paragraph{Models collected from arXiv.} Two groups of models, selected by a syntactic filter from compiled arXiv papers and not used before, were examined with the same code (\texttt{inquiry.py}, commit \texttt{6a305dbc}). In the first 190-paper panel, a zero-parameter validation guard divided fixed zero-valued parameters by their reference value, rejecting 48 models prior to Newton continuation (leaving 142 searched models, with 15 genuine equilibrium misses, 20 of 20 judged primary forecasts were confirmed across 10 papers, 7 further primary forecasts in 6 papers were not judged within the time limit, 17 clock-consistent, and 6 judge timeouts on stiff coupled Kerr cusps or escaping R\"ossler systems). Removing the zero-baseline bug and using stiff implicit \texttt{Radau}+\texttt{LSODA} fold verification resolved all errors and timeouts across a disjoint 104-paper panel (48 unlocked zero-baseline rows plus 56 fresh source-stated papers; 246 unique papers pooled across both panels): 75 searched, 29 no regular interior equilibrium, 0 errors/timeouts, and 10/10 held clock-consistent primary forecasts across 5 papers (Table~\ref{tab:wide_screen}).

\begin{table}[h]
\centering
\small
\caption{Predictions on 246 published models collected from arXiv.}
\label{tab:wide_screen}
\begin{tabular}{lrrrrr}
\toprule
panel & models & searched & held / forecast & clock-held & timeouts / errors\\
\midrule
wide v1 (commit \texttt{a96a2c9e}) & 190 & 127 & 20 / 27 & 17 & 6 / 0\\
disjoint v2 (commit \texttt{034f999a}) & 104 & 75 & 10 / 10 & 10 & 0 / 0\\
\bottomrule
\end{tabular}
\end{table}

\paragraph{Hindmarsh--Rose (\texttt{V066}) hysteresis and quadratic reduction.} At the point $(a,d)$ of Table~\ref{tab:hr_sections}, rest and a large oscillation coexist over an interval of $d$ of width $2.45\times10^{-7}$, and within it the swing of the voltage differs by a factor of 37,500. On \texttt{V066} \citep{Mauroy2016}, the engine located five distinct $(\ell_1 = 0)$ generalized Hopf parameter planes (Table~\ref{tab:hr_sections}). Full-equation continuation verified cycle folds $p_F$ separating subcritical Hopf threshold $p_H$ from a fold of periodic orbits on every plane, matching the local quadratic opening formula $|p_F - p_H| = K(u - u_*)^2 + o((u - u_*)^2)$ to within $0.01$--$3.7\%$ across the sampled flanks, with stable equilibrium ($\operatorname{Re}\lambda < 0$), unstable inner cycle ($\mu_{\max} > 1$), and attracting outer cycle ($\mu_{\max} < 1$, strong transverse contraction with integrated divergence below $-600$), verified under step-halved integration ($\Delta_{\mathrm{step}} \le 8.0\times 10^{-7}$ normalized to midpoint span). Defining $v=V_*$, $A=2bv-3av^2$, $B=-2dv$, $X=(b-3av)/d$, $Y=a/d^2$, $D(z)=z-A-B/(1+z)+r\sigma/(r+z)$, and $L(z)=X-1/(1+z)$, all five points satisfy a single common admissible positive-$a$ root of $\operatorname{Re}\{[2L(i\omega)(2L(0)/D(0)+L(2i\omega)/D(2i\omega)) - 4(A+BX)/B^2]/D'(i\omega)\}=0$; across 129 interpolated points connecting all five planes, $|\ell_1|<1.5\times 10^{-12}$ and $\ell_2<0$.

\begin{table}[h]
\centering
\footnotesize
\setlength{\tabcolsep}{3.5pt}
\caption{Five Hindmarsh--Rose (\texttt{V066}) generalized Hopf points and the coexistence of rest and oscillation near them in the full equations.}
\label{tab:hr_sections}
\begin{tabular}{lrrrrrr}
\toprule
$(u,p)$ & $(u_*,p_*)$ & $\ell_2$ & $|p_F-p_H|$ & from rest & from cycle & mult. (in / out)\\
\midrule
$(\sigma,b)$ & $(2.528442, 4.346719)$ & $-0.1384$ & $1.55\times 10^{-5}$ & $0.0000850$ & $0.169207$ & $1.000277 / 0.998100$\\
$(\sigma,d)$ & $(2.584183, 3.694375)$ & $-0.3884$ & $6.45\times 10^{-6}$ & $0.0000448$ & $0.134976$ & $1.000131 / 0.999128$\\
$(a,d)$ & $(0.267549, 3.356396)$ & $-0.00148$ & $2.45\times 10^{-7}$ & $0.00000394$ & $0.147830$ & $1.000006 / 0.999963$\\
$(a,I)$ & $(5.766396, 4.516858)$ & $-44.32$ & $1.55\times 10^{-5}$ & $0.0003727$ & $0.077760$ & $1.000367 / 0.997090$\\
$(a,\sigma)$ & $(6.998970, 2.109650)$ & $-239.7$ & $4.31\times 10^{-6}$ & $0.00000895$ & $0.062072$ & $1.000407 / 0.996358$\\
\bottomrule
\end{tabular}
\end{table}

\section{Transition points joined at fixed linear response}
\label{sec:unification_supp}

\subsection*{Different nonlinear responses at the same linear response}

Consider preserving the entire linear response of the Hindmarsh--Rose model of a neuron \citep{Duan2005,Storace2008,Buzzi2015},
\begin{equation}
\dot V = n - aV^3 + bV^2 - h + I,\qquad
\dot n = c - dV^2 - n,\qquad
\dot h = r\left[\sigma(V - V_0) - h\right],
\label{eq:hr}
\end{equation}
In five parameter planes the engine located settings where the onset of oscillations changes character. In a subsequent calculation the task was to preserve the resting voltage $v$ and every entry of the linearized equations. Requiring both the voltage drift and its first derivative to be unchanged at rest permits the coordinated change of three parameters,
\begin{equation}
b \mapsto b + \epsilon,\qquad
a \mapsto a + \frac{2\epsilon}{3v},\qquad
I \mapsto I - \frac{\epsilon v^2}{3},
\label{eq:hr_unify}
\end{equation}
The change in the voltage equation is $-(\epsilon/3v)(V-v)^2(2V+v)$. Its value and first derivative vanish at rest. The two versions of the model therefore have identical linearized voltage responses to the same perturbation, even though a finite oscillation can grow in one and decay in the other (Fig.~\ref{fig:response}a--e). In a model of the illuminated CDIMA reaction a related experiment holds the preferred wavelength and its growth rate fixed while illumination and feed change together. Honeycombs, stripes and spots then occur at the same linear growth rate (Fig.~\ref{fig:response}h).

\paragraph{Elimination and resonant criterion.} Given a decomposed state separating a core scalar variable from linear auxiliary block $L$ coupled by output row $c$ and Taylor coefficients $j_k = (j_{\mathrm{core}}, j_{\mathrm{aux}})$ with respect to the core, the transfer operator $P(z)j = j_{\mathrm{core}} + c(zI - L)^{-1}j_{\mathrm{aux}}$ yields inverse propagator $D(z) = z - P(z)j_1$ and harmonic gains $G_{k,m} = P(im\omega)j_k$. Along any parameter direction keeping the core equilibrium and full Jacobian invariant inside a four-control affine chart, vanishing of the cubic resonant Hopf coefficient imposes the frequency-domain equation
\begin{equation}
\operatorname{Re}\!\left[\frac{3G_{3,1} + 4G_{2,0}G_{2,1}/D(0) + 2G_{2,1}G_{2,2}/D(2i\omega)}{D'(i\omega)}\right] = 0.
\label{eq:resonant_freq}
\end{equation}
On Hindmarsh--Rose (\texttt{V066}), selecting $b$ as free pivot yields Eqs.~\eqref{eq:hr} and \eqref{eq:hr_unify}, connecting all five sections across a four-edge spanning tree with 64 newly verified intermediate settings (69 total points: $|\ell_1| \le 9.36\times 10^{-13}$, $\ell_2 < 0$, $|\Delta J_{ij}| < 9\times 10^{-16}$) and 10 of 10 opposing four-return Poincare-map cubic growth signs verified at $\pm 0.1\%$ pivot shifts (discrepancy $\le 0.94\%$ on halving perturbation radius).

\paragraph{Other feedback systems.} The same code was applied to five generated feedback systems of different structure and to two controls without the required nonlinearity (Table~\ref{tab:structure_transfer}; commit \texttt{96da0b18}, predictions \texttt{8dd2fea8}, results \texttt{c2578f4d}). It joined the transition points of two systems, in both cases by a change of the constant input instead of the feedback weight, $\Delta\dot U = \epsilon(U-v)^2/v^2$, with 128 of 128 interior zeros ($|\ell_1| < 2.2\times 10^{-12}$, uniform $\ell_2 < 0$, $|\Delta J_{ij}| < 2.3\times 10^{-16}$) and 256 of 256 flanking cubic signs confirmed by full-state tensor and bordered fifth-order recursion calculations; on the other three systems no real solution connected the points, and both controls were declined.

\begin{table}[h]
\centering
\footnotesize
\setlength{\tabcolsep}{4pt}
\caption{Transition points joined at fixed linear response in five feedback systems and two controls.}
\label{tab:structure_transfer}
\begin{tabular}{lrrrl}
\toprule
layout & distinct sections & interior points & flank signs & outcome\\
\midrule
two-state return & 6 & 80 & 160 & verified ($|\ell_1|\le 3.93\times 10^{-13}$)\\
nonlinear recovery & 6 & 0 & 0 & not joined (incompatible root)\\
three-state cascade & 4 & 48 & 96 & verified ($|\ell_1|\le 2.19\times 10^{-12}$)\\
parallel feedback & 5 & 0 & 0 & not joined (incompatible root)\\
centered core & 6 & 0 & 0 & not joined (singular projection)\\
linear control & -- & -- & -- & declined\\
two-core control & -- & -- & -- & declined\\
\bottomrule
\end{tabular}
\end{table}

\section{Composition on 108 unlabeled circuits}
\label{sec:blind3_supp}

To address the small sample size (7 driven and 16 solvable switched circuits) and the two runs that never finished (circuits 14 and 45) observed in the initial 55-circuit unlabeled test, the same cost-ordered 25-transformation library, with the three changes below, was applied to 108 new, unlabeled circuits drawn with fixed seeds (96 switched: 48 three-variable and 48 four-variable; 12 driven), excluding every circuit identifier, canonical three-variable class, and driven key from all earlier cohorts (protocol commit \texttt{0390ea60e}, code commit \texttt{c531206f2}, draw and 36 ground-truth driven points commit \texttt{0508a271e}, scored results commit \texttt{c3f3ba261}, errata commit \texttt{5eabf4e0a} on branch \texttt{autonomous/blind3-gpu}).

Three changes were made before the new circuits were drawn: (i) bounding individual candidate-check integrations at 90\,s (300\,s cumulative per circuit) and move searches at 1,800\,s; (ii) replacing the absolute $10^{-6}$ vanishing threshold of the answer test, and the $10^{-9}$ threshold in the power estimates of two continuation moves, with a unit-free relative check (slope cap 8.0), while the $10^{-9}$ threshold remained in the other continuation moves of the full equations; and (iii) evaluating an empirically cost-calibrated variant alongside the uncalibrated library (scaling move-cost estimates by clipped median ratios measured from 218 prior 55-circuit files, up to $5.0\times$ for full-map root finding, whose raw ratio was $9.18\times$, and down to $0.20$--$0.32\times$ for analytical averaging, balance and next-order moves). All 648 circuit--competitor runs completed with zero hung processes, zero wall-cap terminations, and zero missing records; the check limits stopped 18 stalled integrations across 7 circuits in both library variants (16 single-check and 2 cumulative stops each). Stopped checks count as not holding; four of the seven circuits (\texttt{v3a\_014}, \texttt{v3a\_040}, \texttt{v3a\_051}, and \texttt{v3a\_098}) went unanswered by every method, and on \texttt{v3a\_014} the cumulative budget left later candidates unchecked, so the 33 usable switched circuits are a lower bound. Five of 36 ground-truth driven boundary points computed with the unchanged reference integrator had bracket widths $w \ge 0.05\,\mathrm{tol}$ (up to $17.88\times\mathrm{tol}$ on \texttt{v3a\_101} at $\epsilon = 0.00078125$); all five were kept unmodified, and all four primary driven competitors held on all four affected circuits.

\begin{table}[htbp]
\centering
\footnotesize
\setlength{\tabcolsep}{4pt}
\caption{Composition on 108 new, unlabeled circuits (12 driven, all 12 usable; 96 switched, 33 usable).}
\label{tab:blind108}
\begin{tabular}{llrrrrr}
\toprule
regime & method & answered & derived & failed & median time (s) & check stops\\
\midrule
driven (12) & cost-ordered library (v2) & 12/12 & 12/12 & 91 & 2.76 & 0\\
driven (12) & cost-calibrated library (v3) & 12/12 & 12/12 & 87 & 4.07 & 0\\
driven (12) & direct CPU search & 12/12 & 0/12 & 0 & 372.41 & 0\\
driven (12) & direct GPU oracle & 0/12 & 0/12 & 2 & -- & 0\\
driven (12) & fixed averaging recipe / seq. & 12/12 & 12/12 & 12 & 1.15 & 0\\
driven (12) & fixed balance recipe & 0/12 & 0/12 & 0 & -- & 0\\
\midrule
switched (33) & cost-ordered library (v2) & 33/33 & 22/33 & 340 & 11.02 & 18\\
switched (33) & cost-calibrated library (v3) & 29/33 & 22/33 & 399 & 7.08 & 18\\
switched (33) & direct CPU search & 27/33 & 0/33 & 1 & 2.15 & 0\\
switched (33) & direct GPU oracle & 21/33 & 0/33 & 4 & 2.80 & 0\\
switched (33) & fixed averaging recipe & 0/33 & 0/33 & 0 & -- & 0\\
switched (33) & fixed balance recipe / seq. & 7/33 & 7/33 & 21 & 0.30 / 0.40 & 0\\
\bottomrule
\end{tabular}
\end{table}

Every driven circuit (12 of 12) routed to second-order averaging with a $127.2\times$ median speedup over direct full-equation search ($2.76$\,s versus $372.41$\,s; Table~\ref{tab:blind108}). On switched circuits, the uncalibrated library answered all 33 usable circuits and analytically derived 22 of 33 ($66.7\%$), against 7 of 33 ($21.2\%$) for the fixed balance recipe. It solved 6 circuits (\texttt{v3a\_005}, \texttt{v3a\_009}, \texttt{v3a\_045}, \texttt{v3a\_054}, \texttt{v3a\_086}, and \texttt{v3a\_091}) missed by both direct CPU search and the fixed balance recipe. On four of them (\texttt{v3a\_005}, \texttt{v3a\_045}, \texttt{v3a\_054}, and \texttt{v3a\_086}) direct CPU search found periodic states, but its move \texttt{continue a limit} refused them under the remaining absolute $10^{-9}$ threshold; each holding answer there has a component of order one and one below $10^{-9}$ at the shortest allowed period, $\epsilon = 0.02$. On a fifth, \texttt{v3a\_091}, the root search of the direct route stopped at its 100\,s limit with a single state on the loaded cluster (measured speed 0.90), whereas on the idle cluster (speed 1.66) the same search reached a second state after 55.8\,s, which holds with the powers $(-1/2, 0, -3/4)$ of the library's answer (commit \texttt{90990312}). Six of the 33 usable switched circuits (\texttt{v3a\_002}, \texttt{v3a\_005}, \texttt{v3a\_045}, \texttt{v3a\_054}, \texttt{v3a\_079}, and \texttt{v3a\_086}) held solely because the unit-free check retained variables below $10^{-6}$ at $\epsilon = 0.02$, where the old threshold applied (down to $1.0\times 10^{-17}$ on \texttt{v3a\_086}, a component falling as $\epsilon^7$ to $3.8\times 10^{-26}$ at $\epsilon = 0.00125$). On 16 of the 33, every holding answer has only zero or positive powers of the period: these states approach a rest state of the averaged equations as the period shrinks; the other 17 have a negative power. Empirical cost calibration (v3) preserved the exact 22 of 33 derived count; its lower median first-answer time ($7.08$\,s versus $11.02$\,s) comes from the 4 circuits it did not answer, which v2 answered after 69--211\,s, and on the 29 circuits answered by both the medians are $7.08$\,s (v3) and $6.49$\,s (v2), with v3 faster on 12. It deferred 4 non-derived direct-continuation singular cycles (\texttt{v3a\_044}, \texttt{v3a\_055}, \texttt{v3a\_091}, and \texttt{v3a\_096}) past the 1,800\,s budget. The GPU shooting oracle recovered 18 of 27 switched states found by direct CPU search plus 3 on which direct CPU stopped at the remaining $10^{-9}$ threshold (\texttt{v3a\_005}, \texttt{v3a\_045}, and \texttt{v3a\_054}, all also held in v2 and v3), but returned 0 of 12 driven brackets (combined recall 18 of 39, failing the pre-registered GPU-recall check). In an accompanying 48-equation question-free probe (24 switched, 24 driven, with no question or bracket metadata supplied), 18 of 48 raw equations produced verified predictions (102 of 107 recorded statements were confirmed, $95.3\%$): 18 of 22 regular cycles, 73 vanishing positive-power multi-scale cycles, 5 repeated blowing-up candidates from one equation (\texttt{v3b\_011}, approximate powers $(0, -1/2, 0, -1)$, $0.078\%$ error at $\epsilon = 0.003125$), and 6 of 6 autonomously localized separatrices (opposite outcomes bracketed within $\pm 0.002$ at both held periods). The 102 verified statements are 50 states distinct up to the signs of the variables, and 92 of them extrapolate by power laws states found numerically by the GPU oracle rather than derived ones.

\paragraph{Equations supplied without a question.} In a separate test the engine received 48 unseen circuits, 24 switched and 24 driven, as equations alone, without a label or a question (commits \texttt{0390ea60e} and \texttt{c3f3ba26}). The kinds of result that it looked for
were fixed in the program: switches controlled by the speed of the drive, and periodic states with the powers of the period that they follow. It recorded 107
predictions before they were tested in the full equations at one quarter and one sixteenth of the shortest period
available to the engine, and 102 held, on 18 circuits (14 driven and four switched). Six of the 102 were speed-controlled switches derived by averaging to second
order, and four were periodic states derived from a balance of terms. In the other 92 the state was first found numerically, and the
engine predicted by a power law its position at the shorter periods. A state reached from several starting points was counted each
time; on one circuit the same state was counted five times. Of the five predictions that failed, four were extrapolations on one circuit and
one was a balance of terms on another.

\paragraph{Stored sequences of operations.} A separate test examined whether successful derivations can be reused as single
operations. From 22 three-variable circuits, 104 recurring sequences of operations were extracted and offered as single choices on
144 unseen four-variable switched circuits (commit \texttt{5940e274}, 720 runs at equal compute). Reduced equations were derived on 33 circuits
with the stored sequences and on 32 without them; three sets of random sequences gave 33, 33 and 35. On the 31 circuits solved in both
cases, the stored sequences were slower on 28, by a median factor of 3.7 over the 31. Most of this time was spent inside stored sequences, which were tried before the short paths used by the original library.

\begin{figure}[tp]
\centering
\includegraphics[width=0.64\textwidth]{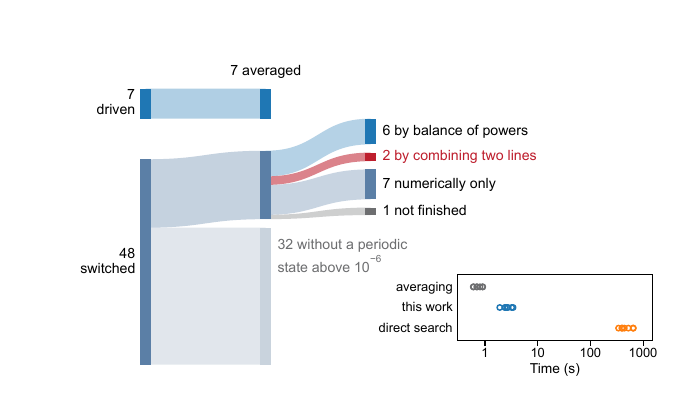}
\caption{\textbf{Results for 55 circuits supplied without a question.} Seven circuits have a smoothly varying drive and 48 have switched couplings. Inset, computing time for the seven circuits with a smoothly varying drive. The derivation graph of circuit~9 and the ten circuits whose law was first reached by combining two derivations are shown in Fig.~\ref{fig:join}e and Fig.~\ref{fig:ten}.}
\label{fig:composition}
\end{figure}

\paragraph{Exchange between lines of calculation.} Every record contains all operations carried out, their inputs and the results that they
produced, so that the ancestry of each result is known. Two inputs of an operation belong to separate lines if neither was derived from the other
and neither is the starting equation. An operation that combines two such inputs joins the lines. The analysis covers the 30 switched circuits on which reduced
equations were derived, eight of the first 48 (commit \texttt{cd5657eb}) and 22 of the 96 above. The fixed balance recipe derived such equations
on 13 of the 30. On ten of the other 17 the first derivation of the engine contains a join (Table~\ref{tab:exchange}). The fixed recipe gave no answer on any of these ten;
the direct search in the full equations found the periodic state numerically on nine of them, without an equation.

All sequences of up to nine operations, the limit of the search, that lead from the starting equation to a confirmed law were then enumerated from the
recorded operations. The 3080 sequences that the engine had listed itself were all among them. On six circuits every sequence contains a join. On the other 24
at least one single line exists. The count refers to the operations carried out within the computing time of the test. On one circuit (\texttt{v3a\_074}) some of the sequences contain two joins; shorter ones exist there.

\begin{table}[htbp]
\centering
\footnotesize
\setlength{\tabcolsep}{2.6pt}
\caption{Laws first derived by joining two lines. The equation is the average of the rates over the period or the expansion of the map over one period. The number in parentheses is the operation, counted from the start, at which a result was obtained. The columns join and test give the operation that combined the two lines and the one after which the law was confirmed. The last two columns give the numbers of sequences that lead to a confirmed law along a single line and with a join. On the first six circuits no single line exists.}
\label{tab:exchange}
\begin{tabular}{llllrrrr}
\toprule
circuit & equation & scaling & powers of the period & join & test & single & with join\\
\midrule
\texttt{ring\_09} & average, second order (10) & followed state (135) & $(0, 2, 0)$ & 141 & 154 & 0 & 336\\
\texttt{v3a\_035} & average, second order (8) & followed state (109) & $(0, 2, 1)$ & 118 & 134 & 0 & 40\\
\texttt{v3a\_050} & average (1) & balance of terms (31) & $(-1, 0, -1/2)$ & 36 & 121 & 0 & 82\\
\texttt{v3a\_068} & average, second order (8) & followed state (85) & $(0, 2, 0)$ & 94 & 107 & 0 & 27\\
\texttt{v3a\_079} & map, next order (28) & followed state (72) & $(3, 0, 2)$ & 121 & 130 & 0 & 28\\
\texttt{v3a\_092} & average, second order (36) & balance of terms (130) & $(-1/2, -1, 0, -1)$ & 143 & 153 & 0 & 68\\
\texttt{ring\_11} & map, next order (58) & balance of terms (39) & $(-5/6, -2/3, -1/3)$ & 121 & 124 & 7 & 62\\
\texttt{v3a\_028} & average, second order (25) & balance of terms (50) & $(0, -1, 0, -1)$ & 65 & 90 & 24 & 6\\
\texttt{v3a\_052} & map, next order (25) & balance of terms (35) & $(-1, 0, -2)$ & 76 & 87 & 107 & 44\\
\texttt{v3a\_082} & average (1) & balance of terms (40) & $(0, -1, 0, -1/2)$ & 45 & 50 & 264 & 445\\
\bottomrule
\end{tabular}
\end{table}

\section{Additional derivations and records}
\label{sec:s12_additions}

This section gives the numerical records of the calculations described in the main text and in Sections S1--S10.

\paragraph{The switch controlled by the speed of the drive: derivation against extrapolation.}
The circuit of Fig.~\ref{fig:threshold} is number 33 in the list of the 40 circuits on which the original and the revised rule were compared (commit \texttt{f6eb8311}). Its equations and parameters are given in Methods. The threshold is the strength $\kappa$ of the pulse at which the final state changes from state~1 to state~2. The leading theory gives the threshold $\kappa_0=0.750000$ at every period. The full equations gave $0.781445$ at the period $\tau=0.025$ and $0.765723$ at $\tau=0.0125$. These two values follow a straight line in the period with the slope $1.2578$, whereas the slope derived from the equations, Eq.~\eqref{eq:speed_threshold}, is $1.2258$. The two ways of continuing the theory were compared at the two shorter periods that had not been examined. For $\tau=0.00625$ and $0.005$ the derivation predicted $0.757661\pm0.000046$ and $0.756129\pm0.000030$, and the extrapolation of the two measured thresholds gave $0.757861$ and $0.756289$. The full equations have their thresholds at $0.757642$ and $0.756116$. The error of the derived threshold is smaller by the factors $11.2$ and $13.7$.

\begin{figure}[tp]
\centering
\includegraphics[width=\textwidth]{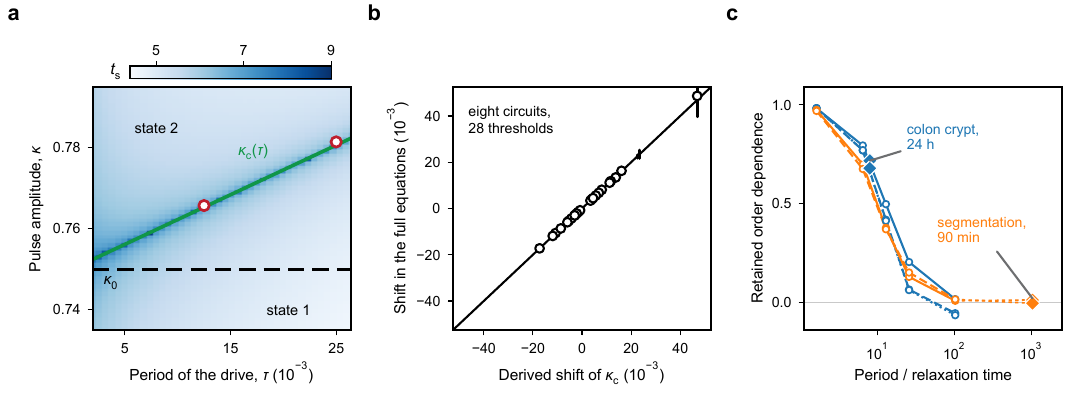}
\caption{\textbf{Dependence of the threshold on the speed and the order of the inputs.}
\textbf{a}, Circuit~33. Time $t_{\rm s}$ needed to leave the unstable state after a pulse $\kappa$. Dashed line, leading theory; red circles, thresholds of the full equations at the two periods examined first; green line, derived threshold.
\textbf{b}, Shifts of the threshold on eight further circuits in the full equations against the derived shifts. Bars, intervals that contain the threshold.
\textbf{c}, Fraction of the effect of the order of the inputs that remains in published models of the intestinal lining (blue) and of embryonic segmentation (orange) when the period of the drive exceeds the relaxation time. Diamonds, physiological periods.}
\label{fig:speed}
\end{figure}

\paragraph{Derived scaling coordinates, adaptive rescaling baseline, period doubling, and prospective continuation test.}
All 26 states from the missed-start cohort served as development cases for the derived coordinate system $y_i = x_i\epsilon^{-\alpha_i}$ (logarithms for strictly positive variables). In commit \texttt{d862cf21} (documented in \texttt{RESULTS\_compare.md} at commit \texttt{45d6c8711}), median phase displacement from $\epsilon = 0.04$ to $0.005$ fell from $732$ to $0.030$ over all 26 states ($\sim 24{,}000\times$) and from $1950$ to $0.042$ on the 18 branches lost in the original variables ($\sim 46{,}000\times$). Pseudo-arclength continuation tracked $26/26$ branches in derived coordinates and $8/26$ in the original variables; natural continuation in $\ln\epsilon$ reached $26/26$ in both representations ($1.79\times$ lower median CPU time in derived coordinates). Under Amendment~1 (commit \texttt{fe73485e8}), a generic adaptive rescaling baseline ($x/s$ updated at each halving or doubling of $\epsilon$) likewise tracked all $26/26$ development states, requiring $2.7\times$ the CPU time of derived coordinates under natural continuation and $3.7\times$ under pseudo-arclength continuation.

In the prospective test on 120 further circuits (commit \texttt{1ffa5abdc}), all 61 predicted states on 11 circuits were confirmed. Pseudo-arclength
continuation reached the shortest period on 48 of them in the original variables and on all 61 in the derived coordinates. Adaptive
rescaling also reached all 61, at $3.1$ times the median CPU time of the derived coordinates. Natural continuation in $\ln\epsilon$ reached all 61 in either
representation at nearly equal cost (median ratio $0.98$), so the derived coordinates reduce the cost of arc-length
continuation but are not needed to reach the states.

Following these 26 development branches toward order-unity periods (commit \texttt{45d6c8711}) exposed 23 period-doubling bifurcations located by solving $\det(I + M) = 0$ with Brent's method to $10^{-12}$ in $\ln\epsilon$; both representations agreed to within $1.5\times 10^{-10}$ on every $\epsilon_c$. Merging seven symmetry-related pairs left 16 distinct transitions (5 attracting and 11 unstable). Every transition was preceded by a complex-conjugate multiplier collision on the negative real axis at $\mu_0$: inside the unit circle for all 5 attracting transitions and outside for all 11 unstable transitions. On circuit \texttt{1f37d3406f} ($\alpha = (-1,-1,-1)$, positive branch), the pair met at $\epsilon_{\mathrm{meet}} = 2.978482$ ($\mu_0 = -0.62367$) and flipped at $\epsilon_c = 3.1061751365$, launching an attracting period-two cycle with $|\Delta x_2| = 0.17558$ solved versus $0.17572$ predicted at $\epsilon_c + 0.01$. Across all 7 attracting starting states (14 two-cycle calculations across two offsets), predicted and solved amplitudes agreed within $0.7\%$ at $\delta = 0.0025$ (and $0.9\%$ at $\delta = 0.01$). The normal-form coefficients $a = -d\mu/d\epsilon$ and $c$ shared the same sign in 15 of the 16 distinct transitions; the sole exception was \texttt{237aa930f3} ($\mu_0 = -11.34346$, $a = -10.160$, $c = +0.1271$). A test on 120 new four-variable circuits (registration \texttt{de8c9757}, scored in commit \texttt{1ffa5abdc}) predicted 61 states on 11 circuits before integration. The balance step (commit \texttt{ab14cb663}) returned persistent regular branches on 16 circuits (168 branches); 5 circuits had no regular branch, and 99 stopped at time limits under a median cluster load of $29/32$. All 61 predicted states held in the full equations. Pseudo-arclength continuation reached the shortest period, $\epsilon=0.0003125$, for all 61 in the derived coordinates and for 48 in the original ones; adaptive rescaling reached all 61 at 3.1 times the median computing time. With natural continuation the two coordinate systems cost the same (median ratio 0.98), so the registered expectation of a lower cost in the derived coordinates was not met.

\begin{figure}[tp]
\centering
\includegraphics[width=\textwidth]{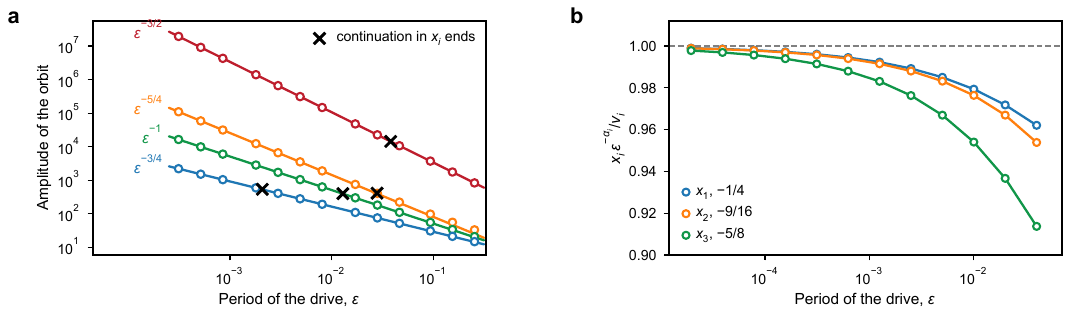}
\caption{\textbf{Amplitudes of diverging orbits in the full equations.}
\textbf{a}, Amplitude of orbits on four circuits. Lines, derived powers; circles, full equations. Crosses, points at which continuation by arc length in the original variables ends.
\textbf{b}, Amplitudes of the ring of main text Fig.~5 divided by the derived laws $v_i\epsilon^{\alpha_i}$. The powers $\alpha_i$ are given in the legend.}
\label{fig:amplitudes}
\end{figure}

\paragraph{Circuits not used in development, and a later version of the search.}
On the 100 circuits of the 108-circuit cohort not used in earlier development, the original library derived $20/25$ solvable switched states ($80\%$, above the pre-registered $30$--$70\%$ band S2). A later version of the search (2.3, commit \texttt{5474f8fa1}) gave the following changes with respect to Table~\ref{tab:blind108}: fixing how a GPU-seeded move propagated states toward longer periods raised its verified answers from $16/78$ to $362/377$ ($96\%$) and lowered the cost-calibrated median first-answer time from $7.08$\,s to $3.86$\,s with zero change in any answered ring, derived count, or discovered power vector. Harmonizing the unit-free zero criterion inside direct CPU continuation (\texttt{direct\_cpu}) allowed it to recover \texttt{v3a\_005}, \texttt{v3a\_045}, \texttt{v3a\_054}, and \texttt{v3a\_086} in under $1$\,s, withdrawing any claim that GPU search alone reached Track~A states missed by CPU continuation.

\paragraph{Reaction--diffusion screens 4 and 5 and development verification of the null-space constructor.}
In the first group of reaction--diffusion models (version~3, commit \texttt{848ce93ca}), all completed tests held: onset type $11/11$ ($10/10$ physical with version~4, commit \texttt{14d0ae629}, after flagging \texttt{1911.11022} for entering negative concentration $u_2 = -40.6 < 0$ at threshold), amplitude $5/5$, first gated fold prediction $1/1$ (\texttt{1501.04890}: predicted/calculated depth $0.918$, gate value $0.086$), pairs between walls $2/2$, and dispersion-fixed onset-type reversals in both directions $2/2$ (\texttt{0801.0797} gradual to jump, $\Delta\lambda \le 3.6\times 10^{-15}$; \texttt{1501.04890} jump to gradual, $\Delta\lambda \le 4.5\times 10^{-13}$). Together with earlier reversals (\texttt{2108.13731/b}, $\Delta\lambda \le 3.0\times 10^{-14}$; \texttt{2105.10701}, $\Delta\lambda \le 7.1\times 10^{-15}$), four independent published models exhibited opposite onset types at invariant linear dispersion. In the second group (version~4, commit \texttt{73d75e48d}; 32 papers, 15 transcribed, 10 with numerical parameters) all tests held: onset type $3/3$ (\texttt{1408.5438}, \texttt{1504.08261}, \texttt{1909.10504/b}), amplitude $1/1$ (\texttt{1408.5438}, $0.00\%$ error), gated fold $1/1$ (\texttt{1504.08261}: predicted/calculated depth $0.990$, both states present below threshold), and pair between walls $1/1$ (\texttt{1408.5438}), with zero dispersion-fixed reversal candidates and one abstention (\texttt{q-bio0506036/a}, conserved total).

On the Holling-III predator--prey model (\texttt{arXiv:2105.10701}), the null-space independence constructor (development verification, commits \texttt{22246d63a}, \texttt{fa93eacb8}, and \texttt{b6ad7ed1a}) selected linear dispersion against cubic onset and located a distinct endpoint ($K = 9.295575$, $q_c = 2.72003913$) compared with the earlier reference ($K = 12.984651$). The dispersion polynomial matched the original system ($K = 6.819797$) within $7.41\times 10^{-15}$, while the cubic coefficient reversed from $-0.24410474$ (measured $-0.24410517$ on 128 nodes) to $+0.15090170$ (measured $+0.15089268$ on 64 and 128 nodes). Reducing the positive linear growth rate fourfold halved the original pattern amplitude ($0.02024139 \to 0.01012020$, ratio $2.00010$) while reducing the constructor endpoint's amplitude by only $0.24\%$ ($0.68583741 \to 0.68417810$, ratio $1.00243$). Below threshold ($K = 9.29460245$, decay rate $2.5\times 10^{-5}$), after $1.6\times 10^6$ model time units a small perturbation decayed to $3.4\times 10^{-15}$ while a prepared pattern persisted at $A = 0.68306867$. All 20 verification trajectories maintained strictly positive populations ($u > 0.986$, $v > 9.37$), and 64- and 128-node grids agreed to within $6.1\times 10^{-11}$.

\begin{figure}[tp]
\centering
\includegraphics[width=\textwidth]{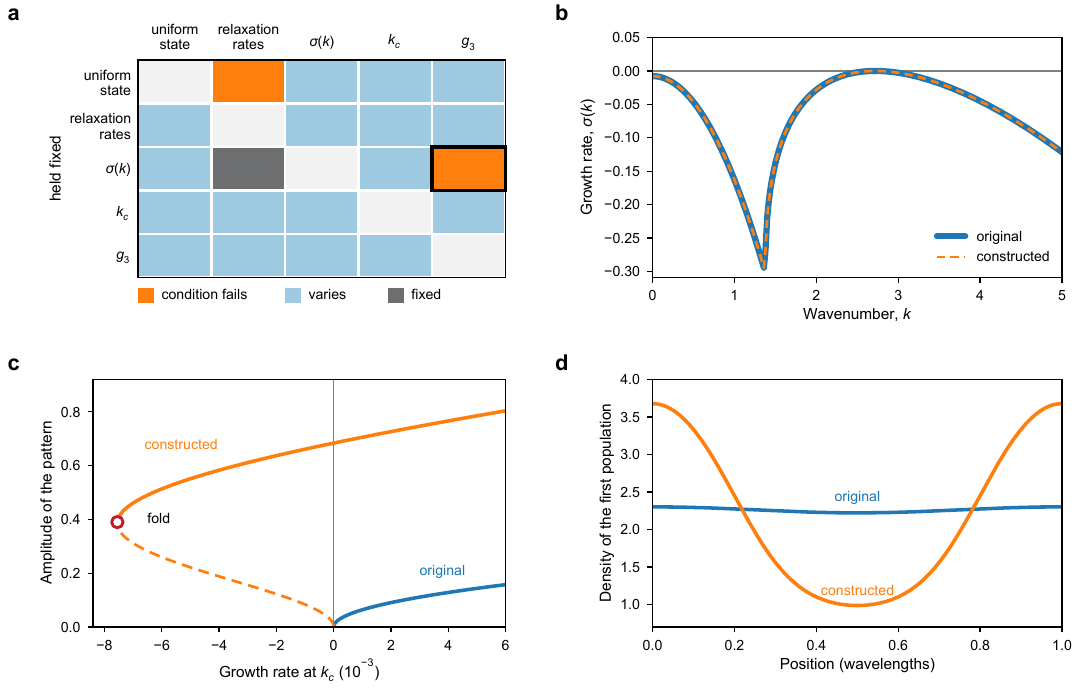}
\caption{\textbf{Two models with the same linear response, derived from a published model of two populations \citep{Kundu2021}.}
\textbf{a}, For each quantity held fixed (rows) the engine determined whether the others (columns) can still vary, and whether a condition on them can fail. Black frame, pair followed in the calculation.
\textbf{b}, Growth rate $\sigma(k)$ of the original model and of the model constructed along the direction that preserves it.
\textbf{c}, Amplitude of the stationary pattern against the growth rate at $k_c$. Dashed line, unstable pattern; red circle, fold.
\textbf{d}, Profiles of the two patterns at the growth rate $10^{-4}$.}
\label{fig:pairs}
\end{figure}

\paragraph{Choosing what to hold fixed.}
The first transfer test produced four statements, only one of which could be decided. A separate test then used all 26 fully specified models from 24 other papers. Eight of ten statements could be decided. All eight concerned a change in the stability of a spatially uniform state without a change in its value. They covered six distinct models, as two papers used the same equations and parameters. The integrations tested uniform perturbations. Stability to spatial variations is a separate question. In four
development cases the engine, comparing every pair of derived quantities, ranked the pair used in the corresponding investigation first or
second. When it selected the quantities itself, it most often found such reversals of the stability of a fixed equilibrium.

\paragraph{Successive cancellations at pattern onset.}
A separate investigation specified the entire linear dispersion relation as the quantity to preserve. Of nine models with a suitable linear onset, seven admitted a zero of the cubic coefficient within the allowed parameter changes. In one of these seven, the model of Basheer and colleagues, a further change preserving this zero led to a zero of the quintic coefficient. The seventh-order coefficient there was approximately $-4.2\times10^8$. The two predictions for this model gave exponents of $1/4$ and $1/6$; the stationary equations gave 0.2502 and 0.1762. At the smallest amplitude in the second calculation the predicted and measured control offsets were $5.4\times10^{-14}$ and $3.3\times10^{-14}$, respectively. Their relative difference exceeded the specified tolerance.

Across the eight cancellations only four laws predicted the control offset to within 10\% throughout the tested range. The exponent in one other model (\texttt{2504.12933/a}) was estimated at the third and fourth amplitudes because the first two lacked predictions. Counting only exponents from the two smallest amplitudes leaves seven estimates. Including tests beside each cancellation, the original analysis counted 33 agreements in 41 comparisons, or 32 in 40 with the latter restriction. Requiring complete six-amplitude grids gives 25 in 32.

\begin{figure}[tp]
\centering
\includegraphics[width=\textwidth]{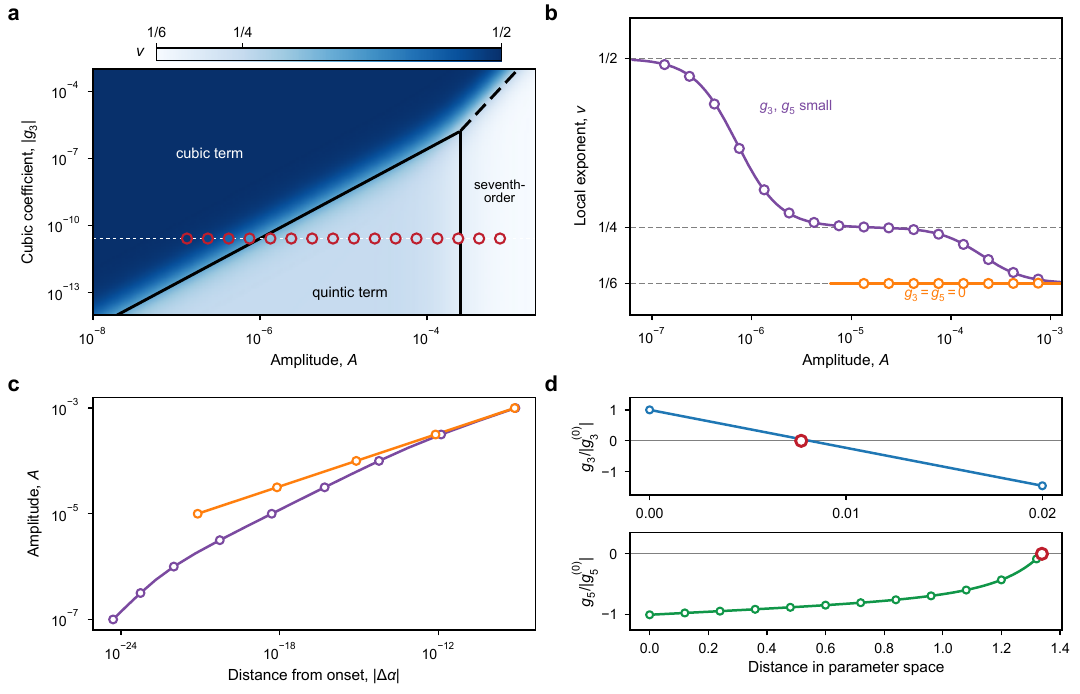}
\caption{\textbf{Local exponents and coefficients in the predator--prey model.}
\textbf{a}, Local exponent $\nu={\rm d}\ln A/{\rm d}\ln\mu$ derived from the amplitude equation, against the amplitude and the cubic coefficient. Black lines separate the regions in which the cubic, the quintic and the seventh-order term limit the growth. Circles, full equations, with the exponent shown by the color.
\textbf{b}, Local exponent along the dotted line of \textbf{a} (purple) and at the double zero of $g_3$ and $g_5$ (orange). Lines, derived; circles, full equations.
\textbf{c}, Amplitude against distance from the threshold for the same two cases.
\textbf{d}, Coefficients $g_3$ and $g_5$ along the two paths followed by the engine, relative to their initial values. Red circles, zeros. Panels \textbf{a}--\textbf{c} were calculated in arithmetic with 50 digits.}
\label{fig:cancel}
\end{figure}

At the smallest amplitudes the full equations gave exponents between 0.246 and 0.250 for the fourth-root laws. Along the second path in the model of Basheer and colleagues $g_5$ rose from $-8.0\times10^4$ to zero, and the full equations gave the exponent 0.167 over a tenfold range of the distance from the threshold. The point was then refined in arithmetic with 50 digits, which gave 0.166667 (Fig.~\ref{fig:cancel}b).

\paragraph{The sixth-root law in the original vessel.}
A further calculation examined whether the law survives in the original vessel. The continuum wavenumber $35.46$ falls between allowed modes of the original no-flux interval $[0,\pi]$. Mode 35 crosses threshold first with $g_3=+0.83$, breaking the cancellation. Re-imposing both zeros at mode 35 restored the sixth-root law with parameter changes of at most $0.37\%$. On an unbounded line the degenerate pattern is unstable to slow modulations, whereas the walls exclude those long waves, keeping the confined pattern stable at both amplitudes tested.

\section{Choosing an experiment that can reveal an instability}

All experiments described in this Supplement are numerical solutions of the full equations. The word is used for a calculation with a chosen size of the sample, stimulus, observable and duration.

\paragraph{What a measurement excludes.}
Consider a small perturbation of a steady state $z_*$. If the linearized equations have a real eigenfunction $\phi$ of growth rate $\lambda$, a displacement $\eta\phi$ evolves initially as $\eta e^{\lambda t}\phi$. Let $P$ project onto the disturbances the apparatus can impose and let $C$ denote the observation. The engine considers launches of individual modes. To test a mode in this way requires
\[
  P\phi=\phi,\qquad C\phi\ne 0,\qquad \lambda T\geq 1.
\]
The last condition sets the required gain at one factor of $e$ in the available time $T$. A mode absent from the domain cannot be launched at all. For example, on a periodic interval of length $L$, modulations must have wavenumbers $2\pi j/L$ with integer $j$. Doubling $L$ admits an additional modulation between each neighboring pair of old ones.

The allowed changes were specified in advance. The calculation can enlarge a periodic specimen by complete cells, replace uniform excitation by separate displacements, resolve individual responses in place of their mean, or extend the observation. It identifies the conditions that each growing mode fails and chooses the mode requiring the fewest changes, breaking ties by smaller specimen and then by shorter time to grow by $e$. A time extension aims at a logarithmic gain of 1.1 within the time budget. These comparisons concern normal modes, not the largest transient amplification of arbitrary initial data.

\paragraph{Stripe calculation used in development.}
Equation 27 of Waters, Yates and Dawes (Physica D \textbf{471}, 134427, 2025) reads
\[
 u_t=u_{xx}+u+2u^2-\rho uv,\qquad
 v_t=D_2 v_{xx}+3u^2-\rho uv,\qquad \rho=11/5.
\]
At the upper end of the range used for their amplitude calculation,
$D_2=11(2+\sqrt 3)/10+\exp(-2)$.
The stripe was solved in a cosine expansion through harmonic 12 with
$k_c=\sqrt{\sqrt{3}-1}$. On an interval of $n$ wavelengths a perturbation takes the form
\[
  \phi(x)=\operatorname{Re}\left[e^{i j k_c x/n}
                       \sum_{m=-10}^{10}v_m e^{imk_c x}\right].
\]
Linearizing the reaction about the stripe couples the harmonics through the Fourier coefficients of its Jacobian. Diffusion subtracts $(m+j/n)^2 k_c^2\operatorname{diag}(1,D_2)$ in each diagonal block. After omitting the neutral translation, the leading modulation rates for $n=5$ and $6$ were $-0.000798$ and $+0.004545$, respectively. At the selected time of 242 model units the measured amplitude ratios were 0.8244 and 3.0042. The pulse for each length followed its own mode. This comparison tests persistence of a pattern, whereas the three-wavelength experiment in the original article measured its amplitude.

The calculation was repeated at smaller distances $\delta$ from the threshold, with $D_2=11(2+\sqrt3)/10+\delta$. At each distance the stripe was solved again and the largest growth rate was calculated for all $j$ on intervals of 2 to 64 wavelengths. Table~\ref{tab:stripe_lengths} gives the shortest unstable interval. The results with 12 and with 18 harmonics are identical to the digits shown. On all these intervals the stripe is stable to disturbances with its own period.

\begin{table}[h]
\centering
\small
\caption{Shortest periodic interval on which the stripes of Waters, Yates and Dawes are unstable.}
\label{tab:stripe_lengths}
\begin{tabular}{lcccrr}
\toprule
$\delta$ & amplitude of $u$ & \multicolumn{1}{c}{$n$} & & rate for $n-1$ & rate for $n$\\
\midrule
$e^{-2}$ & 0.4592 & 6 & & $-0.000798$ & $0.004545$\\
$e^{-3}$ & 0.3792 & 9 & & $-0.000295$ & $0.001462$\\
$e^{-4}$ & 0.3064 & 14 & & $-0.000073$ & $0.000411$\\
$e^{-5}$ & 0.2441 & 22 & & $-0.000053$ & $0.000078$\\
$e^{-6}$ & 0.1928 & 35 & & $-0.000033$ & $0.000001$\\
$e^{-7}$ & 0.1514 & 58 & & $-0.000003$ & $0.000004$\\
\bottomrule
\end{tabular}
\end{table}

\paragraph{New equations and specimens.}
The operation, distributions and decision rule were fixed after the stripe calculation and before drawing 12 instances of each family. The local reaction equations were read as FieldBridge realizations. No realization was discarded. These are new parameter and network instances, not new published models. The two spatial families allowed one to eight copies of a periodic cell of length $2\pi/k$. In the first,
\[
 u_t=u_{xx}+a-u+u^2v,\qquad
 v_t=\tau[D v_{xx}+b-u^2v],\qquad b=1-a,
\]
the initial equilibrium is $(1,b)$. Uniform draws used $a\in[0.045,0.21]$, $\tau\in[6,9]$, $D\in[3,18]$ and $k\in[0.98,1.65]$. For a uniform state the calculation considers each allowed wavenumber until diffusion makes the symmetric part of the linearization strictly negative for all higher harmonics.

In the second family the two real components of $Z$ satisfy
\[
 Z_t=Z_{xx}+Z(1-|Z|^2-c|Z|^4).
\]
Here $Z=R e^{ikx}$ with $R^2+cR^4=1-k^2$, $c\in[0.02,0.65]$ and $k\in[0.50,0.83]$. As for the stripes, the calculation allows perturbations of a longer period than the underlying wave.

In the third family, between five and ten elements interact according to
\[
 \dot u_i=-r u_i-c u_i^3+\frac{d}{n}\sum_{j=1}^n w_{ij}(u_i-u_j).
\]
The symmetric weights $w_{ij}$ for distinct pairs were drawn independently on $[0,1]$, with $r\in[0.15,0.55]$, $c\in[0.5,2]$ and $d\in[-0.35,1.5]$. Every uniform displacement decays. For sufficiently positive $d$, differences grow. Symmetry forces every growing linear mode to have zero mean, so this family specifically tests the distinction between exciting a mode and detecting it. The initial stimulus and observation were independently chosen to be uniform or spatially resolved. Both were spatially resolved for the two continuous systems. All three families started with a time allowance of 0.8 or 12 and permitted an increase to at most 100.

In the network of Fig.~\ref{fig:network}a,b a uniform pulse decays to 42\% of its initial size and the derived pulse grows threefold within 1.8 units of time.

\paragraph{Tests in the nonlinear equations.}
The complete list of experiments, perturbations and controls was recorded before integration. Each measurement used two solutions, with and without the perturbation. Their difference at the chosen time was compared with the initial displacement in the same observable. For a perturbation invisible to a mean detector, the denominator was the root-mean-square initial displacement. The original instrument was tested separately. Each proposed change was then removed in turn; for a change of size every smaller allowed specimen was tested with the other changes in place.

The nonlinear equations were integrated in physical space with Fourier differentiation and a backward differentiation formula for the continuous systems, and with an explicit Runge--Kutta method of order eight for the networks. Repeating each test halved the initial root-mean-square amplitude from $10^{-5}$, tightened the relative tolerance from $10^{-11}$ to $2\times10^{-12}$ and doubled the spatial resolution in the continuous systems. Both measured logarithmic gains had to be at least 0.98 and within 0.02 of the prediction. The gain had to remain below $e$ in each control, and absolute gains from the two resolutions had to agree within 0.02.

The criterion required at least six successful changes across at least two families and success in at least 80\% of attempted redesigns. Ten chemical systems, five periodic waves and eight networks met all conditions. Eight experiments required both a larger specimen and more time. Six required more time alone, three a larger specimen alone, three a different measurement and two a different stimulus. One required both a different stimulus and a different measurement. Its five initial displacements in units of their root-mean-square magnitude were $(-0.651,1.639,-0.784,0.690,-0.894)$. Their sum vanishes before rounding. The growing and uniform modes had rates $0.607$ and $-0.480$, respectively. The engine chose an observation time of 1.813.

One further system already showed the required growth. In twelve systems the search found no growing mode. The original experiment completed in eleven of those twelve. For wave 19 the implicit integration stopped at time 4.50 before reaching time 12. A subsequent calculation with the explicit solver gave a gain of 0.31836 at both resolutions. The original check remains incomplete. Absence of a growing mode in the search does not establish stability outside the tested class of disturbances.

\paragraph{The engine's own confirmations.}
Every choice between the equations and the experiment followed from rules fixed before the calculation. They took all
eight laws derived in the test on published models, the six amplitudes at which each had been confirmed, and one
wavelength as the original specimen. The cost of an experiment was the product of ring size and
time for growth by a factor $e$. The least costly ring had 71 wavelengths. Allowed 1.1 times its observation time, the
design program then proposed the smallest ring that reaches this growth, 67 wavelengths. An earlier
calculation had found the instability of the sixth-root pattern at two other amplitudes and none for the fourth-root law of the same model; for the other six
laws the answer was unknown. The
seven models had been selected by fixed rules, and a language model had transcribed their equations from the papers. One
of the 48 amplitudes has no stationary pattern.

The full equations were integrated at two resolutions. On the proposed ring of 67 wavelengths the logarithm of the gain
was 1.0237 and 1.0236, against a forecast of 1.0235. On the single wavelength it was $-1.621$ and $-1.620$, against
$-1.618$. On each of the 66 smaller rings the gain stayed below $e$. It came closest on 66 wavelengths, at 2.717, because
the program proposes the smallest ring that reaches the required gain in the time allowed. Disturbances decayed on rings of
up to 48 wavelengths and grew from 49 on, as forecast. By the forecast, the shortest ring on which a disturbance grows has 49,
146 and 468 wavelengths at amplitudes 0.0036, 0.0020 and 0.0011; at the three smaller amplitudes none grows on up to 1024. For each of the seven fourth-root patterns, the least stable
disturbance of a ring of 67 wavelengths was integrated for the time in which it was forecast to fall by a factor $e$, and
the logarithm of the gain was $-1.000$ at both resolutions. Over all 75 experiments the largest difference from the forecast
logarithm was 0.0034. Three details were changed after the forecasts and before these integrations: the test for stable
patterns, the rule for the time step, and the integrator, which became a fourth-order scheme because a second-order one would have needed
millions of steps.

\paragraph{Parameters around the double zero.} A separate calculation examined how far from the double zero the instability persists. One of the parameters $c$, $d$, $\beta$ and $\delta_v$ of the predator--prey model was changed ($\beta$ is here the parameter of the reaction) and the others were fixed at the double zero. The control $\alpha$ was then adjusted so that the stationary pattern of the full equations had the amplitude $A=0.0072$, at which the prey density varies by 41\% to 46\% about its mean. The growth rates of all disturbances were calculated from the linearized full equations. The pattern is stable on one wavelength and unstable on long rings for changes of $c$ from $-0.5\%$ to $+2\%$, of $d$ from $-2\%$ to $+0.5\%$, of $\beta$ from $-5\%$ to $+2\%$ and of $\delta_v$ from $-5\%$ to $+1\%$, at every value calculated in these intervals ($\pm0.5\%$, $\pm1\%$, $\pm2\%$ and $\pm5\%$). At the ends of the intervals the shortest unstable rings carry 45 and 13, 14 and 39, 25 and 36, and 12 and 45 stripes, respectively. The growth rates at the ends agree to five digits between 64 and 96 points per wavelength. At the next values calculated outside the intervals the pattern is either stable on long rings as well or unstable on one wavelength.

The calculation covers disturbances along one dimension. A separate calculation examined the sixth-root stripes on a surface.
At the amplitude 0.0036 a pair of waves inclined to them by $\pm60^\circ$ grows at the rate $6.67\times10^{-3}$, against
$3.49\times10^{-6}$ for the fastest disturbance along a ring of any length. The rate is $1.85A$ at this amplitude, $1.77A$ at 0.0020 and
$1.69A$ at 0.0010, and it approaches $1.587A$, the coefficient of the quadratic coupling of three waves at $60^\circ$. The full
equations on a periodic surface of four wavelengths by four rows of spots, started from the stripes with a random disturbance of $10^{-6}$, ended in a
stationary hexagonal array with prey densities between 0.013 and 0.19, the same at 16 and 24 points per wavelength. The other seven patterns were examined along one dimension only.

The stripes and the spots were then followed along $\alpha$ with all other parameters fixed. The uniform state is unstable below the threshold $\alpha=0.98486$.
The stripes of the critical wavelength that grow from the threshold exist down to $\alpha=0.8597$, and the pair of waves at $\pm60^\circ$ grows on all 111 calculated
states, at a rate of at least $0.076A$. Stripes of 13 other wavenumbers, from 0.5 to 1.8 times the critical one, were followed in the same way down to $\alpha=0.80$
or to the end of their branch. Each of the 1,040 calculated states is unstable to the pair at $\pm60^\circ$, to a disturbance along the stripes' wavevector or to a bending of the stripes.
Spots of the critical wavelength are stable against disturbances with their own period from $\alpha=1.00096$, which is 1.6\% before the threshold, to 0.958. Between 1.0005 and 0.980 they were also tested against disturbances
of 24 other wavevectors at five values of $\alpha$, and all of these decay. In the full equations, spots with a random disturbance of $10^{-3}$ persist at $\alpha=1.000$, where the uniform state is stable as well, and
disappear at 1.004. A small random disturbance of the uniform state decays at 0.987 and grows into spots at 0.980. An independent calculation with FieldBridge gave the same range of stable spots.
Both effects of the quadratic coupling, the breakup of weak stripes and stable spots before the threshold, are known in other reaction--diffusion models \citep{Uecker2014}.

\paragraph{Why the second cancellation exposes the instability.}
Let $A$ be the amplitude of the pattern, $g_3'$ the derivative of the
cubic coefficient with respect to wavenumber at $k_c$, and $\xi^2=-\sigma''(k_c)/2$. A uniform change of amplitude decays
at the rate $|\lambda_A|$, equal to $4|g_5|A^4$ for a fourth-root law and $6|g_7|A^6$ for the sixth-root law. Coupling
between the local spacing and the local amplitude opposes this decay. A modulation of wavenumber $q$ grows for $q<q_c$, with
\[
 q_c^2=\frac{\beta\,g_3'^2A^4-\xi^2|\lambda_A|}{\xi^4},
\]
where $\beta=1.52$ at the double cancellation follows from the cubic terms that contain a gradient. For a fourth-root law
both terms fall as $A^4$, so a small pattern is stable at every amplitude or at none, according to whether
$4|g_5|\xi^2$ exceeds $\beta g_3'^2$. For the sixth-root law the second term becomes negligible as $A$ decreases, and
$q_c\simeq\sqrt{\beta}\,|g_3'|A^2/\xi^2$. The length of the shortest unstable ring, $2\pi/q_c$, then grows as $A^{-2}$.
Between amplitudes 0.0011 and 0.0020 the spectra give the exponent $-1.95$, and between 0.0020 and 0.0036, where the second
term counts, $-1.82$. The decay rate on one wavelength scales as $A^{5.9}$ and the largest growth rate as $A^{3.8}$ between
0.0011 and 0.0020, close to the sixth and fourth powers of the relaxation and of the coupling. For the
fourth-root laws the decay rate on one wavelength scales as $A^{4.0}$ at the smallest amplitudes.

\section{Inquiries that start from equations}
\label{sec:equations}

\paragraph{Input.} Each run receives a file with the governing equations, the parameter values, the rates that are modulated, the displacement that may be applied and the observable, together with a limit on the computing time. The file of the two coupled modes contains no question and no period. The equations and the parameters $(a_1,a_2,c,q,h,w)=(1,1.2,0.35,0.4,0.08,0.3)$ were fixed before any driven trajectory of the system had been calculated. The coupling is modulated as $c+0.175\cos(2\pi t/\tau)$ and the bias as $h\pm0.2\sin(2\pi t/\tau)$, where the sign is the order of the two inputs. The library supplies the operations: stationary states and their stability, the dividing curve, the first and second order of averaging, and the integration of the full equations.

\paragraph{First question and first law.} The engine found the stable states $(-1.0149,-0.4136)$ and $(1.0456,0.0486)$ and the unstable state $(-0.0728,-0.0220)$ between them. The dividing curve passes through the unstable state in the direction $(-0.14857,0.98890)$. Let $\ell=(0.98890,0.14857)$ be normal to it. A pulse of size $\kappa$ along the tangent leaves the state at the distance $H\kappa^2/2$ from the curve, with $H=0.10425$. A pulse launched halfway through a period meets the oscillation of the state at a point that depends on the order of the inputs. The displacement normal to the curve is $\mp0.03187\,\tau$. Of this value 0.03148 comes from the oscillation of the bias at the moment of the pulse, and 0.00040 from the action of one input on the displacement produced by the other. The window is $|\kappa|<\sqrt{2\times0.03187\,\tau/H}$ for the order that opens it and is absent for the reverse order. The first question reads in full: ``a kick tangent to a curved dividing surface of the mean equations: whether an order of the drive opens an interval of kicks that select the other side''.

\paragraph{Second question and second law.} The second question reads in full: ``the edges of a window depart from the first order by a half-width error that scales as the period to the power three halves, or by a center error that scales as the square of the period, or both''. Table~\ref{tab:edges} gives the edges at the three periods of the first calculation and at the two shorter periods of the second one. The differences at the first three periods give a displacement of the center that falls by a factor of 4.1 when the period is halved, close to the factor 4 of a term proportional to $\tau^2$. After the run the edges were located again with a resolution of about $10^{-9}$, and these values are shown in Fig.~\ref{fig:inquiry}f. The lower edge at the period 0.006439, for example, was predicted with an uncertainty of $1.3\times10^{-7}$. At the two shorter periods the errors of the second order are 80 to 260 times smaller than those of the first. When the period was halved in the first calculation, the width of the window fell by a factor of 1.4141, against $\sqrt2=1.4142$.

\begin{table}[h]
\centering
\small
\caption{Edges of the window of pulses for two coupled modes. The second order was derived after the first three periods had been tested.}
\label{tab:edges}
\begin{tabular}{llll}
\toprule
period $\tau$ & first order & second order & full equations\\
\midrule
0.036793 & $-0.149679$, $0.150307$ & -- & $-0.149535$, $0.150415$\\
0.018396 & $-0.105906$, $0.106221$ & -- & $-0.105869$, $0.106245$\\
0.009198 & $-0.0749205$, $0.0750777$ & -- & $-0.0749100$, $0.0750848$\\
0.006439 & $-0.0626939$, $0.0628040$ & $-0.0626888319$, $0.0628066971$ & $-0.062688832$, $0.062806697$\\
0.003219 & $-0.0443429$, $0.0443979$ & $-0.0443414843$, $0.0443984795$ & $-0.044341484$, $0.044398479$\\
\bottomrule
\end{tabular}
\end{table}

\paragraph{All runs.} Table~\ref{tab:runs} lists every run of this sequence, including those made while it was being developed. On the circuit with saturating feedback the six predicted edges of the first order failed at each of the three biases, and the twelve predictions of the second order were correct each time. The errors of the edges fell from between $2\times10^{-4}$ and $8\times10^{-4}$ to at most $4.1\times10^{-8}$. On the prey--predator model the six second-order edges are recorded as failed because the test read each edge outside the interval that enclosed it. A later calculation found all four edges inside the stated intervals. On the curved double well six predictions of the second order remained undecided. On the optical cavity all predictions of the first order were correct and no second question was asked. The symmetric double well has no window, and the first version of the sequence stopped on the cubic reaction without a prediction. For the genetic toggle switch the periods were given and the question was written by the engine. For the rings given as text the kind of the first question was given as well.

\begin{table}[t]
\centering
\footnotesize
\setlength{\tabcolsep}{4pt}
\caption{Runs that start from equations. Time in seconds; predictions that were correct, wrong or undecided. Systems marked new had not been used in the development of the sequence. $^\dagger$In the form of Table~\ref{tab:pairs}, with $a=2.8678$, $b=2$, $m=1.1492$, $g_0=-0.45813$ and $g_1=3.0218$.}
\label{tab:runs}
\begin{tabular}{llrrrrl}
\toprule
system & use & time & correct & wrong & undecided & commit\\
\midrule
two coupled modes (main text) & new & 5\,233 & 53 & 0 & 0 & \texttt{d6e232e6}\\
saturating feedback, $h=0.08$ & new & 5\,913 & 47 & 6 & 0 & \texttt{90e77ea5}\\
saturating feedback, $h=0.12$ & new & 4\,167 & 47 & 6 & 0 & \texttt{90e77ea5}\\
saturating feedback, $h=0.16$ & new & 3\,818 & 47 & 6 & 0 & \texttt{90e77ea5}\\
genetic toggle switch, exponents 2 and 3 & new & 3\,614 & 41 & 0 & 0 & \texttt{73378558}\\
prey--predator model with an Allee threshold & new & 17\,630 & 49 & 6 & 0 & \texttt{1e3b3e71}\\
curved double well & new & 3\,684 & 49 & 0 & 6 & \texttt{2e7b74cc}\\
symmetric double well & new & 0 & 0 & 0 & 0 & \texttt{a0e17ff6}\\
optical cavity with thermal shift, pump 37 & new & 13\,271 & 43 & 0 & 0 & \texttt{e66f9fc7}\\
optical cavity with thermal shift, pump 40 & new & 9\,987 & 42 & 0 & 0 & \texttt{e66f9fc7}\\
optical cavity with thermal shift, pump 43 & new & 8\,521 & 41 & 0 & 0 & \texttt{e66f9fc7}\\
FitzHugh--Nagumo circuit, first version & development & 520 & 27 & 9 & 5 & \texttt{ec0681c3}\\
FitzHugh--Nagumo circuit, second version & development & 4\,277 & 54 & 0 & 0 & \texttt{ec0681c3}\\
FitzHugh--Nagumo circuit, third version & development & 4\,307 & 53 & 0 & 0 & \texttt{ec0681c3}\\
FitzHugh--Nagumo circuit, fourth version & development & 1\,205 & 41 & 0 & 0 & \texttt{227bbe1d}\\
cubic reaction with a buffer, first version & new & 21 & 0 & 0 & 0 & \texttt{a0e17ff6}\\
cubic reaction with a buffer, second version & development & 14\,206 & 49 & 6 & 0 & \texttt{227bbe1d}\\
two-variable system 55 (Table~\ref{tab:pairs}) & known law & 609 & 54 & 0 & 0 & \texttt{cb266093}\\
two-variable system 845$^\dagger$ & known law & 316 & 54 & 0 & 0 & \texttt{cb266093}\\
ring given as text, 1 & new & 2\,338 & 21 & 0 & 0 & \texttt{9d6f22e3}\\
ring given as text, 2 & new & 1\,128 & 21 & 0 & 0 & \texttt{9d6f22e3}\\
ring given as text, 3 & new & 1\,320 & 21 & 0 & 0 & \texttt{244f3f02}\\
ring given as text, 4 & new & 1\,834 & 21 & 0 & 0 & \texttt{244f3f02}\\
\bottomrule
\end{tabular}
\end{table}

\paragraph{Liquid crystal.} The sequence was repeated on a two-variable model of the alignment of a nematic liquid crystal at a surface with two preferred directions, with stiffness $k=0.8$, 1.0 and 1.2 (commit \texttt{9e0c234d}). The first order gave 41 predictions at each stiffness, of which 33, 33 and 34 were correct. The predictions that failed are the edges of the window and the ratios of its widths. The second order gave 12 predictions at each stiffness, and all 36 were correct. Its errors lie between $2\times10^{-7}$ and $1.8\times10^{-6}$, against $3\times10^{-4}$ to $1\times10^{-3}$ for the first order. An extrapolation from the edges measured at three periods, recorded before the test, had errors between $2\times10^{-6}$ and $7.7\times10^{-6}$ and was less accurate at all 12 edges.

\paragraph{Revision of the rule for continuing.} The rule consists of five conditions: the prediction is on record; all predictions of the threshold were correct; the threshold of the full equations is on file; at two or more periods the difference between predicted and measured threshold, divided by the period, exceeds the resolution and has a common value; the first calculation contains a prediction of the threshold. Without the first, third or fourth condition no circuit was reopened. Without the second, one circuit was reopened, with 7 of 7 predictions correct. Without the fifth, 12 were reopened, with 41 correct and 4 wrong. Without both, 13 were reopened, with 48 correct and 4 wrong (commit \texttt{ebabf26c8}). On 40 circuits drawn afterwards the original rule found a pulse whose effect depends on the speed of the drive on two, the adopted rule on three, circuit 33 among them, and an earlier, broader rule on five. The earlier rule had already reached circuit 33.

\paragraph{Data of the article figures.} Fig.~\ref{fig:join}b--d: circuit 9, means of $x_1$ over one period. In the periodic state the mean is $0.013587\,\epsilon^2$ at the periods 0.08, 0.04, 0.02, 0.01 and 0.005, equal to $\epsilon^2F/b$ with $b=1.9714$ and $F=0.02679$. The value of $x_1$ at the start of a period, which contains the oscillation within the period, is $0.067448\,\epsilon^2$, as derived by the engine from the map over one period. For the relaxation the equations were integrated at the period 0.02 from $x_1=0$ with the other two variables at their periodic state. Fig.~\ref{fig:eleven}c: the contributions of the terms $\epsilon x_1$, $\epsilon^2x_0^2$, $\epsilon^3x_0^2x_2^3$, $\epsilon^3x_0^2x_1x_2$ and $\epsilon^4x_0^4x_2$ to the change of $y_1$ are $-8.151$, $25.468$, $-23.691$, $-55.815$ and $62.189$. Fig.~\ref{fig:amplitudes}a: four of the motions on new circuits that pseudo-arclength continuation in the original variables lost before the shortest period, one of each group with the same size at the shortest period: circuits \texttt{89aaf117e4}, \texttt{9e2506cde5}, \texttt{083feaddc3}, \texttt{fe1151dd5f}, \texttt{beec735ed6} and \texttt{c9ba04a727}. The size is the largest value of a signed variable over one period. Continuation at prescribed periods, without the arclength, follows these motions in both kinds of variables. The circuit abandoned on 12 December, with predicted threshold 0.75 and thresholds 0.81426 and 0.78213 in the full equations at the periods 0.025 and 0.0125, has the derived slope 2.5875. At the periods 0.00625 and 0.005, not used before, the predicted thresholds are 0.766172 and 0.762938 and those of the full equations 0.766152 and 0.762925. The pulse 0.764555 leaves the circuit in one state at 0.00625 and switches it at 0.005, as predicted.

\section{Constructions through unbounded intermediates}
\label{sec:bridges}

A change of a model is the removal of one term, or the extension of the range of one parameter. For 134 models from published articles and from the literature on devices the engine generated all single changes and retained those after which the variables grow without bound. It then combined these changes in pairs and integrated the resulting equations. A pair is counted if each of its changes alone leads to unbounded growth and both together leave the motion bounded. There are 42 such pairs in 22 models, 27 pairs in published models and 15 in models of devices (commit \texttt{0bbfd4f5}).

An example is the driven Kerr oscillator, in which the term $(K(x^2+y^2)-\Delta)\,y$ in $\dot x$ and the term $-(K(x^2+y^2)-\Delta)\,x$ in $\dot y$ form a rotation of the vector $(x,y)$. If one of them is removed, the remaining one feeds one variable without a return, and the motion grows without bound. If both are removed, the rotation is absent and the motion is bounded. A sequence of changes that requires a bounded motion after every step cannot make this construction.

The 42 systems were examined individually. In most of them the two changes remove the two halves of a rotation or of an exchange between two variables. In others the bounded system has a line of stationary states, an oscillator that only transmits a coupling, or a single stable state in place of several. All of these behaviors are known. For combinations of three changes, in which each change alone and each pair lead to unbounded growth, 831 triples in 55 models were integrated, and three of them are bounded. They belong to the same classes.

\section{A law of the library replaced by a law that the engine composed}
\label{sec:constructed}

\paragraph{Failure and replacement of the law.} One law of the library had been correct in all 198 predictions. Then it failed. It states how the duration of a short burst depends on the period of the drive, and it gave the exponent 3/2 where the full equations gave 1.35. The engine took the law apart, found the wrong step and built the law that replaced it.

\begin{figure}[tp]
\centering
\includegraphics[width=\textwidth]{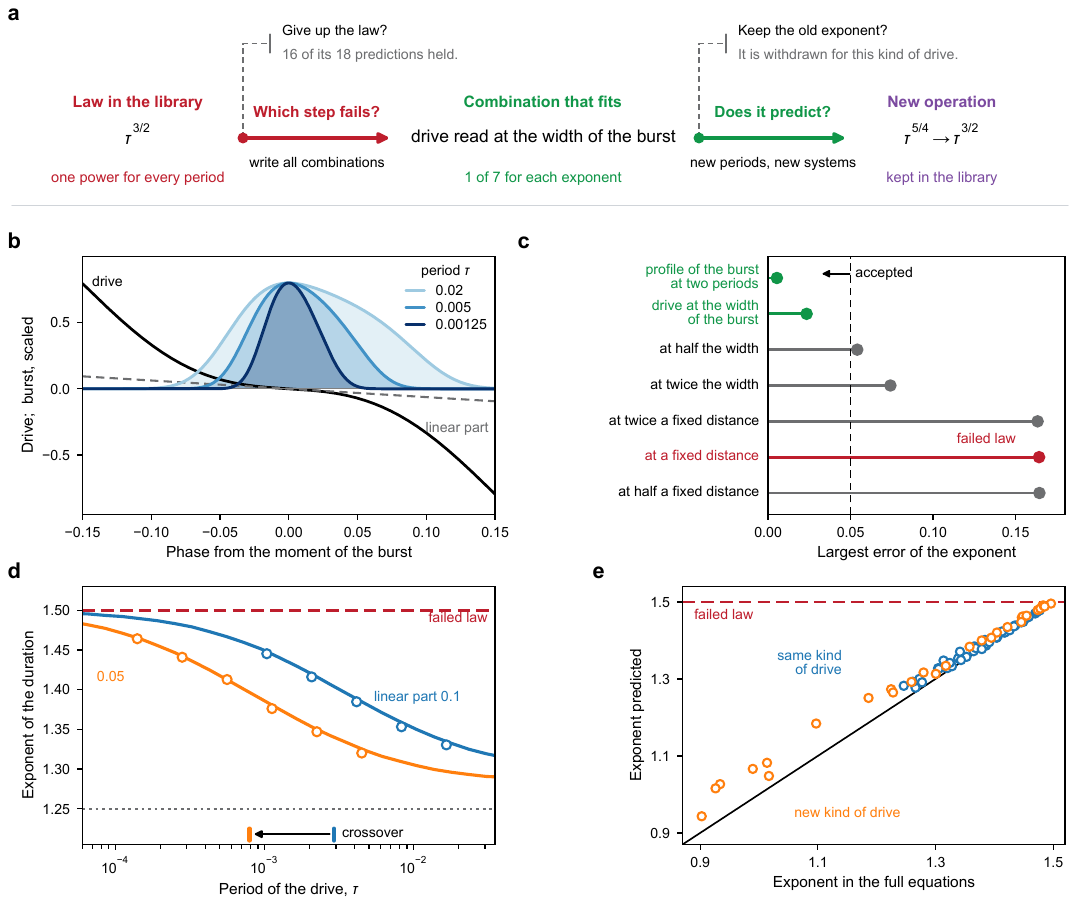}
\caption{\textbf{The engine replaces a failed law.}
\textbf{a}, Course of the investigation. The question above each arrow leads to the next result. Dashed lines, alternatives that the evidence excluded.
\textbf{b}, The drive near the moment of the burst (black), its linear part (dashed), and the bursts of $u$ in the full equations at three periods $\tau$, each scaled to the same height. A faster drive gives a narrower burst, which extends less far into the cubic part of the drive.
\textbf{c}, The seven sequences of steps that give the exponent of the duration, named by the way in which they take the drive, and their largest error against the full equations at four periods. The dashed line is the accepted error. The engine kept the sequence with the smallest error (top).
\textbf{d}, Exponent of the duration for two strengths of the linear part. Lines, new law. Circles, full equations between neighboring periods that had not been used before. Bars at the bottom, derived periods at which one power gives way to the other. Dotted line, exponent of the cubic part alone.
\textbf{e}, Exponents predicted by the new law for six systems on which it had not been used, against those of the full equations. Blue, linear and cubic part. Orange, linear part and fifth power.}
\label{fig:burst}
\end{figure}

The law describes motions that consist of short bursts. The system has two variables $u$ and $y$, which act on each other through two oscillating drives. In its equations
\begin{equation}
\dot u=u\left[a-bu+g_1q_1(t)\,y^2\right],\qquad \dot y=my+g_0q_0(t)\,u ,
\label{eq:burst}
\end{equation}
the rate of $u$ is proportional to $u$ itself, as it is for the size of a population. Such a variable can be extremely small during most of a cycle of the drive and then grow to a large value within a short time. The drives $q_0$ and $q_1$ have the period $\tau$ and average to zero. Averaging removes both couplings and predicts that $y$ grows without limit. In the full equations the motion is bounded, because $u$ appears in one short burst in every cycle and pushes $y$ back (Fig.~\ref{fig:burst}b). According to the law of the library the duration of the burst is proportional to $\tau^{1+1/r}$, where $r$ is the power with which the integral of the drive falls from its largest value. The 198 correct predictions covered abrupt, sinusoidal and flattened drives.

The law failed for a drive that crosses zero with a linear and a cubic part. Its other 16 predictions for the same motion were correct, so that the physics was right and one step of the calculation was wrong. The library holds the elementary steps of this derivation. The engine wrote out every sequence of steps that ends in an exponent, seven for the duration of the burst and seven for its height, and compared them with the full equations at four further periods (Fig.~\ref{fig:burst}c). The sequences that succeeded take the drive over the width of the burst. The law that failed had taken it at a fixed small distance from the center of the burst.

A burst responds to the drive only while it lasts. A wide burst extends into the region in which the cubic part of the drive dominates, and a narrow one is confined to the linear part. The width depends on the period and the exponent depends on the width, so that no single power describes the bursts. The exponent rises continuously toward 3/2 as the drive becomes faster (Fig.~\ref{fig:burst}d), and the new law gives the period at which one power gives way to another.

The old law was withdrawn for the two exponents. The new one reproduced 176 other numbers of the old law without a difference and took its place in the library. It was then correct in all 42 predictions for a second system and for a drive with a weaker linear part.

The last test used six more systems, with two strengths of the linear part, and the new law was applied without change. The old law was correct in one of 12 predictions. The new law was correct in all 66 (Fig.~\ref{fig:burst}e).

\paragraph{Equations and the original law.} The driven systems of two variables obey Eq.~\eqref{eq:burst}. In the equations averaged over the drive $y$ grows without bound, and the engine looked for the state of the full equations in the library, which contained the law of the bursts. Let $\Phi$ be the integral of the drive $q_1$ over the phase, and let it fall from its largest value as the power $r$ of the distance in phase. The size of $y$ is proportional to $1/\tau$, the duration of a burst in time follows $\tau^{1+1/r}$ and its height $\tau^{-(1+1/r)}$. An abrupt change of the drive gives $r=1$, a sine $r=2$ and a cubic zero crossing $r=4$. The law was registered on three systems with these drives, and all 198 predictions were confirmed. For the drive $\frac32(1-e)\sin^3+e\sin$ with $e=0.1$ it predicted the exponents $1.5$ and $-1.5$ between the periods 0.0125 and 0.00625. The full equations gave $1.3511$ and $-1.3157$, outside the tolerance of 0.1, and the 16 other predictions were confirmed.

The systems of two variables are numbered by their place in the list of generated systems, and Table~\ref{tab:pairs} gives their parameters.

\begin{table}[htbp]
\centering
\small
\caption{\textbf{Systems of two variables with bursts.} Parameters of Eq.~\eqref{eq:burst}, $\dot u=u(a-bu+g_1q_1y^2)$ and $\dot y=my+g_0q_0u$. The drive $q_1$ has the form given in the text and $q_0=\cos(2\pi t/\tau)$. In systems 844 to 853 the second variable of the generated equations is $\sqrt u$.}
\label{tab:pairs}
\begin{tabular}{lrrrrr}
\toprule
system & $a$ & $b$ & $m$ & $g_0$ & $g_1$\\
\midrule
50 & 0.85229 & 0.86975 & 0.76 & 0.55267 & 1.6852\\
51 & 1.1825 & 0.67517 & 0.47396 & 1.4281 & $-0.4509$\\
54 & 0.84431 & 0.92011 & 0.6463 & $-1.2235$ & 0.45624\\
55 & 0.73104 & 1.4762 & 0.72205 & $-1.8481$ & $-0.87594$\\
844 & 3.4472 & 2 & 1.0118 & 1.0712 & 1.54778\\
845 & 4.1478 & 2 & 1.3676 & $-1.3308$ & 1.27428\\
852 & 1.74244 & 2 & 0.46692 & 1.4149 & $-2.1908$\\
853 & 2.3632 & 2 & 1.0321 & $-0.53356$ & $-1.8511$\\
\bottomrule
\end{tabular}
\end{table}

\paragraph{Construction.} The library of the construction contains eleven steps: a fixed small phase ($10^{-3}$), the width of the burst at the period in question, half a phase, twice a phase, the power $r$ at a given phase, the exponents $1+1/r$ and $-(1+1/r)$, the duration and the height of the burst as functions of the period, and the slopes of these two functions between two periods. Every sequence of at most four steps that ends in an exponent was written out (Table~\ref{tab:chains}). The full equations were solved at the periods 0.02, 0.01, 0.005 and 0.0025, and each sequence was compared with the four exponents known at that point. The sequence with the smallest largest error was kept if this error was below 0.05. The exponents that it gives between other periods were then predicted, together with their change and the period of the crossover, and 7 of 7 predictions were confirmed. The crossover was predicted at the period 0.002916 and found at 0.002693.

\begin{table}[t]
\centering
\small
\caption{\textbf{The fourteen sequences of steps and their largest errors.} System 51 of Table~\ref{tab:pairs}, $e=0.1$, four pairs of periods. The original law takes the power at the fixed small phase.}
\label{tab:chains}
\begin{tabular}{lrr}
\toprule
sequence & duration & height\\
\midrule
slope between the two periods of the function from the profile of the burst & \textbf{0.0054} & 0.0310\\
power at the width of the burst & 0.0234 & \textbf{0.0263}\\
power at half the width & 0.0541 & 0.0898\\
power at twice the width & 0.0742 & 0.0437\\
power at twice the fixed phase & 0.1634 & 0.2014\\
power at the fixed phase (original law) & 0.1643 & 0.2023\\
power at half the fixed phase & 0.1645 & 0.2025\\
\bottomrule
\end{tabular}
\end{table}

\paragraph{Entry into the library.} The new law was compared with the old one on 11 earlier cases. The 176 numbers other than the two exponents agreed without a difference. The old law was set aside for the two exponents on drives of this kind. With the new law, 20 of 20 predictions were confirmed for system 51 with $e=0.05$ and 22 of 22 for system 50 with $e=0.1$ (Table~\ref{tab:pairs}) (commit \texttt{490909704}, 30 November 2026). The predicted ratio of the crossover periods for $e=0.1$ and $e=0.05$ is 3.694, and the full equations gave 3.529. At shorter periods 13 of 13 further predictions were confirmed (commit \texttt{f19ce91fc}). Fig.~\ref{fig:burst}d shows these runs.

\paragraph{What was supplied and what was composed.} On 12 December 2026 the library held 21 entries of this kind. Each is stored with the stop that calls for it and with the record of its trials. The author wrote 20 of them, as answers to stops of the engine or as extensions of earlier entries. The law of this section was composed, selected and entered by the engine. The eleven steps and the procedure that writes out their sequences after a failure were written before any prediction of the law of the bursts had failed.

\paragraph{Learning over a sequence of systems.} The gain from keeping a composed law was measured on 200 systems of the form of Eq.~\eqref{eq:burst} (23 December 2026; main text Fig.~6). They are drawn from eight pairs of equations, with parameters distributed log-uniformly between 0.4 and 2.5, both orders of the drive and one of five drives with equal probability: abrupt, sinusoidal, flattened (cubic zero crossing), linear with a cubic part, and linear with a fifth power. The linear part $e$ of the last two is uniform between 0.05 and 0.3. Eight systems had no periodic state at one of the periods used and were left out. For each system the exponent of the duration is predicted between the periods 0.016, 0.008, 0.004 and 0.002, and the prediction counts as correct if all three exponents are within 0.06 of the full equations. All predictions were written to a file before the full equations were solved.

Three versions of the engine start with the original law and the eleven steps and meet the same systems in the same order. Version A never changes its library. Version B composes a law after every failure and discards it. It solves the full equations at the periods 0.02, 0.01, 0.005 and 0.0025, keeps the sequence with the smallest largest error if this error is below 0.05, and tests it on the exponents between 0.012, 0.006 and 0.003. Version C does the same and puts the composed law in the place of the old one if both of these predictions hold and if the law reproduces all exponents that the old law had predicted correctly on the preceding systems. Table~\ref{tab:learning} gives the results. Version C acquired one law, on the first system, and it is the law of this section. Compared with A it gained 19 systems at first contact and lost two, whose errors were 0.069 and 0.068 with the new law and 0.058 with the old one (exact sign test, $p=0.0002$). In 200 random orders of the same systems the median number of correct predictions of version C is 175, with a range from 157 to 175, and in six orders it acquired no law. When all versions are limited to the 768 solutions that A needs, the median numbers of explained systems are 158, 141 and 160 for A, B and C, because the old law is correct for 82\,\% of the systems. Of the 16 systems that C leaves unexplained, ten have the drive with the fifth power, five the abrupt drive and one the flattened drive. The test covers one kind of law and one kind of failure.

\begin{table}[t]
\centering
\small
\caption{\textbf{Three versions of the engine on 192 new systems.} Predicted, systems with a correct prediction before the full equations were solved. Explained, systems with a correct law in the end. The lower part gives the systems predicted for each drive.}
\label{tab:learning}
\begin{tabular}{lrrrr}
\toprule
 & systems & A, fixed & B, composes and discards & C, composes and keeps\\
\midrule
predicted & 192 & 158 & 158 & 175\\
explained & 192 & 158 & 175 & 176\\
solutions of the full equations & & 768 & 955 & 839\\
\midrule
abrupt & 45 & 40 & 40 & 40\\
sinusoidal & 42 & 42 & 42 & 42\\
flattened & 39 & 38 & 38 & 38\\
linear and cubic & 33 & 16 & 16 & 33\\
linear and fifth power & 33 & 22 & 22 & 22\\
\bottomrule
\end{tabular}
\end{table}

\paragraph{Test on six further systems.} The stored law was applied without change to the six remaining systems of two variables for which the law of the bursts applies to a drive with a linear and a cubic part, at the parameters of Table~\ref{tab:pairs} (results in Table~\ref{tab:fresh}). The predictions were written to a file with the SHA-256 value beginning \texttt{3970c6a3d220508f} before the full equations were solved. The drives are the one above with $e=0.1$ and $e=0.2$, and $\frac{15}{8}(1-e)\sin^5+e\sin$ with $e=0.1$, a kind of drive that neither law had met. The tolerances are 0.06 for an exponent between two periods, 0.05 for its change over the whole range, 25\,\% for the period of the crossover, and 0.1 for the single exponent of the original law. For the first kind of drive 47 of 47 exponents, 10 of 10 changes and 9 of 9 crossovers held. The largest error of an exponent is 0.036. For systems 845 and 853 with $e=0.1$ the crossover lies at the periods 0.00028 and 0.00018, below the range that can be integrated, and no prediction was made. For the second kind of drive 24 of 30 exponents, 2 of 6 changes and 6 of 6 crossovers held. The exponents that failed belong to mean periods above 0.0065. Over all systems the error of an exponent decreases as the power 0.86 of the period.

\begin{table}[t]
\centering
\small
\caption{\textbf{The composed law on six further systems.} Exponents, number of correct exponents of the duration between neighboring periods. Crossover, period at which one power gives way to the other. Original law, exponent of the full equations between 0.0125 and 0.00625, for which the original law gives 1.5. An asterisk marks agreement within 0.1.}
\label{tab:fresh}
\begin{tabular}{llrrrrr}
\toprule
 & & & \multicolumn{2}{c}{crossover} & & original law\\
drive & system & exponents & predicted & full equations & change & (1.5)\\
\midrule
cubic, $e=0.1$ & 54 & 5 of 5 & 0.00223 & 0.00199 & held & 1.294\\
 & 55 & 5 of 5 & 0.00218 & 0.00197 & held & 1.320\\
 & 844 & 3 of 3 & -- & -- & held & 1.211\\
 & 845 & -- & -- & -- & -- & 1.206\\
 & 852 & 6 of 6 & 0.00354 & 0.00327 & held & 1.357\\
 & 853 & -- & -- & -- & -- & 1.211\\
\midrule
cubic, $e=0.2$ & 54 & 5 of 5 & 0.00880 & 0.00713 & held & 1.390\\
 & 55 & 5 of 5 & 0.00784 & 0.00613 & held & 1.397\\
 & 844 & 5 of 5 & 0.00237 & 0.00222 & held & 1.284\\
 & 845 & 4 of 4 & 0.00138 & 0.00130 & held & 1.253\\
 & 852 & 5 of 5 & 0.01137 & 0.01057 & held & 1.431$^*$\\
 & 853 & 4 of 4 & 0.00091 & 0.00088 & held & 1.240\\
\midrule
fifth power, $e=0.1$ & 54 & 4 of 5 & 0.01167 & 0.00962 & failed & 1.347\\
 & 55 & 4 of 5 & 0.01038 & 0.00846 & failed & 1.353\\
 & 844 & 4 of 6 & 0.00337 & 0.00306 & failed & 1.028\\
 & 845 & 3 of 5 & 0.00217 & 0.00199 & failed & 0.947\\
 & 852 & 4 of 4 & 0.01520 & 0.01335 & held & 1.415$^*$\\
 & 853 & 5 of 5 & 0.00165 & 0.00160 & held & 0.897\\
\bottomrule
\end{tabular}
\end{table}

\paragraph{A prediction refuted by the integration.} System 844, with other parameters than in Table~\ref{tab:pairs}, obeys $\dot x_0=m_0x_0+q_1g_1x_1^2$ and $\dot x_1=m_1x_1-x_1^3+q_0g_0x_0^2x_1$ with $m_0=2.431$, $m_1=1.095$, $g_0=1.2224$ and $g_1=1.9517$. In the four quarters of a period $(q_0,q_1)$ is $(1,1)$, $(-1,1)$, $(-1,-1)$ and $(1,-1)$. At the period 0.05 the engine predicted which preparations near the unstable periodic state $(-0.02671,\pm1.04642)$ escape. The two predicted escapes were recorded as wrong, because the integration in $x_1$ remained bounded without settling (1 December 2026). The library then received a calculation, written by the author, that follows the sign of a variable and the logarithm of its square when the rate of the variable vanishes with it. With this calculation all eight predictions for system 844 and all eight for system 852 held, of which eight are escapes (commit \texttt{3a6dbb7b5}). For Fig.~\ref{fig:judge} the motion was integrated again from the periodic state displaced by $(-2.04\times10^{-4},5.2\times10^{-3})$. In $x_1$ (order 8, relative tolerance $10^{-10}$, absolute tolerance $10^{-12}$ or $10^{-15}$) the motion remains bounded up to the time 8, and $x_1$ changes its sign at least 69 times. In $\ln x_1^2$ (implicit method of order 5, tolerances $10^{-5}$, $10^{-6}$, $10^{-7}$ and $10^{-9}$) $x_0$ passes $10^8$ at the time 5.36154 in all four cases. The motion displaced to the opposite side remains bounded in both variables, and the two integrations agree. On the same day 12 predictions for system 852 had been recorded as wrong for another reason. The search for the threshold in the full equations had stopped at its first point, and the predicted thresholds agreed with an exact expression to 0.1\,\%. After correction of the search 74 of 76 predictions were confirmed, and the two others were the escapes of system 844 (commits \texttt{c91ef19d} and \texttt{af697a80}).

\clearpage
\section{Further investigations}
\label{sec:moved}

This section describes investigations that the article mentions in a few sentences.

\subsection*{Two equations without a question}
An investigation usually begins with a person who decides what is to be found out. Here the engine received two equations and no question. The equations
\begin{equation}
\dot u=a_1u-u^3+c(t)\,v+\tfrac12qv^2+h(t),\qquad \dot v=-a_2v+c(t)\,u+quv-wu^2
\label{eq:modes}
\end{equation}
describe the amplitudes $u$ and $v$ of two interacting modes. The coupling $c$ connects the modes, and $h$ biases the first of them. The system has two stable states and an unstable state between them. Both $c$ and $h$ vary periodically with the period $\tau$, one of them a quarter of a period after the other, so that either $c$ precedes $h$ or $h$ precedes $c$. Averaging gives the same equations for the two orders and concludes that the order has no influence. The engine was told which quantities can be modulated, which pulse can displace the system, and that the observable is the final state. It found that the order of the two inputs alone can decide in which of the two stable states the system ends.

\begin{figure}[tp]
\centering
\includegraphics[width=0.84\textwidth]{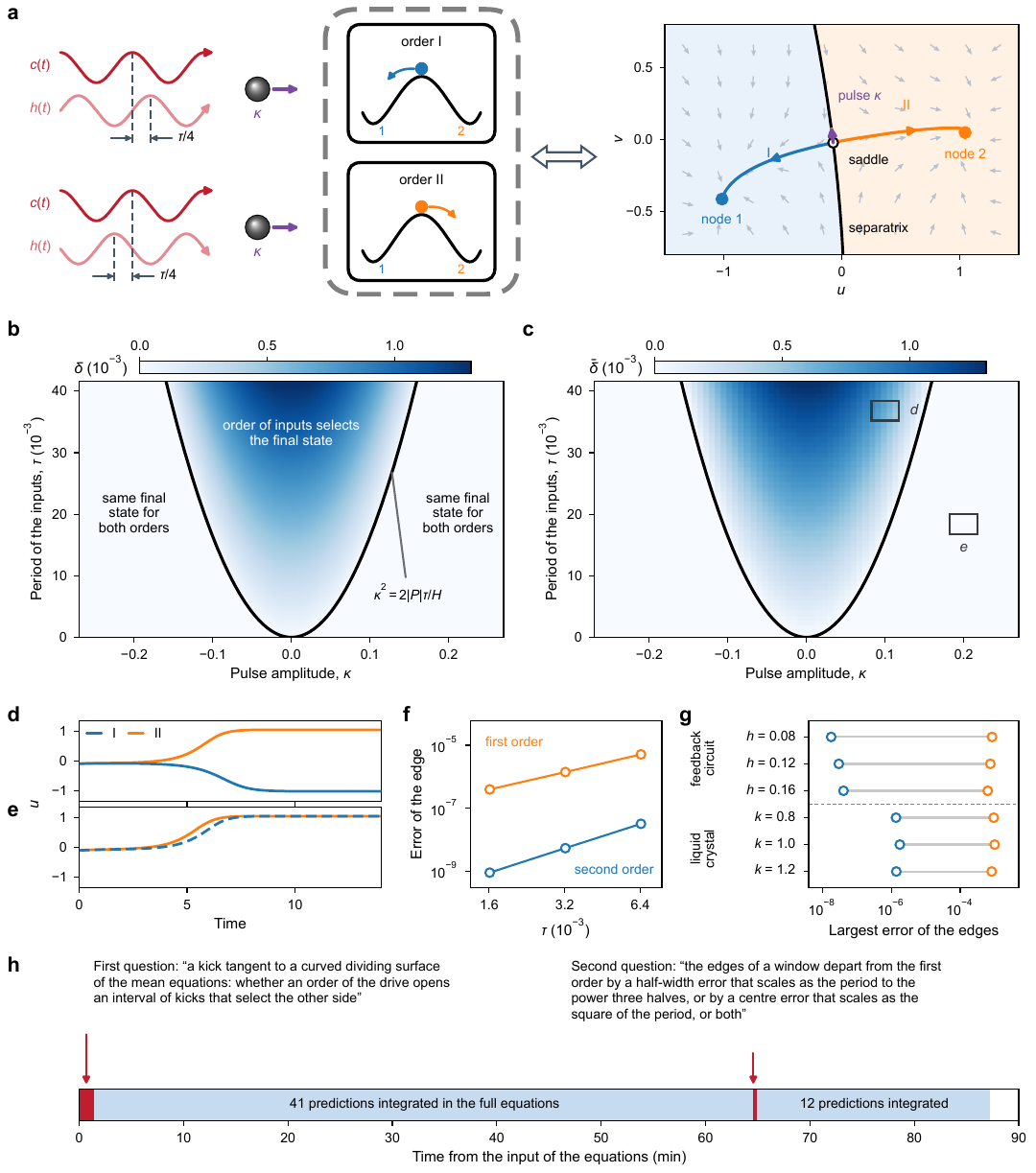}
\caption{\textbf{Two questions and two laws derived from a pair of equations.}
\textbf{a}, Inputs $c(t)$ and $h(t)$ of the coupled modes, Eq.~\eqref{eq:modes}, in the two orders I and II, and a pulse $\kappa$ applied at the unstable state (saddle). For the same pulse the two orders lead to different stable states (nodes). Right, averaged motion in the plane of $u$ and $v$, with the dividing curve (separatrix, black) and one trajectory for each order.
\textbf{b}, Derived distance $\delta=|P|\tau-H\kappa^2/2$ by which the order of the inputs carries the system across the dividing curve. Black line, Eq.~\eqref{eq:window}.
\textbf{c}, The same quantity obtained from the full equations at 3,796 combinations of period and pulse.
\textbf{d},\textbf{e}, Response of $u$ for the two orders at the points marked in \textbf{c}.
\textbf{f}, Error of the edges of the interval for the first law and for the second law, which the engine derived from the discrepancy of the first.
\textbf{g}, Largest error of the edges for a feedback circuit at three values of its bias $h$ and for a model of a nematic liquid crystal at three values of its stiffness $k$. Orange, first law; blue, second law.
\textbf{h}, Course of the investigation with the two questions as recorded by the engine, which denotes the pulse as a kick. Red, derivation; blue, integration of the full equations.}
\label{fig:inquiry}
\end{figure}

Its first result was the averaged motion, in which a curve in the plane of $u$ and $v$ divides the initial conditions that lead to one stable state from those that lead to the other (Fig.~\ref{fig:inquiry}a). This result assumes that the period is negligible, and the engine solved for the situation in which a finite period decides the outcome. At a finite period the system oscillates about its averaged motion and is displaced to one or the other side of it by a distance $|P|\tau$, according to the order of the inputs. So small a displacement matters only for a system that is already close to the dividing curve. A pulse along the tangent of the curve brings it there, because such a pulse leaves the curve only through its curvature $H$, by the distance $H\kappa^2/2$. The order of the inputs therefore selects the final state when
\begin{equation}
|\kappa|<\left(\frac{2|P|\tau}{H}\right)^{1/2}.
\label{eq:window}
\end{equation}
The engine, which calls the pulse a kick, had written the question as ``whether an order of the drive opens an interval of kicks that select the other side''. The full equations confirmed the interval, its edges and the side selected by each order (Fig.~\ref{fig:inquiry}b--e).

The confirmed law then supplied the second question. The center of the interval lay slightly away from its predicted position, by a distance that decreased fourfold when the period was halved. A discrepancy proportional to $\tau^2$ identifies the next order of the average as the omitted term. The engine derived this term and predicted the interval at two shorter periods, where the error of its edges was 80 to 260 times smaller than that of the first law (Fig.~\ref{fig:inquiry}f). This question could not have been posed at the beginning, because the discrepancy that defines it came into existence only with the first law. The whole investigation took 87 minutes, and all 53 predictions were confirmed (Fig.~\ref{fig:inquiry}h). On a feedback circuit and on a model of a nematic liquid crystal the engine arrived in the same way at a second law of comparable accuracy (Fig.~\ref{fig:inquiry}g, Section S13).

\subsection*{Nine balances of one circuit}
Equations are simplified by deciding which forces are large and by neglecting the others. The large ones have to balance one another, and such a decision is called a dominant balance. A derivation made by hand follows one line of argument and usually chooses the most plausible balance. Every intermediate result has to have a meaning, and a calculation that diverges, contradicts its test or describes a state that cannot be observed is abandoned. The engine develops every balance that the equations permit. In the circuit
\begin{equation}
\dot x_0=m_0x_0-x_0^3+q_2x_2^2x_0,\qquad
\dot x_1=m_1x_1-x_1^3+q_0x_0x_1,\qquad
\dot x_2=m_2x_2-x_2^3+q_1x_1
\label{eq:nine}
\end{equation}
three variables act on one another through the couplings $q_i$, which are switched between $+1$ and $-1$ in a cycle of period $\epsilon$. Without the couplings each variable settles at one of two values, $x_i=\pm\sqrt{m_i}$.

\begin{figure}[tp]
\centering
\includegraphics[width=\textwidth]{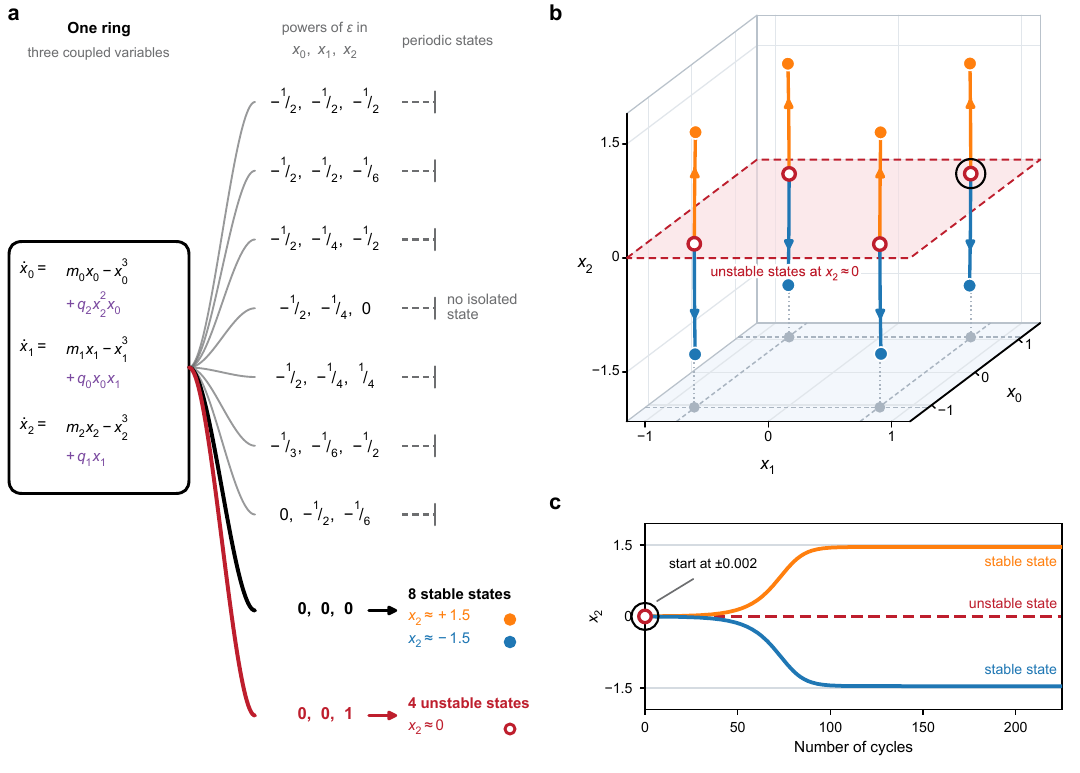}
\caption{\textbf{Alternative balances reveal coexisting states.}
\textbf{a}, The nine balances permitted by Eq.~\eqref{eq:nine}, each with the powers $\alpha_i$ in $x_i\propto\epsilon^{\alpha_i}$. Seven end without an isolated periodic state (gray), one gives eight stable states (blue) and one gives four unstable states (red). Right, the two successful balances with their retained terms.
\textbf{b}, The twelve states in the full equations at $\epsilon=0.04$. Lines, motions that start at a distance of 0.002 in $x_2$ from the unstable states (red circles) and end in the stable states (filled circles). Gray, projections on the plane below. The dashed frame marks the plane $x_2\approx0$, in which the unstable states lie.
\textbf{c}, Two of these motions, which start on the two sides of the unstable state encircled in \textbf{b}.}
\label{fig:nine}
\end{figure}

A balance determines how the size of every variable depends on the period, $x_i\propto\epsilon^{\alpha_i}$. A variable with $\alpha_i=0$ keeps its size when the drive becomes faster, and a variable with a positive power becomes smaller. The equations permit nine balances with nine different sets of powers, and the engine develops all of them (Fig.~\ref{fig:nine}a). Seven end without an isolated periodic state. In one of the other two, all variables keep their size. It gives eight stable states, one for every combination of the two values of the three variables. In the last one, $x_2$ is small in proportion to $\epsilon$. It gives four states, and all four are unstable. The full equations confirmed the twelve.

Each of the two successful balances misses what the other one finds. The first gives the states in which the circuit can remain and leaves open which of the eight it will choose. The second gives states that an experiment would never record, because every disturbance grows away from them. They exist because the input from $x_1$ to $x_2$ averages to zero only up to a remainder proportional to $\epsilon$, and this remainder holds $x_2$ close to zero without making the position stable. Taken together the two results describe the circuit completely. Every unstable state lies between two stable ones, and a displacement of $x_2$ by 0.002 to one side or the other decides between them (Fig.~\ref{fig:nine}b,c). The boundary that determines the outcome comes from the balance that a single line of argument would have dropped.

\subsection*{The derived scale makes the oscillations easy to follow}
The engine derives an oscillation in the limit of a fast drive. To find out what becomes of it when the drive is slower, the oscillation has to be followed step by step as the period increases. In the original variables this is difficult. The amplitudes change by hundreds or thousands of units on the way, and a calculation that advances in steps of limited length is exhausted before it arrives. The powers derived above remove this difficulty. The engine measures every variable in its own derived unit and follows $y_i=x_i/\epsilon^{\alpha_i}$ in place of $x_i$. The unit contains the growth of the amplitude, and the oscillation expressed in the variables $y_i$ hardly changes (main text Fig.~5b--d). In the limit $\epsilon\to0$ the original variables are infinite, whereas the variables $y_i$ are finite and follow from a finite set of algebraic equations. The calculation starts from this limit.

\begin{figure}[tp]
\centering
\includegraphics[width=\textwidth]{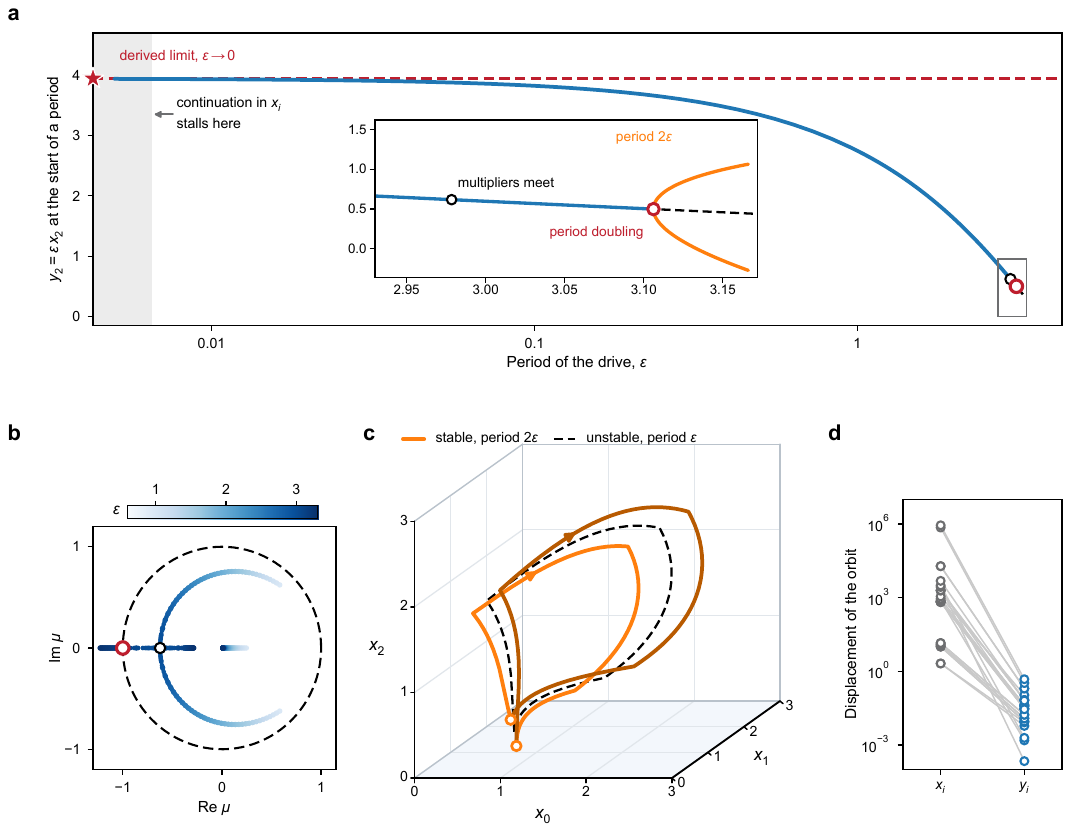}
\caption{\textbf{From the derived limit to a period doubling.}
\textbf{a}, Periodic orbit of a ring of three variables whose amplitudes grow as $1/\epsilon$, followed from the limit $\epsilon\to0$ derived by the engine (star). Gray, periods that continuation by arc length in the original variables $x_i$ did not reach. Inset, transition to an orbit of twice the period.
\textbf{b}, Multipliers $\mu$ of the orbit as the period increases (color). Black circle, meeting of two complex multipliers; red circle, period doubling. Dashed line, unit circle.
\textbf{c}, Stable orbit of period $2\epsilon$ at $\epsilon=3.166$ and the unstable orbit of period $\epsilon$. The two cycles of the stable orbit are shown in different shades. Circles, states at the start of each cycle.
\textbf{d}, Displacement of 26 orbits between $\epsilon=0.04$ and 0.005 in the original variables $x_i$ and in the derived variables $y_i$.}
\label{fig:branch}
\end{figure}

For 26 oscillations of this kind the median displacement between $\epsilon=0.04$ and 0.005 falls from 732 in the original variables to 0.03 in the derived ones (Fig.~\ref{fig:branch}d). Continuation in steps of equal arc length lost 18 of these branches in the original variables and followed all 26 to the end in the derived variables.

The calculation shows where an oscillation changes its character. In the ring $\dot x_0=-c_0x_0-q\,x_2^2$, $\dot x_1=(a_1+q\,x_0)x_1$, $\dot x_2=-c_2x_2+r\,x_1$ all amplitudes grow as $1/\epsilon$, and the engine followed the orbit from the derived limit to periods almost three orders of magnitude longer (Fig.~\ref{fig:branch}a). The stability of an orbit is measured by its multipliers, the factors by which small disturbances are multiplied in every cycle. On this branch two complex multipliers approach the negative real axis, meet there at $\epsilon=2.98$ and separate, and one of them passes through $-1$ at $\epsilon=3.106$ (Fig.~\ref{fig:branch}b). A disturbance then changes its sign in every cycle without decaying, and the motion repeats itself only after two cycles (Fig.~\ref{fig:branch}c). The expansion about this transition predicts a separation of 0.1757 between alternate values of $x_2$, and the full equations give 0.1756. The 26 branches contain 16 distinct transitions of this kind, and a meeting of two multipliers on the negative real axis precedes every one of them.

\subsection*{Unstable orbits set the thresholds between outcomes}
\begin{figure}[tp]
\centering
\includegraphics[width=\textwidth]{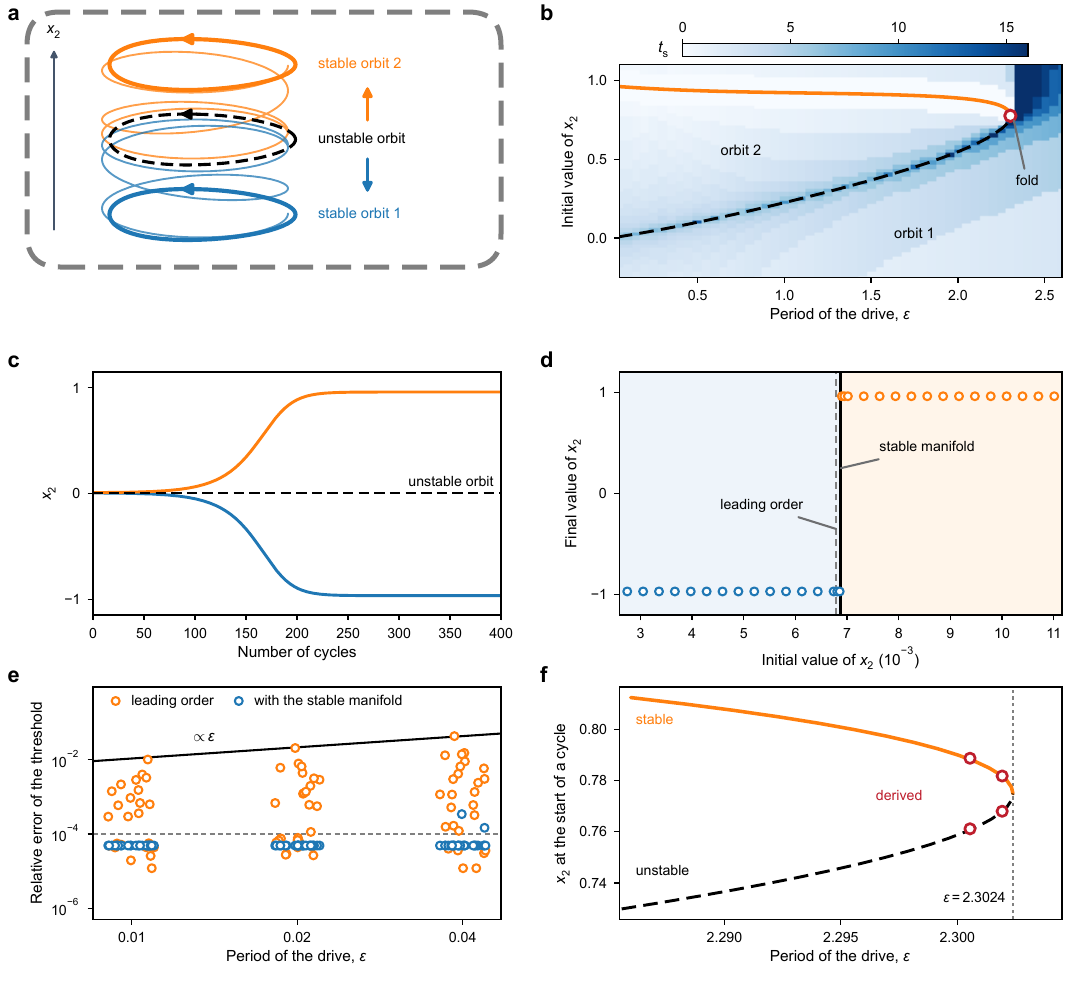}
\caption{\textbf{Unstable orbits as thresholds between outcomes.}
\textbf{a}, Two stable periodic orbits and the unstable orbit between them. Trajectories that start on its two sides approach different stable orbits.
\textbf{b}, Time $t_{\rm s}$ needed to reach one of the two stable orbits in the full equations, against the period of the drive and the initial value of $x_2$. Dashed line, unstable orbit; orange line, stable orbit~2. The two meet at the fold (red circle).
\textbf{c}, Trajectories that start on the two sides of the unstable orbit at $\epsilon=0.04$, sampled once per period.
\textbf{d}, Final against initial value of $x_2$ at the same period. Dashed line, threshold given by the derived scaling law; solid line, threshold that includes the inclination of the dividing surface (stable manifold).
\textbf{e}, Error of the predicted thresholds of 26 orbits at three periods, relative to the size of the variable. Dashed line, resolution of the measured thresholds.
\textbf{f}, Orbits near the fold at $\epsilon=2.3024$. Red circles, positions derived by the engine from the condition at the fold.}
\label{fig:thresholds}
\end{figure}

Most of the oscillations found in this way are unstable. Neither an experiment nor a simulation settles on them, because small disturbances grow. They determine the outcome of both, because an unstable orbit separates the initial conditions that lead to different final states, as the top of a potential barrier separates two wells. If disturbances grow along a single direction, trajectories that start on the two sides of an unstable orbit depart toward different outcomes, and the position of the orbit is the threshold between them (Fig.~\ref{fig:thresholds}a). The engine calculated this threshold for the 31 derived states of this type on 24 circuits. For 26 of them, motions that started on the two sides ended differently at every period examined. The threshold agreed with the derived scaling law within 4.3\% at $\epsilon=0.04$ and 1.1\% at $\epsilon=0.01$, and within 0.04\% when the inclination of the dividing surface was included (Fig.~\ref{fig:thresholds}c--e). For the other five the motion grew without bound on both sides.

Such a threshold exists only as long as the unstable orbit does not meet another orbit. The engine turned this condition into a question at every point of the branches of 200 new circuits at which it failed (Table~\ref{tab:questions}). On the circuit of Fig.~\ref{fig:thresholds}b the question reads: ``At eps = 2.30239 the branch turns back. Does a second periodic state meet it there, so that two states exist on the side below?'' The engine derived the positions of both orbits before either had been calculated, and the full equations confirmed them (Fig.~\ref{fig:thresholds}f). Below this period the initial state decides between two outcomes. Beyond it only one outcome remains, and the final state no longer depends on the initial state. New orbits were predicted at 13 such events, and 11 of these predictions were confirmed.

One refuted prediction exposed a symmetry. The engine had predicted that a second branch of orbits would cross the first, whereas the full equations showed two new orbits on one side only, which is the signature of a pair related by a symmetry. On 31 of the 200 circuits the drive changes sign after half a period, and the equations remain unchanged if some of the variables are reversed at the same time. The derivation had not used this symmetry, and its error revealed it.

\begin{table}[tp]
\centering
\small
\caption{\textbf{Questions recorded by the engine at points where the number or the stability of periodic states changes.} In the records eps denotes the period $\epsilon$ of the drive. Each prediction was recorded together with its question.}
\label{tab:questions}
\begin{tabular}{p{6.6cm}p{4.0cm}p{4.6cm}}
\toprule
Question & Prediction & Full equations\\
\midrule
``At eps = 2.30239 the branch turns back. Does a second periodic state meet it there, so that two states exist on the side below?'' & one stable and one unstable orbit at stated positions & both orbits at the predicted positions (Fig.~\ref{fig:thresholds}f)\\[3pt]
``At eps = 1.06049 a real multiplier passes through -1. Does a periodic orbit of two cycles branch off on the side above?'' & an orbit of period $2\epsilon$ & confirmed\\[3pt]
``At eps = 0.04 the state with powers (0, 1, 1, 0) repels its neighbors along one direction. Do states on its two sides end differently, and does the outcome change where x2 = 0.00687746?'' & different outcomes, with the threshold at the stated value & confirmed (Fig.~\ref{fig:thresholds}c,d)\\[3pt]
``At eps = 3.6658 a real multiplier of the state passes through +1 while the branch goes on. Does a second branch of states cross it there?'' & a second branch on both sides & two orbits on one side, related by a symmetry of the drive\\
\bottomrule
\end{tabular}
\end{table}

Where the frequency of a drive is raised to stabilize a state, as in power converters, radio-frequency ion traps and driven optical cavities, an unstable orbit of this kind forms a boundary that a start-up transient can cross into runaway motion. The derived powers state how far away this boundary lies at every driving frequency.

\subsection*{A scale from an incomplete expansion}
\begin{figure}[tp]
\centering
\includegraphics[width=0.97\textwidth]{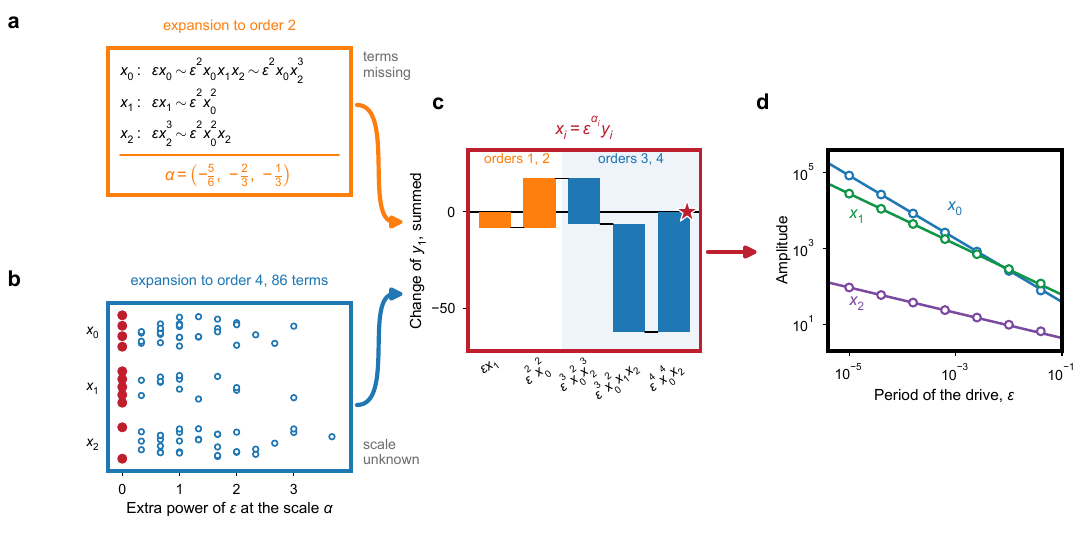}
\caption{\textbf{A scale from an incomplete expansion selects the terms of a complete one.} Circuit~11.
\textbf{a}, Balances in the expansion to second order and the powers that follow from them. \textbf{b}, Terms of the expansion to fourth order for the three variables, arranged by the power of $\epsilon$ that they carry in addition to the lowest one. Red, the eleven terms selected by the powers of \textbf{a}. \textbf{c}, Contributions of the five selected terms for $x_1$, added one after another. The terms of the short expansion (orange) balance only together with those of the long one (blue). \textbf{d}, Amplitudes of the periodic state. Lines, derived; circles, full equations.}
\label{fig:eleven}
\end{figure}

In the ring of three variables with the number 11 in the list of generated circuits,
\[
\dot x_0=-c_0x_0-q_2x_2x_0,\qquad
\dot x_1=m_1x_1+q_0x_0^2,\qquad
\dot x_2=m_2x_2-x_2^3-q_1x_1x_2 ,
\]
in which all three variables grow as the drive becomes faster. Its law arose from two algebraic derivations, each of which is insufficient. An expansion of the motion over one period to second order gave three balances and, from them, the powers of the period, $-\tfrac56$, $-\tfrac23$ and $-\tfrac13$, with which the variables grow (Fig.~\ref{fig:eleven}a). At these powers terms of third and fourth order are as large as the terms that the expansion contains, and without them the forces do not balance. An expansion to fourth order contains the missing terms among a total of 86, and it gives no indication of which of them matter (Fig.~\ref{fig:eleven}b). The engine applied the powers from the short expansion to the long one. Eleven of the 86 terms share the lowest power, and these eleven determine the periodic state (Fig.~\ref{fig:eleven}c). The full equations confirmed it over more than three orders of magnitude in the period (Fig.~\ref{fig:eleven}d). The engine took the scale from a calculation that it knew to be incomplete and used it in another that could not be evaluated without it.

\begin{figure}[tp]
\centering
\includegraphics[width=\textwidth]{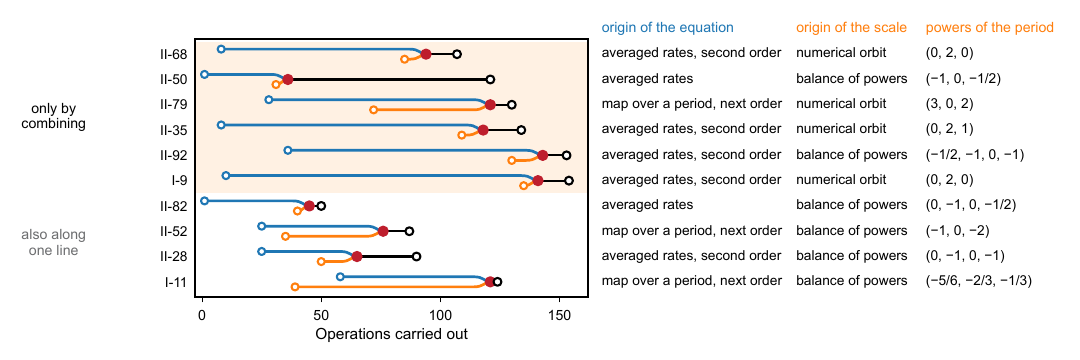}
\caption{\textbf{Laws obtained by the combination of two derivations.} The ten circuits whose law was first reached by combining two derivations, in two series of circuits (I and II). Circles, operations at which the equation (blue) and the scale (orange) were obtained, combined (red) and confirmed (black). Shaded, circuits on which no single line of the recorded operations leads to the law. Right, origin of the equation, origin of the scale, and powers of the period for each variable.}
\label{fig:ten}
\end{figure}

Figure~\ref{fig:ten} lists all circuits whose law was first reached by combining two derivations.

\subsection*{Unbounded models connect bounded ones}
The engine also constructs new systems from known ones, by removing a term or by extending the range of a parameter. Such a change can produce a model in which the variables grow without limit. A model of this kind has no physical meaning, and it would ordinarily be rejected. The driven Kerr oscillator, whose frequency depends on its amplitude, shows what is lost by the rejection. Its state is a point in the plane of two variables, and one term in each of the two equations rotates this point. If one of the terms is removed, one variable feeds the other without a return, and the motion grows without bound. If both are removed, the motion is bounded again. For the two changes $A$ and $B$ of the model $M$,
\[
A(M)\ \text{unbounded},\qquad B(M)\ \text{unbounded},\qquad B(A(M))\ \text{bounded}.
\]
A derivation that requires a bounded motion after every step rejects the first change and never reaches the second. The engine does not impose this requirement. In 134 models of published and engineered systems it found 42 such unstable bridges, distributed over 22 models, and a derivation that insists on a bounded motion at every step reaches none of them by these changes (Section S14).

\subsection*{Neurons with identical impedance respond differently to a pulse}
\begin{figure}[tp]
\centering
\includegraphics[width=0.82\textwidth]{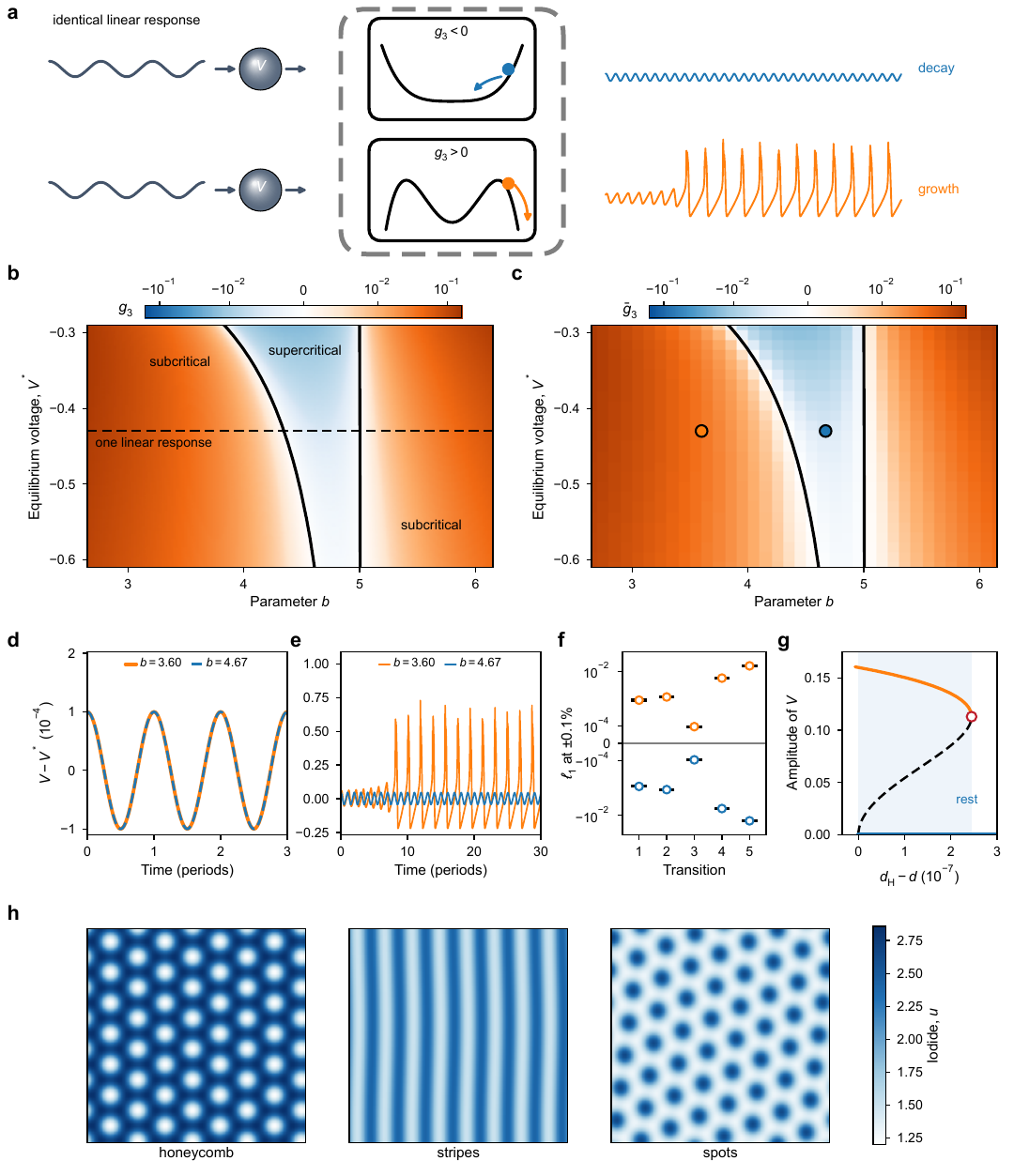}
\caption{\textbf{Different nonlinear responses at identical linear response.}
\textbf{a}, Two neurons with the same linear response and opposite signs of the coefficient $g_3$. A pulse of moderate strength decays in one of them and grows into sustained firing in the other.
\textbf{b}, Derived coefficient $g_3$ at the onset of oscillations in the Hindmarsh--Rose model as a function of $b$ and the resting voltage $V^*$. Black lines, points at which a gradual (supercritical) onset changes into an abrupt (subcritical) one. All points on the dashed line have the same linear response and are related by Eq.~\eqref{eq:neuron}.
\textbf{c}, The same coefficient obtained from the full equations. Circles, parameters used in \textbf{d} and \textbf{e}.
\textbf{d},\textbf{e}, Voltage after a weak and a moderate pulse, with amplitudes $10^{-4}$ and $4.5\times10^{-2}$.
\textbf{f}, Coefficient $\ell_1$ that controls the onset after a change of $b$ by $-0.1\%$ and $+0.1\%$ along Eq.~\eqref{eq:neuron}, at the five transitions found for the pairs $(\sigma,b)$, $(\sigma,d)$, $(a,d)$, $(a,I)$ and $(a,\sigma)$. Bars, derived; circles, full equations.
\textbf{g}, Coexistence of rest and a stable oscillation (orange) near the onset at $d_{\rm H}$. Dashed line, unstable oscillation; red circle, fold.
\textbf{h}, Patterns in a model of the light-sensitive chlorine dioxide--iodine--malonic acid reaction \citep{Dolnik2001} at the same wavelength and the same linear growth rate.}
\label{fig:response}
\end{figure}

A neuron at rest is characterized by its impedance, the response of the membrane voltage to a weak current at every frequency. When a stronger current is applied, the neuron begins to fire. The oscillations can grow gradually from zero, or they can appear abruptly at full size and coexist with the resting state. The impedance does not determine which of the two occurs. In the Hindmarsh--Rose model \citep{Mauroy2016}
\[
\dot V=n-aV^3+bV^2-h+I,\qquad \dot n=c-dV^2-n,\qquad \dot h=r\,[\sigma(V-V_0)-h],
\]
the membrane voltage $V$ is coupled to a fast variable $n$ and a slow variable $h$ under an injected current $I$. The engine required that the resting voltage $V^*$ and every coefficient of the linearized equations remain unchanged. The voltage equation can then change only by a term that vanishes at $V^*$ together with its first derivative, and this requirement fixes a coordinated change of three parameters,
\begin{equation}
b\to b+s,\qquad a\to a+\frac{2s}{3V^*},\qquad I\to I-\frac{s\,(V^*)^2}{3},
\label{eq:neuron}
\end{equation}
which adds $-(s/3V^*)(V-V^*)^2(2V+V^*)$ to $\dot V$. The factor $(V-V^*)^2$ hides the change from every measurement near rest. The resting voltage, the frequency and the damping of small oscillations and the impedance of the membrane do not depend on $s$, whereas the coefficient that controls the onset of large oscillations changes its sign (Fig.~\ref{fig:response}b,c). After a pulse of moderate strength one neuron returns to rest and the other keeps firing (Fig.~\ref{fig:response}a,d,e).

The same transformation unites five transitions. In five different planes of parameters the engine had located points at which one type of onset changes into the other. Equation~\eqref{eq:neuron} reverses the onset at all five, and together with a variation of the resting voltage it joins them into a single family (Fig.~\ref{fig:response}f, Section S9). Near one of these points rest and sustained oscillation coexist within an interval of the parameter $d$ of only $2.5\times10^{-7}$ (Fig.~\ref{fig:response}g), which a variation of $d$ in ordinary steps would pass over and which the derivation locates exactly.

In extended systems the same freedom determines the strength of a pattern and even its geometry. For a published model of two interacting populations \citep{Kundu2021} the engine constructed a second model with the same growth rate at every wavelength. The original model develops its pattern gradually. In the constructed one, at the same distance above the threshold, the pattern is 34 times stronger, and it persists below the threshold, where every small disturbance decays (Fig.~S5). In the light-sensitive reaction of chlorine dioxide, iodine and malonic acid \citep{Dolnik2001} the illumination can be changed together with the feed so that the wavelength and the linear growth rate are preserved, and honeycombs, stripes and spots then follow one another (Fig.~\ref{fig:response}h).

\subsection*{Further laws at fixed linear response}
In the equations of a single electron in a Penning trap the same reasoning led to an eighth-root law. Under a modulated field the electron begins to oscillate along the axis of the trap above a threshold, and the cubic coefficient that limits this oscillation contains two factors that can vanish, the quartic term of the trapping potential and the detuning from resonance. Each cancellation alone leads to a fourth-root law, whose coefficient contains the other factor, and where both factors vanish the seventh-order term vanishes as well. The electron then retains 56\% of its motion when the growth rate is reduced a hundredfold (Section S8, Fig.~S1).

\subsection*{A uniform pulse and a mean response hide an instability}
\begin{figure}[tp]
\centering
\includegraphics[width=\textwidth]{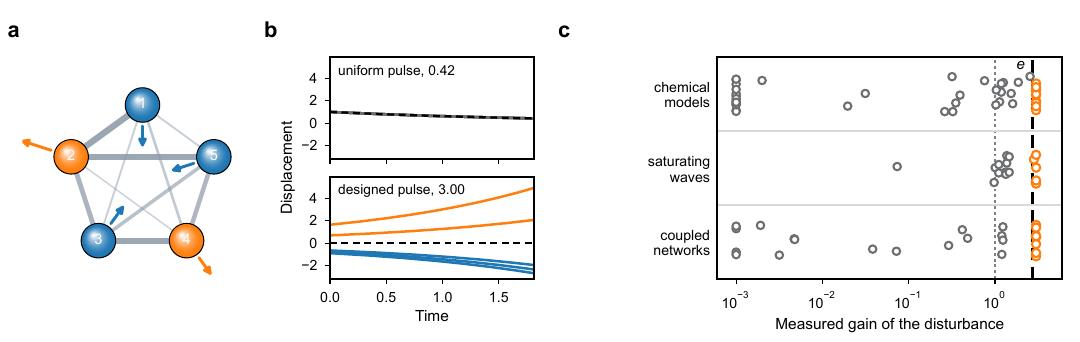}
\caption{\textbf{An instability hidden by the stimulus and by the average.}
\textbf{a}, Growing disturbance of a network of five elements. The displacements (arrows) add up to zero.
\textbf{b}, Displacements of the elements after a uniform pulse and after the pulse derived by the engine. Dashed lines, mean.
\textbf{c}, Growth of disturbances in 36 new systems. Orange, experiments designed by the engine; gray, original experiments and controls. Dashed line, growth by a factor $e$.}
\label{fig:network}
\end{figure}

The stimulus and the instrument can hide an instability as effectively as the size of the sample. In a network of five coupled elements a uniform pulse decayed, and the mean response indicated a stable state. The engine found a disturbance that grows and whose displacements add up to zero (Fig.~\ref{fig:network}a). A uniform pulse does not start it, and it leaves the mean unchanged. The derived experiment displaces every element by its own calculated amount and measures each of them separately. The displacements then tripled, while their mean remained a billion times smaller than the initial disturbance (Fig.~\ref{fig:network}b). A change of the stimulus alone, or of the instrument alone, leaves this instability undetected.

For 36 new chemical models, nonlinear waves and networks the engine proposed a new experiment in 23 cases. All 23 revealed the predicted growth. None of the 37 experiments in which one of the proposed changes was omitted or reduced did so (Fig.~\ref{fig:network}c, Section S12).

\subsection*{A simulation refutes a correct prediction}
A test can also refute a prediction that is correct. In one driven system the engine predicted that a small displacement from an unstable periodic state makes the variable $x_0$ grow without limit, while the opposite displacement leaves the motion bounded. In the numerical solution of the full equations both motions stayed bounded, and the prediction was recorded as refuted.

The equation of the second variable,
\[
\dot x_1=x_1\left(m_1-x_1^2+q_0g_0x_0^2\right),
\]
contradicts this solution. The rate of $x_1$ is proportional to $x_1$, so that its sign can never change. In the numerical solution it changed about 70 times. The variable $x_1$ consists of bursts, and between two of them it falls to $10^{-646}$, far below the smallest number that the computer represents. Rounding errors near $10^{-16}$ took its place. They started the next burst too early, and this burst ended a growth that the equations allow to continue.

\begin{figure}[tp]
\centering
\includegraphics[width=\textwidth]{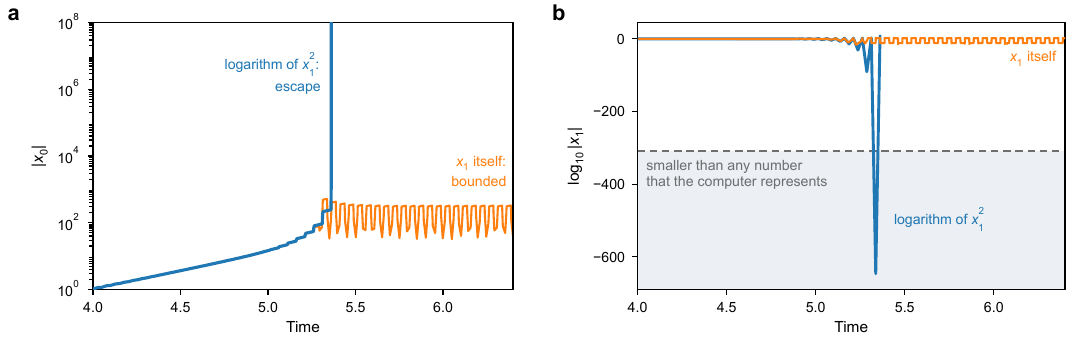}
\caption{\textbf{A correct prediction contradicted by an inaccurate simulation.}
The same equations and the same initial state, followed in the variable $x_1$ (orange) and in the logarithm of $x_1^2$ (blue).
\textbf{a}, The variable $x_0$, predicted to grow without limit.
\textbf{b}, The size of $x_1$. Its equation conserves the sign of $x_1$, and the exact value between two bursts lies below the range of the computer (gray). In the simulation rounding errors replace this value.}
\label{fig:judge}
\end{figure}

The prediction was right and the simulation was wrong. When the logarithm of $x_1^2$ is followed instead of $x_1$, the variable keeps its sign and its size, and $x_0$ passes $10^8$ at the time 5.3615, at each of four accuracies of the integration (Fig.~\ref{fig:judge}). The library now contains this change of variable as the answer to a refutation of this kind.

\subsection*{Slowly relaxing switches respond to the order of their inputs}
Cells and tissues can act as switches as well, and many of their inputs are periodic, among them the daily rhythm and the oscillating signals in a growing embryo. Two such inputs can have the same strength and the same average and differ only in their order. The derivation shows how much of this difference accumulates over a cycle. The accumulated part depends on the ratio of two times, the period of the inputs and the time in which the system leaves the boundary between its two states. In models of the switches that divide a growing embryo into segments \citep{Goldbeter2007,Sonnen2018} the relaxation takes seconds during a cycle of 90 minutes, and 0.3 to 2\% of the accumulated part remains. The two orders still have different thresholds there, because the threshold also follows the momentary values of the rates (Eq.~\eqref{eq:linear_response}). In a model of the renewal of the intestinal lining \citep{Smallbone2014} the relaxation takes hours, and a daily cycle, such as the circadian rhythm of regeneration \citep{Stokes2017}, retains about 70\% (Fig.~S3c). This model is a switch of the composition of the tissue. In one stable state the crypt has no stem cells, and in the other it is overgrown with about 100 of them. The composition fitted to normal tissue, with 1.2 stem cells, is the unstable state between the two. Three pairs of rates were varied sinusoidally by 7 to 30\% with a period of one day, one rate a quarter of a day before or after the other. The thresholds for the two orders differ by 0.006 to 0.22 stem cells. Starting from the fitted composition, the crypt lost its stem cells under one order and was overgrown under the other, for each pair and at both strengths examined. In a model of epileptic seizures, averaging to higher order likewise shows how pulsed feedback displaces the boundary between normal and seizure-like activity \citep{Zhao2026}.

\subsection*{A fifth power in the drive}
A fifth power in place of the cubic part gives a kind of drive on which neither law had been tested. Here 32 of 42 predictions were correct, and the errors shrink almost in proportion to the period, as they do when a term has been omitted.

\subsection*{Methods of these investigations}
\paragraph{Maps of the driven systems.} The coupled modes, Eq.~\eqref{eq:modes}, were integrated by a fourth-order Runge--Kutta method for 52 periods, 73 pulses and both orders of the inputs. A trajectory leaves the neighborhood of the saddle exponentially, so that its distance from the separatrix at the moment of the pulse follows from the time at which $u$ has departed from the saddle by a fixed amount. At two of the 3,796 points of Fig.~\ref{fig:inquiry}c the final state differs from that given by Eq.~\eqref{eq:window}. The switching time $t_{\rm s}$ in Fig.~\ref{fig:threshold}f is the time after the pulse at which $|x_1|$ first exceeds 0.7. The final state agrees with the derived line at 2,557 of 2,562 points in Fig.~\ref{fig:speed}a and at 1,182 of 1,189 points in Fig.~\ref{fig:threshold}f. The map of Fig.~\ref{fig:thresholds}b contains 52 periods and 55 initial values of $x_2$, with the other variables at their values on the unstable orbit. None of the initial states below the fold reached the attractor on the opposite side of the unstable orbit.

\paragraph{Circuit 11.} The parameters are $c_0=1.2154$, $m_1=0.6221$ and $m_2=0.6243$, and the signs $(q_0,q_1,q_2)$ are $(1,1,1)$, $(1,-1,1)$, $(-1,-1,-1)$ and $(-1,1,-1)$ in the four quarters of a period. The balance was obtained at operation 39, the expansion to fourth order at operation 58, and the combination of the two at operation 121. The sums in Fig.~\ref{fig:eleven}c use the derived state $(y_0,y_1,y_2)=(-5.777,-13.103,-2.042)$. The periodic state of the full equations in Fig.~\ref{fig:eleven}d was calculated for 13 periods between $10^{-5}$ and 0.04.

\paragraph{Unstable orbits and thresholds.} The 24 circuits were all those of the preceding tests, other than the four examined first, that had a derived periodic orbit with exactly one multiplier outside the unit circle. Let $z_0$ be the derived position of such an orbit in the logarithms of the variables, $z_p$ the periodic state of the full equations at this place, and $l$ the left eigenvector of its unstable direction. The engine selects the variable $j$ for which the product of $|l_j|$ and the size $a_j$ of the variable is largest. With all other variables at their derived values, the leading prediction of the threshold is $z_{0,j}$ and the corrected prediction is
\[
z_{0,j}+\frac{l\cdot(z_p-z_0)}{l_j}.
\]
The full equations were integrated from initial states at $\pm0.2\,a_j$ until the motion settled, a variable exceeded $10^4$ times its size, or an amount vanished. The threshold was then bracketed by bisection to $10^{-4}a_j$, and the integration was repeated from $\pm0.01\,a_j$ around it. An orbit is counted as a boundary between outcomes if the ends on its two sides differ for both distances. Periods of 0.04, 0.02 and 0.01 were used.

\paragraph{Map of the neuron model.} In Fig.~\ref{fig:response}b,c the parameters $d=5$, $\sigma=2.528$ and $r=10^{-3}$ are fixed, and $a$ and $I$ follow from the conditions that $V^*$ is an equilibrium at a Hopf bifurcation. The derived coefficient results from the reduction to the critical mode. The coefficient of the full equations was obtained from the change of the oscillation amplitude over many cycles at the bifurcation, starting from the amplitude $3\times10^{-4}$ and averaged over opposite initial phases. The ratio of the two lies between 0.99998 and 1.00001 for 90\% of the 900 points.

\section{From published equations to tested forecasts in one run}
\label{sec:unbroken}

\paragraph{Input.} The file contains the equations, the parameter values and the transport terms of 93 published reaction--diffusion models with a complete set of numbers. They describe chemical reactions, interacting populations, tissues and generic pattern-forming systems. The program receives no information about the results published for them.

\paragraph{Course of the run.} The first uniform state that loses its stability when one parameter is varied by up to a factor of four gives rise to a stationary pattern of a finite wavelength in 42 models for which the amplitude law was derived. In 44 of the other models no uniform state loses its stability in this range or the first instability is not a stationary pattern. In seven the derivation could not be carried out, because of a conserved quantity (two models), the time limit of 1,200~s (two), a vanishing component of the uniform state, a reaction term with a kink, or a diffusion coefficient as the varied parameter. The search follows every uniform state in steps of about 3.4\% of the parameter, or 10\% for a parameter that may change its sign. The threshold used is the nearest one to within one step. With the growth rate held fixed at every wavelength the engine reached 18 further laws in 17 models, a fourth-root law in each of them and in addition the sixth-root law in the predator--prey model. On one wavelength the full stationary equations confirmed all of them, and also the first law of 41 of the 42 models. In the remaining model the six amplitudes were too large for the law, and a separate calculation at amplitudes below $1.3\times10^{-4}$ agrees with it within 0.01\%. For every law and six amplitudes the engine then calculated the growth rates of all disturbances on rings of 2 to 1,024 wavelengths. A pattern counts as unstable if a growth rate exceeds ten times the rounding error of the neutral displacement. Table~\ref{tab:blind} lists the four patterns that are stable on one wavelength and unstable on a longer ring, and Table~\ref{tab:arms} the forecasts and the results of the experiments designed for them.

\begin{table}[h]
\centering
\small
\caption{\textbf{Patterns that were confirmed on one wavelength and are unstable on longer rings.}}
\label{tab:blind}
\begin{tabular}{p{4.6cm}cp{3.0cm}p{6.0cm}}
\toprule
Model & Law & Unstable from & Origin of the instability\\
\midrule
predator and prey \citep{Basheer2016} & $\mu^{1/6}$ & 49 wavelengths & powers of the amplitude\\
chemical model with cross-diffusion \citep{Gambino2016} & $\mu^{1/4}$ & 23 wavelengths & powers of the amplitude\\
two coupled Swift--Hohenberg equations \citep{Schueler2014} & $\mu^{1/2}$ & 4 wavelengths & strong patterns only; stable closer to the threshold\\
two coupled chemical layers \citep{Castelino2020} & $\mu^{1/2}$ & 2 wavelengths & second critical wavelength\\
\bottomrule
\end{tabular}
\end{table}

\begin{table}[h]
\centering
\small
\caption{\textbf{Forecasts of the experiments and results of the full equations.} Factor by which the disturbance changes. The two values of the full equations were obtained with two spatial and temporal resolutions.}
\label{tab:arms}
\begin{tabular}{p{4.6cm}p{4.6cm}rrrr}
\toprule
Model & Experiment & Wavelengths & Forecast & \multicolumn{2}{c}{Full equations}\\
\midrule
predator and prey \citep{Basheer2016} & experiment chosen by the engine & 67 & 2.7831 & 2.7835 & 2.7832\\
 & one wavelength & 1 & 0.1983 & 0.1977 & 0.1980\\
 & shortest unstable ring & 49 & 1.0218 & 1.0218 & 1.0218\\
 & one wavelength fewer & 48 & 0.9112 & 0.9112 & 0.9112\\
 & least stable disturbance & 67 & 0.3679 & 0.3679 & 0.3679\\
chemical model with cross-diffusion \citep{Gambino2016} & experiment chosen by the engine & 29 & 2.7489 & 2.7490 & 2.7489\\
 & one wavelength & 1 & $<e^{-15}$ & $<e^{-15}$ & $<e^{-15}$\\
 & shortest unstable ring & 23 & 1.0054 & 1.0055 & 1.0054\\
 & one wavelength fewer & 22 & 0.6859 & 0.6859 & 0.6859\\
two coupled Swift--Hohenberg equations \citep{Schueler2014} & experiment chosen by the engine & 5 & 3.0042 & 3.0042 & 3.0042\\
 & one wavelength & 1 & 0.3235 & 0.3235 & 0.3235\\
 & shortest unstable ring & 4 & 1.4884 & 1.4884 & 1.4884\\
 & one wavelength fewer & 3 & 0.3868 & 0.3868 & 0.3868\\
two coupled chemical layers \citep{Castelino2020} & experiment chosen by the engine & 2 & 3.0042 & 3.0042 & 3.0042\\
 & one wavelength & 1 & 0.5094 & 0.5087 & 0.5091\\
\bottomrule
\end{tabular}
\end{table}

\paragraph{Origin of the other three instabilities.} The chemical model with cross-diffusion \citep{Gambino2016} follows the fourth-root law once its cubic coefficient vanishes, and its other coefficients decide against the pattern. From the coefficients alone the shortest unstable rings contain 22.9, 75.9, 251.7 and 834.3 wavelengths at four amplitudes. In the full equations they contain 23, 76, 252 and 835. In the two coupled equations with competing patterns \citep{Schueler2014} the law is the square root. The instability belongs to strong patterns only and disappears when the threshold is approached. In the chemical model with two coupled layers \citep{Castelino2020} a second wavelength loses its stability at the same threshold, and the comparison of the powers, which assumes a single critical wavelength, does not apply to it.

\paragraph{Comparison of the powers.} The comparison of the powers of the amplitude is given in Methods. It is written into the program, and the run supplies the coefficients of each model and tests the forecasts. It assumes that a single wavelength becomes critical and that every other disturbance decays faster than the amplitude relaxes. The program checks this condition from the linearized equations of the uniform state. The range of a law is taken to end where the amplitude relaxes at a tenth of the decay rate of the slowest other disturbance, and a model in which a second wavelength is critical receives no forecast. Fifth-order amplitude equations with the same two gradient terms were studied for models in which the cubic coefficient vanishes \citep{Just1998}. The case in which both the cubic and the quintic coefficient vanish differs from it, because the relaxation then has a higher power of the amplitude than the coupling.

\paragraph{Random models.} Three families were drawn. In the first, one variable obeys $u_t=(r-2)u-2u_{xx}-u_{xxxx}+bu^2-cu^3+hu^4+eu^5-fu^7$, which lowers a free energy. In the second, two variables obey equations that derive from one free energy, with the additional coupling $muw$ in the equation of $u$ and $mu^2/2$ in that of $w$. In the third, an activator $u$ and an inhibitor $v$ obey
\[
u_t=D_uu_{xx}+au-gv+bu^2+m\,uv-cu^3+eu^5-fu^7,\qquad v_t=Dv_{xx}+qu-dv+nu^2 ,
\]
which have no free energy. The units of length, time and amplitude are fixed by the critical wavenumber, the damping of the uniform state and the quadratic coefficient. The other coefficients were drawn independently, with uniformly distributed logarithms and random signs, with a seed fixed before the run. Of the 400 models, 399 form a stationary pattern whose law the engine derived. In the remaining one the threshold lies beside a fold of the uniform state, and the derivation stopped there.

\paragraph{Criteria of the tests.} The run of the 93 published models used 30 parallel processes, and the growth rates of all disturbances were calculated on rings of up to 1,024 wavelengths. A forecast of a growth holds if its logarithm agrees within 0.02 at two resolutions. A decay by more than $e^{-15}$, which rounding errors hide, holds if the full equations also give a decay by more than $e^{-15}$. For each law of a random model the forecast concerned amplitudes of 0.3, 0.5 and 0.7 $A_{\mathrm c}$ (unstable) and 1.4 $A_{\mathrm c}$ (stable), with $A_{\mathrm c}$ of main text Eq.~(5), or 0.1 and 0.3 of the range of a law without $A_{\mathrm c}$. Weak patterns become unstable at lengths of up to millions of wavelengths, with growth rates below the rounding error of double precision. The pattern was therefore refined to 40 digits, and the determinant of the full equations linearized about it was calculated with 50 digits at 45 lengths between 2.2 and $10^{10}$ wavelengths. The length at which this determinant changes its sign is the shortest unstable length. A length was used only if the determinant exceeds a hundredfold its value at zero wavenumber, which vanishes for an exact pattern.

\paragraph{Forecasts.} Table~\ref{tab:fate} counts all 2,004 forecasts. None of them failed. A sixth-root pattern that is stable on one wavelength occurs in 53 models. In 45 of them $\beta$ is positive, and these include all 36 models with a free energy. For ten patterns with a forecast length of up to 300 wavelengths the full equations were also integrated in time, on an unstable ring and on one wavelength. All 20 forecasts of the growth were confirmed at both resolutions.

\begin{table}[h]
\centering
\small
\caption{\textbf{Stability of patterns on long rings in models drawn at random and in published models.} Forecasts from the coefficients of the equations, compared with the growth rates of all disturbances in the full equations. Undecided: the determinant could not be evaluated at the forecast length or no stationary pattern of this amplitude was found.}
\label{tab:fate}
\begin{tabular}{clrrrr}
\toprule
Law & Forecast & Number & Held & Failed & Undecided\\
\midrule
$\mu^{1/2}$ & stable on every ring & 404 & 404 & 0 & 0\\
$\mu^{1/2}$ & unstable on one wavelength & 472 & 472 & 0 & 0\\
$\mu^{1/4}$ & unstable on long rings & 22 & 22 & 0 & 0\\
$\mu^{1/4}$ & stable on every ring & 720 & 720 & 0 & 0\\
$\mu^{1/4}$ & unstable on one wavelength & 32 & 32 & 0 & 0\\
$\mu^{1/6}$ & unstable on long rings & 104 & 104 & 0 & 0\\
$\mu^{1/6}$ & stable on every ring & 43 & 43 & 0 & 0\\
$\mu^{1/6}$ & unstable on one wavelength & 207 & 207 & 0 & 0\\
\bottomrule
\end{tabular}
\end{table}

\begin{figure}[h]
\centering
\includegraphics[width=\textwidth]{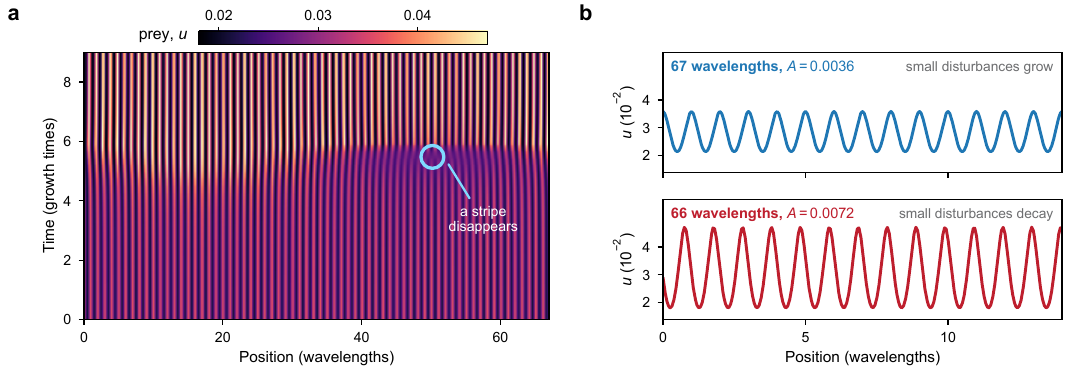}
\caption{\textbf{Loss of one stripe in the sixth-root pattern of a predator and its prey.}
\textbf{a}, Prey density on a ring of 67 wavelengths in the full equations, from the confirmed pattern with a small disturbance. Time is measured in units in which the disturbance grows by a factor $e$. The stripes fade where they are densest, one of them disappears there after 5.5 growth times, and a stronger pattern fills the ring.
\textbf{b}, The pattern at the beginning (blue) and at the end (red), on the same scale. The uniform state is unstable to a small disturbance of the first kind and stable to a small disturbance of the second.}
\label{fig:prey}
\end{figure}

\paragraph{The final state.} The run ends its experiment while the disturbance is still small. In a separate calculation the same ring of 67 wavelengths was followed for 25 growth times from the sixth-root pattern with a disturbance of one hundredth of its amplitude. The number of stripes changes from 67 to 66 after 5.5 growth times. The strongest Fourier component of $u$ then has 66 wavelengths and the amplitude 0.0071510. The stationary equations at the same parameters have a solution of 66 wavelengths with the amplitude 0.0071510, and all its disturbances on this ring decay. Two smaller solutions, with 65 and 66 wavelengths, are unstable, and a larger one with 65 wavelengths and the amplitude 0.0082447 is stable. A long sample therefore has several stable patterns, and the disturbance leads to the one nearest in wavelength. The uniform state is stable to a disturbance of 66 wavelengths, with the growth rate $-8.8\times10^{-6}$, and unstable to one of 67 wavelengths, with the growth rate $7.6\times10^{-7}$. On a ring of 134 wavelengths the same calculation ends with 132 stripes and the same amplitude. On a ring of 48 wavelengths, one below the shortest unstable ring, the disturbance decays and the 48 stripes remain (Fig.~\ref{fig:prey}).

\paragraph{History of the program.} The sixth-root law of the predator--prey model and its instability were obtained before this program existed. The law was derived by the engine, unchanged, in a set of published models that it had not received before, and its predictions were recorded before the test. The instability was found afterwards in a separate study of this model. The program that joins the steps was then written on seven of the published models, among them those of Table~\ref{tab:blind}, and on other random models. A first run on all 93 models found the same four patterns, pursued only the one with the smallest product of length and time, and ended after its four forecasts had been confirmed, because that instability is not a property of the law. The program was then extended to pursue all four patterns and to determine the origin of each instability, the calculation with 50 digits was added, and the program was started once, from the beginning, with models that had not been drawn before. In that run the search for thresholds could pass at a fold from one uniform state to another and take the passage for a loss of stability. This concealed the patterns of four published models. The search was changed to follow each uniform state along its branch, and was tested on systems with known thresholds and on all 93 models. The run described here repeats the calculation from the beginning with this search, a longer time limit and the same 400 random models. The earlier run had derived the laws of 38 models, the same 18 further laws and the same four unstable patterns, and all its 1,984 forecasts had been confirmed.

\paragraph{List of questions.} Table~\ref{tab:principles} lists the kinds of question that the engine put to its theories, to unfinished derivations, to its experiments and to its own operations and rules.

\begin{table}[h]
\centering
\small
\caption{\textbf{Questions of the engine and their answers.} Each row gives the result from which the engine started, the question that this result left open, and what the answer gave.}
\label{tab:principles}
\begin{tabular}{p{2.3cm}p{4.4cm}p{4.4cm}p{4.4cm}}
\toprule
Principle & Result from which the engine starts & Question that follows & What the answer gave\\
\midrule
\multicolumn{4}{l}{\emph{Questions put to a theory}}\\
Obstruction & The error of a threshold halves when the drive runs twice as fast. & Which term is missing, and how far does it move the threshold? & One pulse selects opposite states at two speeds of the drive.\\
Order & Averaging gives the same equations for two orders of the inputs. & For which pulse does the order of the inputs decide? & Exchanging two inputs reverses the final state.\\
Branching & Three equations allow nine balances of their forces. & Which balances lead to states, and what separates these states? & Eight stable states and the four unstable states between them.\\
Representation & An orbit grows without limit as the drive becomes faster. & In which variables does the orbit stay finite? & Unstable orbits can be followed to a doubling of their period.\\
Completion & At the derived amplitudes the forces do not balance. & Which missing terms restore the balance? & Eleven of 86 terms determine the state of circuit 11.\\
Independence & A theory is exact for a whole family of models. & What can change while all its predictions stay the same? & Identical growth rates conceal three laws of pattern amplitude.\\
\midrule
\multicolumn{4}{l}{\emph{Questions put to unfinished derivations}}\\
Composition & One derivation has found a force, another the scale of a variable. & Does each of them contain what the other lacks? & A discarded force determines the state of circuit 9.\\
Unstable bridge & Each of two changes makes the motion unbounded. & Do both changes together restore a bounded motion? & 42 bounded systems reached in 22 models.\\
\midrule
\multicolumn{4}{l}{\emph{Questions put to an experiment}}\\
Observation & A law has been confirmed on a single wavelength. & Which growing disturbance could this test never show? & The pattern erases itself on a ring of 17 wavelengths.\\
\midrule
\multicolumn{4}{l}{\emph{Questions put to its own operations and rules}}\\
Construction & A law of the library fails for a new shape of the drive. & Which step of its derivation has to be replaced? & A law built by the engine reads the drive at the width of a burst.\\
Revision & A theory was given up after its first prediction had failed. & Which condition of the rule stopped a correct derivation? & The revised rule leads to the switch of circuit 33.\\
\bottomrule
\end{tabular}
\end{table}

\clearpage
\section{The run on new equations and the final states of its patterns}
\label{sec:newrun}

\paragraph{Input.} The run started from equations that had served neither for the development of the program nor for any earlier test. The published models were selected by fixed rules from papers on pattern formation that no earlier selection had taken. Of these papers 120 were opened, in an order determined by a checksum of their identifiers, and 47 of them contain 61 models that had not been used. The 33 models with a complete set of numbers entered the run. Beside them stood 200 models drawn at random from the three families of Section~S17, with a seed fixed beforehand. The rules, the input and the program were recorded with their checksums before the start.

\paragraph{Laws and experiments.} None of the 33 published models forms a stationary pattern of a finite wavelength when one of its parameters is varied by up to a factor of four. In 19 of them no uniform state loses its stability in this range, in 12 the first instability is of another kind, and in two the derivation stopped, because of a conserved quantity or because the largest growth rate lies at zero wavenumber. All patterns of this run therefore belong to the random models. The engine derived the law of 199 of the 200 models and reached 273 further laws in 183 of them, 183 of the fourth root and 90 of the sixth root. On one wavelength the full equations confirmed 262 of the 273. The other 11, ten of the sixth root and one of the fourth, missed the criterion, which uses the two weakest amplitudes. Seven of them approach the predicted exponent at larger amplitudes, with values between 0.166 and 0.169, and in the others too few amplitudes could be evaluated. Eight laws in six models have patterns that are unstable on longer rings at the amplitudes of the confirmation (Table~\ref{tab:after}). Of the 26 forecasts of the experiments all 25 that were integrated in time held, and one would have exceeded the limit of the integration.

\paragraph{Test in further models.} After the experiments the program drew 400 further models and calculated its forecasts from their coefficients. Six of these models gave no law. The other 394 were tested together with the 193 input models that have a law and had not entered the experiments. Table~\ref{tab:fatenew} counts all 2,861 forecasts. None of them failed and none remained undecided. Of these, 1,057 concern patterns that are unstable already on one wavelength, and the main text counts the other 1,804, in 528 models. A sixth-root pattern that is stable on one wavelength occurs in 82 models. In 77 of them $\beta$ is positive, and these include all 57 models with a free energy. In 74 of the 77 the pattern was calculated below $A_{\mathrm c}$, and it is unstable in all of them. In one it was calculated only above $A_{\mathrm c}$, where it is stable as forecast, and in two no amplitude could be evaluated. Of the five models with negative $\beta$ four were evaluated, and their patterns are stable. For 13 patterns in ten new models the full equations were also integrated in time, on an unstable ring and on one wavelength. All 26 forecasts of the growth were confirmed.

\begin{table}[h]
\centering
\small
\caption{\textbf{Stability of patterns on long rings in the further models of the second run.} Columns as in Table~\ref{tab:fate}.}
\label{tab:fatenew}
\begin{tabular}{clrrrr}
\toprule
Law & Forecast & Number & Held & Failed & Undecided\\
\midrule
$\mu^{1/2}$ & stable on every ring & 506 & 506 & 0 & 0\\
$\mu^{1/2}$ & unstable on one wavelength & 668 & 668 & 0 & 0\\
$\mu^{1/4}$ & unstable on long rings & 16 & 16 & 0 & 0\\
$\mu^{1/4}$ & stable on every ring & 1026 & 1026 & 0 & 0\\
$\mu^{1/4}$ & unstable on one wavelength & 43 & 43 & 0 & 0\\
$\mu^{1/6}$ & unstable on long rings & 192 & 192 & 0 & 0\\
$\mu^{1/6}$ & stable on every ring & 64 & 64 & 0 & 0\\
$\mu^{1/6}$ & unstable on one wavelength & 346 & 346 & 0 & 0\\
\bottomrule
\end{tabular}
\end{table}

\paragraph{Following an instability to its end.} The program continues every unstable pattern in the full equations, from the pattern with a disturbance of one hundredth of its amplitude, on the ring with the smallest product of length and growth time. It ends when the profile lies within 1\% of a stationary state that is stable on the ring. This state is solved from the stationary equations and can be uniform, periodic or localized. Two resolutions in space and time have to give the same state. If the ring has not settled after 40 growth times, the program records which wave is the strongest in the course of time. Rings for which the product of length and growth time exceeds $3\times10^7$ are not followed.

\paragraph{Where the new state fails.} The program follows the new state along the control parameter in both directions, within a factor of four, to the place where it ceases to exist or to be stable. It then writes two forecasts for each place. At 5\% of the distance inside it the system stays in the state, and at 5\% outside it the system leaves. If the state holds over the whole range, one forecast is written for the end of the range. The full equations test the forecasts with a random disturbance of 1\%. Table~\ref{tab:after} gives the results. The 13 patterns of the new models that had been integrated in time were followed as well. All of them belong to models without a free energy. The six sixth-root patterns, on rings of 10 to 38 wavelengths, and one fourth-root pattern, on a ring of 163, ended in another uniform state. The other six, all of the fourth root, exceed the limit of the integration. The program wrote 31 forecasts for the new states, 12 in the input models and 19 in the further models, and counted all of them as held. A separate calculation of all uniform states and of their stability contradicts one of these verdicts. In model 20261228-243 the program had forecast that the new state holds down to $a=0.157$. The new state joins the uniform state without pattern at $a=0.5790$, and the test at $a=0.157$ ended in the latter. The program had passed from one state to the other without noticing it. This forecast failed, and 30 of 31 held. The separate calculation confirms the ends of the other states and shows that in all 12 cases the new state exists and is stable at the threshold of the pattern.

\begin{table}[h]
\centering
\small
\caption{\textbf{Final states of the unstable patterns.} Numbers without a letter are input models, and N marks further models. The 1,804 forecasts concern 853 patterns, most of them at two distances from the threshold, 1,596 of stable and 208 of unstable stripes. Of the unstable cases 192 belong to the sixth-root law, 16 to the fourth-root law and none to the square-root law. The 1,231 forecasts for further models concern 358 of them. Six fourth-root patterns of further models, which were not followed because of the cost, are left out. The threshold is the value of the control parameter at which the pattern appears. The last column gives the value at which the new state is lost when the control parameter is returned.}
\label{tab:after}
\begin{tabular}{lcrlrl}
\toprule
Model & Law & Wavelengths & End & Threshold & New state holds to\\
\midrule
111 & $\mu^{1/4}$ & 12 & uniform state & 0.82165 & 0.76797\\
111 & $\mu^{1/6}$ & 17 & uniform state & 0.82165 & 0.66655\\
134 & $\mu^{1/4}$ & 23 & uniform state & 0.3151 & whole range\\
134 & $\mu^{1/6}$ & 24 & uniform state & 0.3151 & whole range\\
139 & $\mu^{1/4}$ & 13 & keeps alternating & 3.5806 & --\\
160 & $\mu^{1/6}$ & 110 & uniform state & 5.2782 & whole range\\
187 & $\mu^{1/6}$ & 737 & not followed (cost of the integration) & -- & --\\
199 & $\mu^{1/4}$ & 8 & keeps alternating & 0.49108 & --\\
N217 & $\mu^{1/6}$ & 28 & uniform state & 0.45721 & 0.42205\\
N243 & $\mu^{1/6}$ & 16 & uniform state & 0.60226 & 0.57897\\
N248 & $\mu^{1/6}$ & 38 & uniform state & 0.43825 & 0.28800\\
N253 & $\mu^{1/4}$ & 163 & uniform state & 0.5009 & whole range\\
N288 & $\mu^{1/6}$ & 26 & uniform state & 0.45351 & 0.34893\\
N324 & $\mu^{1/6}$ & 26 & uniform state & 0.47721 & 0.27143\\
N392 & $\mu^{1/6}$ & 10 & uniform state & 0.38451 & 0.33330\\
\bottomrule
\end{tabular}
\end{table}

\paragraph{Model 111.} Its equations are
\[
u_t=D_uu_{xx}+au-gv+bu^2+muv-cu^3-eu^5-fu^7,\qquad v_t=Dv_{xx}+qu-dv+nu^2 ,
\]
with $g=4.395687$, $q=0.34455$, $d=1.72039$, $D_u=0.176304$, $D=0.626141$, $b=1.284859$, $m=0.473752$, $c=0.374043$, $e=0.150558$, $f=0.1405$ and $n=0.734945$. The pattern appears at $a=0.82165037$, and the experiment lies at a relative distance of $10^{-6}$ above it, where the amplitude is 0.0193. The first program had designed its experiment in this model for the fourth-root pattern, on 12 wavelengths, and the second program chose the ring of 17 wavelengths for the sixth-root pattern. The first stripes reach the unstable uniform state after 4.73 growth times, and the whole ring has settled after 4.83. The uniform states are $u=0$, which grows at the rate $1.1\times10^{-6}$ at the critical wavelength, $u=-0.1231$, which is unstable, and $u=-0.9811$, which is stable. In main text Fig.~4b the calculation was repeated with output at shorter intervals. The branch of uniform states in main text Fig.~4e follows from $a=(gv-bu^2-muv+cu^3+eu^5+fu^7)/u$ with $v=(qu+nu^2)/d$. Its fold lies at $a=0.6665495$, and the engine found 0.6665494.

\paragraph{Rings that keep alternating.} In model 199 the strongest wave of a ring of eight wavelengths alternates between eight and seven stripes, and in model 139 that of a ring of 13 wavelengths alternates between 13 and 12. Between the fifth and the fortieth growth time the strongest wave changes 21 and 20 times, equally often at both resolutions. In model 199 successive maxima of the pattern with eight stripes are 2,053 units of time apart on average, or 3.3 growth times, and after the first of them their heights agree within 0.2\% (main text Fig.~4f). The alternation shows no decay in the calculated time. For model 199 the periodic solution was then calculated separately. Its period is 2,056.19 units of time, the same with 96 and with 128 points on the ring. The equations were integrated with an implicit method that is independent of the program, and with 96 points the profile returns to itself after one period within a relative distance of $10^{-8}$. Every profile of this solution is symmetric under a reflection of the ring. A small disturbance that preserves the reflection shrinks by a factor of 0.114 in each period, and the slowest one, which breaks it, by 0.99754, so that it needs about 400 periods to fall by a factor $e$. The periodic solution therefore attracts its neighbors. For model 139 a periodic solution has not been established. On one wavelength the disturbance of the same patterns decays.

\paragraph{History of the run.} The program was started twice on this input. In the first attempt the program did not advance beyond the experiment on model 187. It chose the time step for a stable pattern from a disturbance that had decayed by a factor of $e^{-367}$ and fell back to a step with which this integration would have taken weeks. The further models had not been drawn. The choice of the step was corrected, integrations of more than $10^{10}$ points of the ring times steps were excluded, and the program was started again from the beginning with the same input and the same seed. The laws and the results of the experiments on models 111, 134, 139 and 160 are the same in both attempts. The program that follows the instabilities was developed on the unstable patterns of the run of Section~S17, which are not counted here. The end of the patterns of models 111 and 134 was known when its rules were fixed. The place where the new state fails, the end of all other patterns and everything about the further models were not known. A first version, which was replaced before this run, applied a random disturbance of 0.01\% in place of 1\% to uniform states. The repeat with 1\% gave the same outcome of all 12 tests in the input models, and all 31 tests of this run use 1\%. In the version of the run, one comparison took its reference value from the wrong state when the followed state ends close to the tested value. This was found in the development cases. A corrected version was recorded while the experiment on model 187 was running, before any further model had been drawn, and it repeated both parts after the run. The verdicts of the two versions agree in all 31 tests. The run lasted from 14:16 to 18:55 on 27 December 2026.

\clearpage
\section{Combination of two unfinished derivations}
\label{sec:combine}

The circuits of this section and the next are driven circuits as in the main text. A number such as circuit~9 is the place of the circuit in the list of generated circuits.

In circuit~9, which has three variables, $x_2$ acts on $x_0$, $x_0$ on $x_1$ and $x_1$ on $x_2$. In its equations
\begin{equation}
\dot x_0=m_0x_0-x_0^3+q_2x_2,\qquad
\dot x_1=-b\,x_1-q_0x_0,\qquad
\dot x_2=m_2x_2-x_2^3-q_1x_1^2x_2
\label{eq:ringnine}
\end{equation}
the couplings $q_i$ are switched between $+1$ and $-1$ in a cycle of period $\epsilon$. According to averaging the variable $x_1$ should vanish, because it is damped and the input that it receives from $x_0$ averages to zero. In the full equations it settles at a finite value. The engine received the equations without a question and without an indication of a suitable method, and it found the reason in two derivations that had both stopped before they reached a result. Every operation in the library states which inputs it requires. A derivation stops when an input of the next operation is missing, and the engine keeps it together with the name of the missing input. After every new result it examines whether the result is the input that a stopped derivation lacks.

\begin{figure}[p]
\centering
\includegraphics[width=0.9\textwidth]{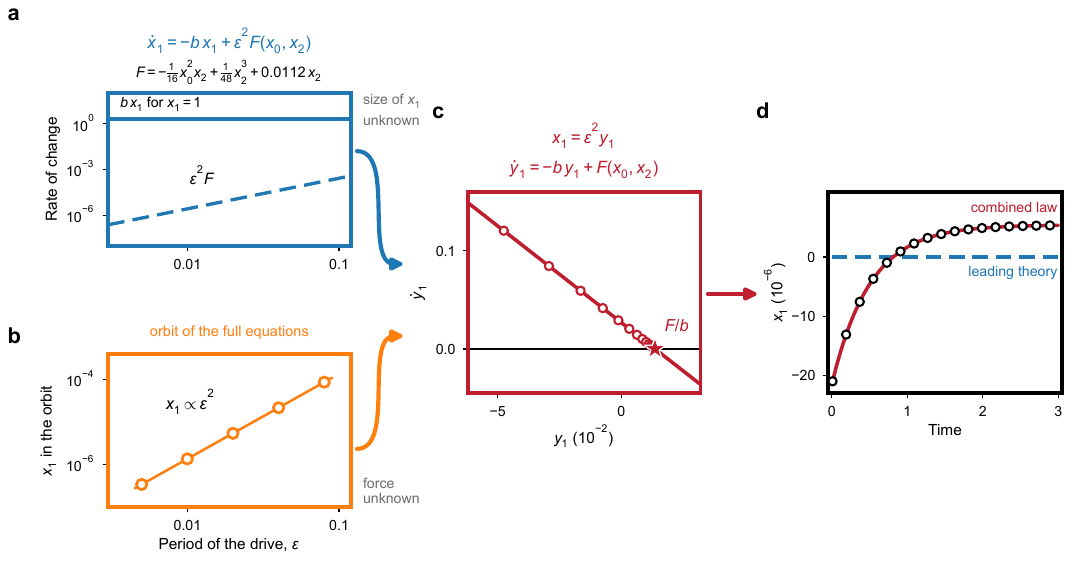}\\[2pt]
\includegraphics[width=0.9\textwidth]{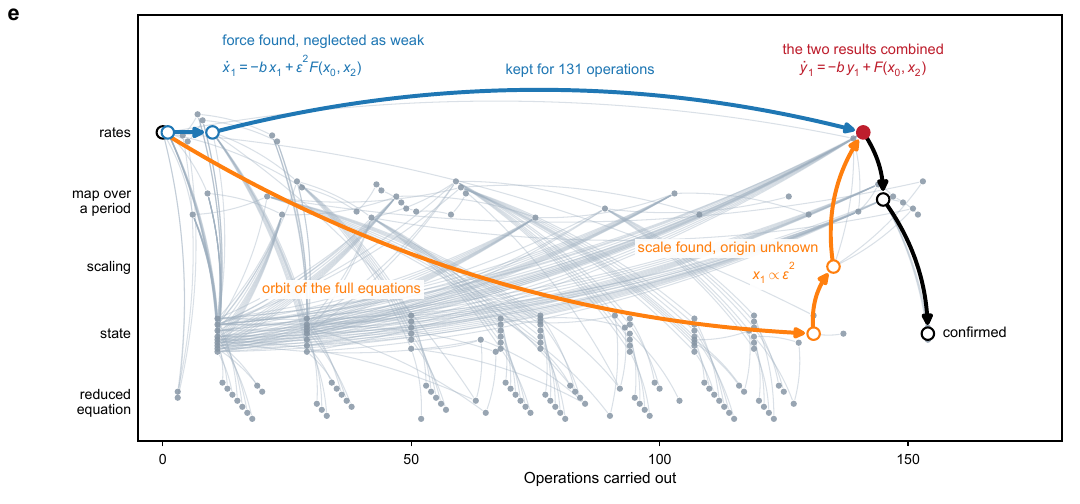}
\caption{\textbf{Combination of two unfinished derivations.}
\textbf{a}, The average for circuit~9, Eq.~\eqref{eq:ringnine}, given by Eq.~\eqref{eq:small}, contains a force $\epsilon^2F$ (dashed) that is negligible compared with the damping $b\,x_1$ (solid) if $x_1$ has ordinary size, $x_1=1$. This derivation gives the force and not the size of $x_1$. \textbf{b}, Mean value of $x_1$ on the periodic orbit of the full equations. It decreases as $\epsilon^2$. This derivation gives the size of $x_1$ and not the force. \textbf{c}, The two results combined. Rate of change of $y_1=x_1/\epsilon^2$ against $y_1$. The variable comes to rest where the rate is zero, at $y_1=F/b$ (star), because the force and the damping are equal there. Line, Eq.~\eqref{eq:joined}; circles, full equations at $\epsilon=0.02$. \textbf{d}, Relaxation of $x_1$ to its final value. The full equations (circles) follow the combined law (red), whereas the leading theory predicts that $x_1$ vanishes (dashed).
\textbf{e}, All results obtained during this investigation. Each point is a result, placed at the operation that produced it and at the kind of result, and each line connects a result to one that was derived from it. The kinds are, from top to bottom, equations for the rates of change, equations for the change over one period, powers of the period, stationary and periodic states, and simplified equations. Blue, derivation that found the force; orange, derivation that found the scale of $x_1$; red, their combination; black, its test; gray, other results.}
\label{fig:join}
\end{figure}

The first derivation carried the average to higher orders and obtained for the change of $x_1$ over one period
\begin{equation}
-\,b\,\epsilon\,x_1+\epsilon^3F(x_0,x_2),\qquad
F=-\tfrac1{16}x_0^2x_2+\tfrac1{48}x_2^3+0.0112\,x_2 ,
\label{eq:small}
\end{equation}
where $b$ is the damping rate and $F$ is a force that reaches $x_1$ through the imperfect cancellation of the alternating couplings. The variables $x_0$ and $x_2$ change slightly while the couplings switch, so that the inputs of opposite sign that $x_1$ receives within one cycle are not exactly equal, and their difference is this force. For $x_1$ of ordinary size this force is weaker than the damping by a factor of $\epsilon^2$ (Fig.~\ref{fig:join}a), and it is neglected in a theory that keeps only the leading terms. To compare the force with the damping, the engine needs the size of $x_1$, which this derivation does not give, and the derivation stopped. The second derivation followed the periodic orbit of the full equations while the period was shortened, and it found that $x_1$ decreases as $\epsilon^2$ (Fig.~\ref{fig:join}b). This result gives the size of $x_1$ and does not explain it.

The size of $x_1$ was the missing input of the first derivation. The engine returned to it 131 operations after it had found the force and introduced the scale of the second derivation, $x_1=\epsilon^2y_1$. On this scale the damping and the force have the same magnitude,
\begin{equation}
\dot y_1=-b\,y_1+F(x_0,x_2),
\label{eq:joined}
\end{equation}
and $x_1$ settles at the value $\epsilon^2F/b$. The combined law gives this value and the whole relaxation toward it, and the full equations follow both (Fig.~\ref{fig:join}c,d). The force neglected by averaging therefore keeps $x_1$ at a finite value, which decreases as the square of the period, whereas averaging predicts that this variable vanishes.

All results of the engine form one graph, in which each result is connected to those from which it was derived (Fig.~\ref{fig:join}e). The line of calculation that found the force and the line that found the scale start from the same equations and run separately until the engine combines them. On 33 further driven circuits with a periodic state the engine derived the law of 22. The best fixed procedure, a balance of the leading terms, derived seven, and averaging derived none. Of these 22 laws and eight more from an earlier series of circuits, ten were first reached where two derivations met, and for six of the ten no single line of the recorded operations leads to the law (Fig.~\ref{fig:ten}, Section~S10). A search organized as a tree of independent hypotheses ends on each of these six in two unfinished branches.

\paragraph{Combination of derivations.} In circuit~9, Eq.~\eqref{eq:ringnine}, the signs $(q_0,q_1,q_2)$ are $(1,1,1)$, $(-1,1,-1)$, $(-1,-1,-1)$ and $(1,-1,1)$ in the four quarters of a period, and the parameters are $m_0=0.9723$, $m_2=0.4371$ and $b=1.9714$. The coefficient 0.0112 in Eq.~\eqref{eq:small} follows from these values. The values shown in Fig.~\ref{fig:join}b--d are means of $x_1$ over one period of the full equations, which remove the oscillation within the period.

\clearpage
\section{A switch controlled by the speed of its drive}
\label{sec:switch}

\begin{figure}[p]
\centering
\includegraphics[width=0.68\textwidth]{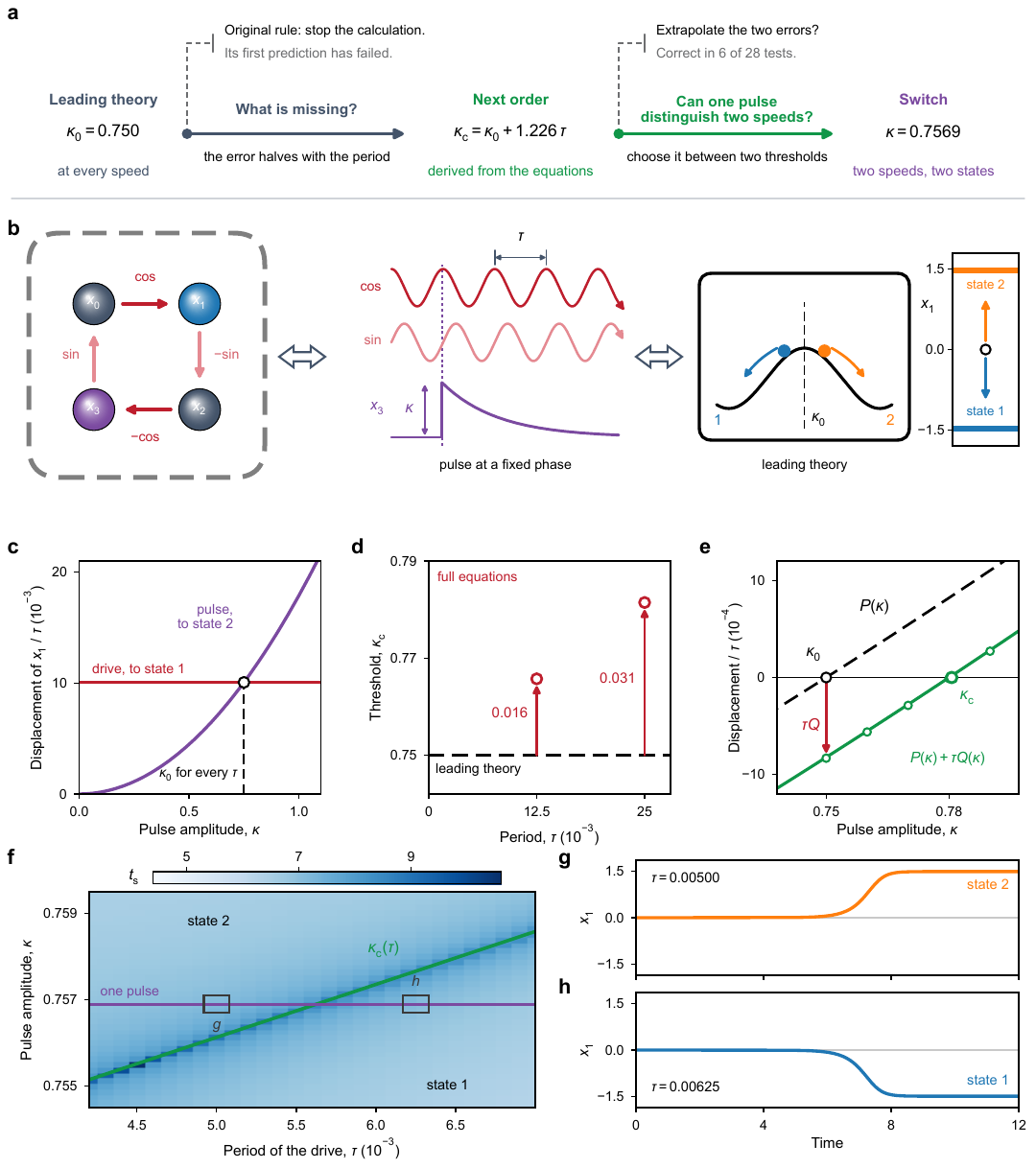}
\caption{\textbf{A revised rule leads to a switch controlled by the speed of the drive.}
\textbf{a}, Course of the investigation. The engine derived two results after the leading theory, each from the question written above the arrow. Dashed lines, alternatives: the rule with which the engine started, and extrapolation of the two errors, which was tested on eight further circuits.
\textbf{b}, Circuit~33. Each element acts on the next through a coupling that oscillates with the period $\tau$ and has zero mean. A pulse of strength $\kappa$ raises $x_3$ at a fixed phase of the drive. In the leading theory the circuit then goes to state~1 if $\kappa$ is smaller than $\kappa_0$ and to state~2 if it is larger. Right, values of $x_1$ in the two stable states and in the unstable state between them (circle).
\textbf{c}, The two displacements of $x_1$ in the leading theory, Eq.~\eqref{eq:first}. The drive displaces $x_1$ toward state~1 (red) and the pulse toward state~2 (purple). The larger one decides the final state, and the threshold $\kappa_0$ is the pulse at which they are equal. Both are proportional to $\tau$, so that $\kappa_0$ is the same at every speed.
\textbf{d}, Thresholds in the full equations (circles) and in the leading theory (dashed line). The arrows show the error of the leading theory, which halves with the period.
\textbf{e}, Total displacement of $x_1$ near the threshold at $\tau=0.025$, in the leading theory (dashed) and with the term of second order (green). The term of second order, $\tau Q$, shifts the zero from $\kappa_0$ to $\kappa_c$. Lines, derived; small circles, full equations.
\textbf{f}, Time $t_{\rm s}$ needed to leave the unstable state in the full equations, for every period and pulse strength. The time is longest (dark) at the threshold, above which the circuit goes to state~2 and below which it goes to state~1. Green line, derived threshold, Eq.~\eqref{eq:speed_threshold}; purple line, pulse selected by the engine.
\textbf{g},\textbf{h}, Response to this pulse at the two periods marked in \textbf{f}. It leads to state~2 at the shorter period (\textbf{g}) and to state~1 at the longer one (\textbf{h}). The initial state, the pulse and the phase of the drive are identical.}
\label{fig:threshold}
\end{figure}

Circuit~33 was reached after the engine had revised its rule for continuing a calculation (main text). It has four variables and two stable states (Fig.~\ref{fig:threshold}a). A pulse carries it from one state to the other if it exceeds a certain strength, the threshold. Each of the four elements acts on the next through a coupling that oscillates rapidly about zero (Fig.~\ref{fig:threshold}b; equations and parameters below). The two stable states differ in the sign of $x_1$, and an unstable state lies between them. A pulse of strength $\kappa$, applied to the element $x_3$ at a fixed phase of the drive, that is, at a fixed point of its cycle, selects one of the two stable states.

Near the unstable state any displacement of $x_1$ grows exponentially, so that its initial sign determines the final state, and two effects compete for this sign. The first is due to the drive alone. At the phase at which the pulse arrives, the oscillating inputs have displaced $x_1$ toward state~1 by an amount that does not depend on the pulse. The second is produced by the pulse. While $x_3$ relaxes, it modulates $x_0$ at the frequency of the drive, and $x_0$ acts on $x_1$ through a coupling that oscillates at the same frequency. The product of the two oscillations has a non-zero mean, so that the alternating drive is rectified and pushes $x_1$ toward state~2 with a strength proportional to $\kappa^2$. To first order in the period $\tau$ of the drive the total displacement is
\begin{equation}
\tau P(\kappa),\qquad P(\kappa)=B\kappa^2-I,
\label{eq:first}
\end{equation}
where $I$ and $B$ follow from the couplings and the relaxation rates of the circuit. Both contributions are proportional to $\tau$, because the state moves less during a shorter cycle. They cancel at the same pulse strength, $\kappa_0=(I/B)^{1/2}=0.750$, at every speed (Fig.~\ref{fig:threshold}c).

In the full equations the threshold is higher. The circuit switches at $\kappa=0.781$ for $\tau=0.025$ and at $\kappa=0.766$ for $\tau=0.0125$ (Fig.~\ref{fig:threshold}d). The two errors, 0.031 and 0.016, have the same ratio as the two periods. An inaccurate value of $B$ or $I$ would displace the threshold by the same amount at every speed. An error that halves with the period comes from an effect that is absent from Eq.~\eqref{eq:first} and weaker by exactly one factor of $\tau$. The original rule stops the calculation at this point, and the revised rule continues it at the next order.

The missing effect arises within a single cycle, because every input acts on a state that the preceding inputs have already displaced. It adds a displacement $\tau^2Q(\kappa)$. The threshold is the pulse at which the whole displacement vanishes, $\tau P(\kappa)+\tau^2Q(\kappa)=0$, and hence
\begin{equation}
\kappa_c(\tau)=\kappa_0-\tau\,\frac{Q(\kappa_0)}{P'(\kappa_0)}+O(\tau^2).
\label{eq:speed_threshold}
\end{equation}
A term of second order is ordinarily negligible compared with a term of first order. At the threshold of the leading theory the first-order displacement is exactly zero, and the second-order term alone decides in which direction the state departs (Fig.~\ref{fig:threshold}e). The engine calculated $Q$ from the equations of the circuit and obtained $-Q(\kappa_0)/P'(\kappa_0)=1.226$, so that a slower drive requires a stronger pulse.

A threshold that depends on the speed of the drive makes the speed itself detectable, because one pulse can lie above the threshold at one speed and below it at another. The engine predicted the thresholds 0.7577 and 0.7561 for the periods 0.00625 and 0.005, at which the circuit had not been examined, and selected the pulse 0.7569 between them. From the same initial state and at the same phase of the drive, this pulse leads to $x_1=-1.48$ at the longer period and to $x_1=+1.48$ when the drive is a quarter faster (Fig.~\ref{fig:threshold}f--h). The two motions remain almost indistinguishable for about a thousand cycles before they separate. The inputs of the circuit average to zero, its averaged dynamics is the same at every speed, and its final state depends on which of the two speeds was applied. Averaging to higher order has also been used to estimate how pulsed feedback displaces the boundary between two states \citep{Zhao2026}. Here the displacement lets one pulse select opposite states at two speeds of the drive.

On eight further circuits the engine derived the threshold at three or four periods of the drive each, 28 thresholds in total. The full equations confirmed all of them, twelve at periods that had not been simulated. Extrapolation from the same simulations was correct for six of the 28, because a straight line through two thresholds absorbs the higher orders that the derivation separates, and the leading theory was correct in none (Fig.~\ref{fig:speed}b). Four of the circuits were supplied only as the text of their equations. The engine carried out the complete investigation, from the leading theory to the pulse that selects opposite states at two speeds, without any step called from outside.

\paragraph{The circuit that responds to the speed of its drive.} The circuit of Fig.~\ref{fig:threshold} (circuit~33) obeys the equations
\begin{align*}
\dot x_0&=m_0x_0-x_0^3+g_3S\,x_3^2x_0,& \dot x_1&=m_1x_1-x_1^3+g_0C\,x_0,\\
\dot x_2&=m_2x_2-x_2^3-g_1S\,x_1^2x_2,& \dot x_3&=-c_3x_3-g_2C\,x_2^2,
\end{align*}
where $C$ and $S$ are the cosine and the sine of $2\pi(s_0+t/\tau)$, $t$ is the time after the pulse and $s_0$ is the phase of the drive at the moment of the pulse. The growth rates are $m_0=1.1998$, $m_1=2.2041$ and $m_2=1.5419$, the decay rate is $c_3=1.7281$, the strengths of the couplings are $g_0=0.5183$, $g_1=0.4694$, $g_2=1.5887$ and $g_3=2.2408$, and the phase is $s_0=0.98224$. The pulse sets $x_3=\kappa$ in the unstable state $(x_0,x_1,x_2,x_3)=(-1.0953,0,-1.2417,0)$ of the averaged equations. What decides the final state is the displacement of $x_1$ from its unstable value $x_1=0$. To first order it is $\tau(B\kappa^2-I)$, Eq.~\eqref{eq:first}. With $X_0=-1.0953$, the value of $x_0$ in the unstable state, the two coefficients are
\[
I=\frac{g_0|X_0||\sin2\pi s_0|}{2\pi},\qquad B=\frac{g_0g_3|X_0|}{4\pi(2c_3+m_1)} .
\]
The first is the displacement that the oscillating input $g_0Cx_0$ has produced at the phase $s_0$. The second is the mean of the product of $C$ and the oscillation of $x_0$ driven by $g_3Sx_3^2$, integrated over the decay of $x_3^2=\kappa^2e^{-2c_3t}$ and the growth $e^{m_1t}$ of $x_1$. The parameters given above yield $I=0.01006$ and $B=0.01788$, and therefore $\kappa_0=(I/B)^{1/2}=0.750$. The second-order average, which is given in Section~S11, yields $Q(\kappa_0)=-0.0329$. With $P'(\kappa_0)=2B\kappa_0=0.0268$ the threshold rises with the period at the rate $-Q(\kappa_0)/P'(\kappa_0)=1.226$ of Eq.~\eqref{eq:speed_threshold}. The displacements marked by circles in Fig.~\ref{fig:threshold}e were calculated with the complete motion of $x_0$, $x_2$ and $x_3$ after the pulse and the equation for $x_1$ linearized about its unstable state. The switching time $t_{\rm s}$ in Fig.~\ref{fig:threshold}f is the time after the pulse at which $|x_1|$ first exceeds 0.7.

\clearpage
\section{Predictions for laboratory systems}
\label{sec:laboratory}

\begin{figure}[p]
\centering
\includegraphics[width=0.9\textwidth]{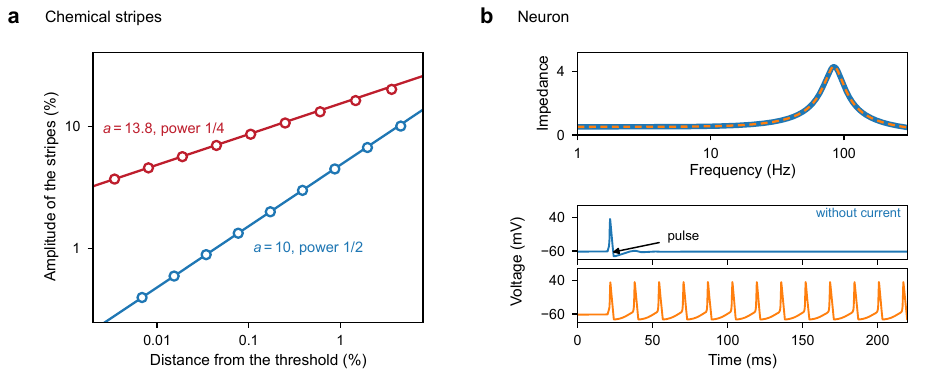}
\caption{\textbf{Predictions for a chemical pattern and a neuron.}
\textbf{a}, Amplitude of the stripes in the equations of the chlorine dioxide--iodine--malonic acid reaction against the distance from the threshold, for two values of the feed parameter $a$. The amplitude is given relative to the uniform concentration of the activator. At $a=13.8$ the cubic coefficient vanishes, and the stripes become strong much closer to the threshold than at $a=10$. Lines, powers 1/4 and 1/2; circles, full equations.
\textbf{b}, Two neurons in the equations of the nerve membrane, without (blue) and with (orange) an additional current of at most 8~$\mu$A/cm$^2$. Top, impedance in k$\Omega$\,cm$^2$. The two curves coincide. Bottom, voltage after the same pulse of one millisecond. One neuron fires once and the other continues to fire.}
\label{fig:lab}
\end{figure}

The calculations of this section belong to the predictions for the laboratory in the Discussion (Fig.~\ref{fig:lab}). They use published equations and were made separately from the investigations of the engine.

\paragraph{Chemical stripes.} The equations of Lengyel and Epstein \citep{Lengyel1991} are used in the form
\[
 u_t=u_{xx}+a-u-\frac{4uv}{1+u^2},\qquad v_t=s\left[v_{xx}+B\left(u-\frac{uv}{1+u^2}\right)\right].
\]
Stationary patterns depend on $a$ and $B$ only, and $s$ sets the ratio of the time scales. The uniform state is $u_0=a/5$, $v_0=1+u_0^2$, and stripes appear when $B$ falls below the critical value $B_{\rm c}(a)$. The distance from the threshold is $1-B/B_{\rm c}$, and the amplitude is half of the first Fourier coefficient of $u$ divided by $u_0$. Stripes of the critical wavelength were calculated by Newton's method with 16 harmonics. The cubic coefficient vanishes at $a=7.012$ and at $a=13.826$, in agreement with the published range from 7.0 to 13.8 in which the onset is continuous \citep{Topaz2010}. At $a=13.826$, $B_{\rm c}=0.5615$ and the critical wavenumber is 0.973. The local power of the amplitude is 0.247 at distances of $2\times10^{-5}$ to $10^{-4}$ and 0.233 at a distance of 4\%. The growth rates of all disturbances that fit a ring of 49 wavelengths were calculated at the amplitudes 0.05, 0.1 and 0.2 and for $s=20$, 50 and 300. All of them are negative except that of the shift of the pattern, which is zero. On the diameter of the gel used in experiments, 25~mm with a wavelength of 0.51~mm \citep{Gaskins2016}, these stripes are therefore stable, whereas the stripes of the model of Waters, Yates and Dawes are unstable on six wavelengths. The slowest disturbance decays at a rate between $1.27\times10^{-3}$ and $1.39\times10^{-3}$. Results with 16 and 24 harmonics agree. The calculation concerns stripes of the critical wavelength in a channel closed into a ring. Disturbances across a wide gel are not included, and stripes can break up into spots there.

\paragraph{Neuron.} The equations of Hodgkin and Huxley were used with the standard parameters of the squid axon at $6.3\,^\circ$C (capacitance 1~$\mu$F/cm$^2$, conductances 120, 36 and 0.3~mS/cm$^2$, reversal potentials 50, $-77$ and $-54.387$~mV) and a constant current of 5~$\mu$A/cm$^2$. The resting voltage is $V_*=-61.73$~mV. The additional current is
\[
 I_{\rm add}=-J\,\frac{x^2}{1+x^2},\qquad x=\frac{V-V_*}{10~{\rm mV}} .
\]
It vanishes at $V_*$ together with its first derivative. The calculated impedances with $J=0$ and $J=8~\mu$A/cm$^2$ are equal to six digits at 1, 10, 50, 100 and 200~Hz. Pulses of 7.5 to 30~$\mu$A/cm$^2$ with a duration of 1~ms were applied. For $J=0$ and $J=4~\mu$A/cm$^2$ every pulse leads to one spike. For $J=6$ and $J=8~\mu$A/cm$^2$ every pulse leads to firing that lasts to the end of the calculation. For $J=8~\mu$A/cm$^2$ and a pulse of 15~$\mu$A/cm$^2$ this was followed for 3~s, with 183 spikes at intervals of 16.28~ms, at relative tolerances of $10^{-7}$ and $10^{-9}$. A pulse of 5~$\mu$A/cm$^2$ causes one spike without the additional current and no spike with it. With a width of 20~mV in place of 10~mV the firing does not persist at $J=8~\mu$A/cm$^2$. Noise of the ion channels is not included.